\pdfoutput=1
\documentclass[conference]{IEEEtran}
\usepackage[T1]{fontenc}
\usepackage{times}
\usepackage[numbers,sort&compress]{natbib}
\usepackage{multicol}
\usepackage[bookmarks=true,colorlinks=true,linkcolor=blue!50!black,citecolor=blue!50!black,urlcolor=blue!50!black]{hyperref}
\usepackage{amsmath,amssymb}
\usepackage{graphicx}
\usepackage{booktabs}
\usepackage{multirow}
\usepackage{array}
\usepackage{xcolor}
\usepackage{tikz}
\usetikzlibrary{arrows.meta,positioning,calc,fit,backgrounds,shapes.misc}
\usepackage[capitalise,nameinlink]{cleveref}

\newcommand{\CF}{\textsc{cf}}
\newcommand{\SYN}{\textsc{syn}}
\newcommand{\BG}{\textsc{bg}}
\newcommand{\armU}{\mbox{\textsf{U}}}
\newcommand{\armS}{\mbox{\textsf{S}}}
\newcommand{\armSCF}{\mbox{\textsf{S+CF}}}
\newcommand{\armSD}{\mbox{\textsf{S-D}}}
\newcommand{\armSSYN}{\mbox{\textsf{S+SYN}}}
\newcommand{\arm}[1]{\mbox{\textsf{#1}}}
\newcommand{\pirl}{\pi_{\mathrm{RLinf}}}
\newcommand{\pifive}{\pi_{0.5}}
\newcommand{\msg}{\mathbf{m}}
\newcommand{\Sys}[1]{System~#1}

\hypersetup{
  pdftitle={Don't Retrain, Re-Frame: Kinematic Re-Anchoring as a Geometric Interface for Spatial Generalization of Frozen VLAs},
  pdfauthor={Wenxuan Hu, Zhiguo Zeng},
  pdfsubject={Robot learning},
  pdfkeywords={vision-language-action models; dual-system architectures; agentic harness; out-of-distribution generalization; test-time adaptation; inverse kinematics}
}

\begin{document}

\title{Don't Retrain, Re-Frame: Kinematic Re-Anchoring as a Geometric Interface for Spatial Generalization of Frozen VLAs}

\author{\IEEEauthorblockN{Wenxuan Hu and Zhiguo Zeng}
\IEEEauthorblockA{Universit\'e Paris-Saclay, CentraleSup\'elec\\
Gif-sur-Yvette, France\\
\{wenxuan.hu, zhiguo.zeng\}@centralesupelec.fr}}

\maketitle

\begin{abstract}
Dual-system robot architectures pair a slow planner (\Sys{2}) that knows \emph{what} to manipulate and \emph{where} it is with a fast vision-language-action (VLA) policy (\Sys{1}) that knows \emph{how}. VLAs fine-tuned from a few demonstrations fail when an object is moved from its demonstrated position, yet current interfaces carry no coordinate frame, require training the low-level policy, or take the skill away from it. We propose a \emph{geometric interface}. Once per episode, \Sys{2} sends the identities of the grasped object and the placement target and their offsets from the demonstrated positions. \Sys{1} is the frozen VLA inside a test-time kinematic re-anchoring wrapper that maps the policy's state and images into the training frame, maps its actions back through the robot's kinematics, and hands the anchor from the object to the target as transport progresses. The interface is training-free and model-agnostic; with real images it adds under 1\% to per-step latency. On LIBERO-PRO's pure position shifts of 7--28\,cm, the state-reading $\pi_{0.5}$ rises from 335 to 713 of 750 scenes (95\%) when a consistent view is synthesized from one fixed camera with true masks and offsets, and to 706 with deployable perception and no large language model (LLM). Under the official LIBERO-PRO position protocol, which swaps objects, true offsets raise the same policy from 269 to at least 1151 of 2000 episodes with simulator-rendered training-frame views, and a state-free $\pi_{0.5}$ from 692 to 1133 with real images; on a simulated 5-DoF arm, with such views, they raise a single-position SmolVLA from 26 to 235 of 256. Offset errors of 5\,mm caused no measurable loss. On an agentic harness's scenes, a two-call harness on the interface solves 10 of a step-by-step planner's 17 at a twentieth of its LLM cost. Geometric messages are a training-free first tier for frozen VLAs, to try before step-by-step planning.
\end{abstract}

\section{Introduction}
\label{sec:intro}

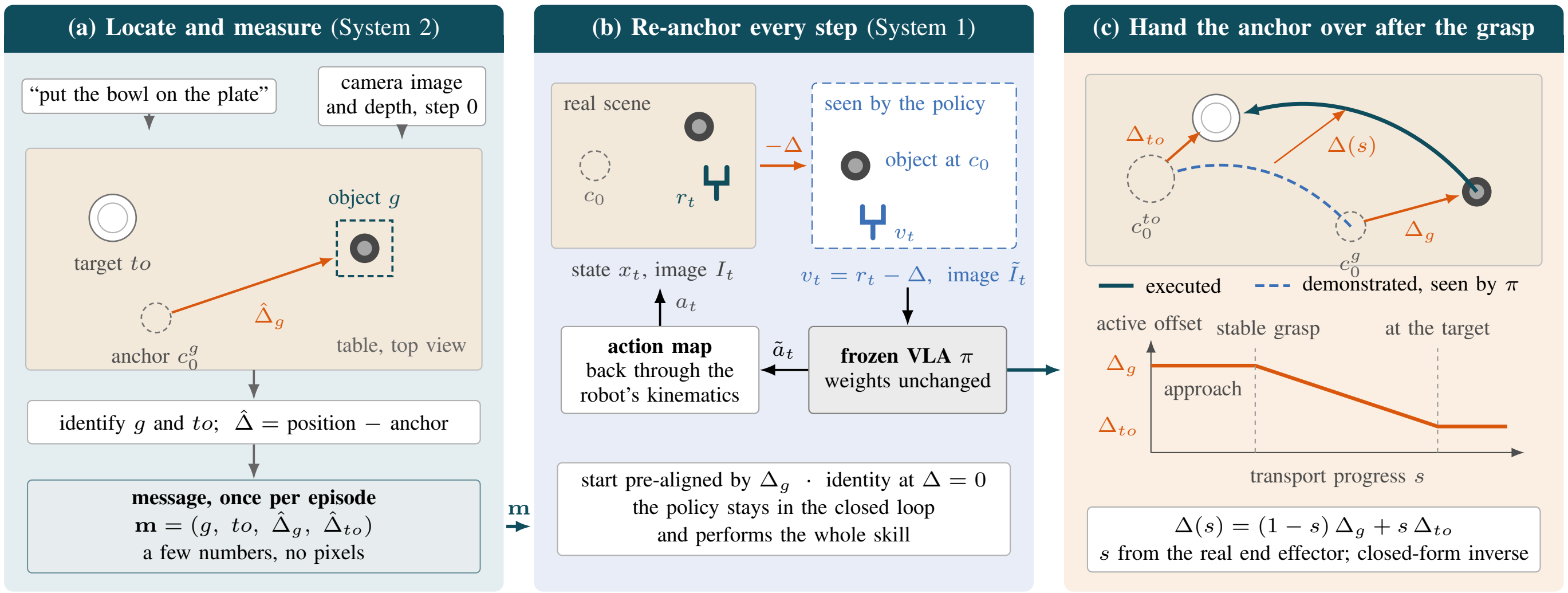
\begin{figure*}[t]
\centering
\resizebox{\textwidth}{!}{\begin{tikzpicture}[
  font=\scriptsize,
  >=Latex,
  arr/.style={-{Latex[length=1.8mm]}, line width=0.7pt},
  off/.style={-{Latex[length=1.6mm]}, line width=0.8pt, ovOrange},
  chip/.style={draw=black!35, rounded corners=1.5pt, fill=white, inner sep=2.5pt, align=flush center},
  strip/.style={draw=black!30, rounded corners=1.5pt, fill=white, inner sep=3pt, align=flush center, text width=5.0cm},
  tbl/.style={fill=ovWood, draw=black!25, rounded corners=1.5pt},
  ghost/.style={draw=black!55, dash pattern=on 1.6pt off 1.2pt, line width=0.5pt},
  seen/.style={ovBlue, line width=0.9pt, dash pattern=on 3pt off 1.6pt},
  done/.style={ovTeal, line width=1.3pt},
]
\definecolor{ovTeal}{HTML}{0F4C5C}
\definecolor{ovOrange}{HTML}{D9580E}
\definecolor{ovBlue}{HTML}{3B6FB6}
\definecolor{ovWood}{HTML}{F3E9DA}
\definecolor{ovA}{HTML}{E4EEF1}
\definecolor{ovB}{HTML}{E9EDF7}
\definecolor{ovC}{HTML}{FBEFE3}

\newcommand{\ovBowl}[1]{\fill[black!72] #1 circle (0.17); \fill[black!35] #1 circle (0.085);}
\newcommand{\ovBowlGhost}[1]{\draw[ghost] #1 circle (0.17);}
\newcommand{\ovPlate}[1]{\fill[white] #1 circle (0.27); \draw[black!55, line width=0.5pt] #1 circle (0.27); \draw[black!30, line width=0.4pt] #1 circle (0.17);}
\newcommand{\ovPlateGhost}[1]{\draw[ghost] #1 circle (0.27);}
\newcommand{\ovGrip}[2]{\begin{scope}[shift={#1}]
  \draw[#2, line width=1.6pt, line cap=round] (-0.12,0.16) -- (-0.12,-0.02) -- (0.12,-0.02) -- (0.12,0.16);
  \draw[#2, line width=1.6pt, line cap=round] (0,-0.02) -- (0,-0.2);
\end{scope}}

\foreach \x/\col/\ttl in {0/ovA/{\textbf{(a) Locate and measure \textnormal{(System~2)}}}, 6.1/ovB/{\textbf{(b) Re-anchor every step \textnormal{(System~1)}}}, 12.2/ovC/{\textbf{(c) Hand the anchor over after the grasp}}} {
  \fill[\col, rounded corners=3pt] (\x,0) rectangle ++(5.75,6.75);
  \fill[ovTeal, rounded corners=3pt] (\x,6.2) rectangle ++(5.75,0.55);
  \fill[ovTeal] (\x,6.2) rectangle ++(5.75,0.2);
  \node[white, font=\footnotesize] at (\x+2.875,6.47) {\ttl};
}

\begin{scope}
\node[chip, text width=2.75cm, anchor=west] (ins) at (0.2,5.7) {``put the bowl on the plate''};
\node[chip, text width=1.75cm, anchor=east] (cam) at (5.55,5.7) {camera image and depth, step 0};
\draw[tbl] (0.25,2.55) rectangle (5.5,5.1);
\ovPlate{(1.25,4.3)}
\node[anchor=north, black!70] at (1.25,3.98) {target $to$};
\ovBowlGhost{(1.75,3.15)}
\node[anchor=north, black!70] at (1.75,2.95) {anchor $c_0^{g}$};
\ovBowl{(4.15,3.95)}
\draw[ovTeal, line width=0.7pt, dash pattern=on 2pt off 1.2pt] (3.83,3.63) rectangle (4.47,4.27);
\node[anchor=south, ovTeal] at (4.15,4.28) {object $g$};
\draw[off] (1.93,3.21) -- (3.8,3.84);
\node[ovOrange, anchor=north west] at (2.75,3.45) {$\hat\Delta_{g}$};
\node[anchor=south east, black!60] at (5.45,2.58) {table, top view};
\draw[arr, black!60] (ins.south) -- ++(0,-0.2);
\draw[arr, black!60] (cam.south) -- ++(0,-0.16);
\node[strip] (s2) at (2.875,1.95) {identify $g$ and $to$;\ \ $\hat\Delta=$ position $-$ anchor};
\draw[arr, black!60] (2.875,2.55) -- (s2.north);
\node[strip, fill=ovTeal!10, draw=ovTeal!60] (msg) at (2.875,0.75) {\textbf{message, once per episode}\\[1pt] $\mathbf{m}=(g,\ to,\ \hat\Delta_{g},\ \hat\Delta_{to})$\\[1pt] a few numbers, no pixels};
\draw[arr, black!60] (s2.south) -- (msg.north);
\end{scope}

\begin{scope}[xshift=6.1cm]
\draw[tbl] (0.2,3.95) rectangle (2.55,5.85);
\ovBowlGhost{(0.7,4.9)}
\ovBowl{(1.9,5.35)}
\ovGrip{(2.1,4.72)}{ovTeal}
\node[ovTeal, anchor=east] at (2.0,4.5) {$r_t$};
\node[anchor=north west, black!70] at (0.22,5.83) {real scene};
\node[anchor=north, black!60] at (0.7,4.72) {$c_0$};
\draw[fill=white, draw=ovBlue, rounded corners=1.5pt, dash pattern=on 3pt off 1.6pt] (3.2,3.95) rectangle (5.55,5.85);
\ovBowl{(3.7,4.9)}
\ovGrip{(3.9,4.27)}{ovBlue}
\node[ovBlue, anchor=west] at (4.02,4.1) {$v_t$};
\node[anchor=north west, ovBlue] at (3.22,5.83) {seen by the policy};
\node[anchor=west, ovBlue] at (3.92,4.95) {object at $c_0$};
\draw[off] (2.6,4.9) -- node[above, ovOrange]{$-\Delta$} (3.15,4.9);
\node[anchor=north, align=center, black!75] at (1.375,3.92) {state $x_t$, image $I_t$};
\node[anchor=north, align=center, ovBlue] at (4.375,3.92) {$v_t=r_t-\Delta$,\ \ image $\tilde I_t$};
\node[chip, fill=black!8, draw=black!50, text width=2.1cm, minimum height=1.0cm] (vla) at (4.3,2.55) {\textbf{frozen VLA} $\pi$\\ weights unchanged};
\node[chip, text width=2.1cm, minimum height=1.0cm] (am) at (1.45,2.55) {\textbf{action map}\\ back through the robot's kinematics};
\draw[arr] (4.3,3.5) -- (vla.north);
\draw[arr] (vla.west) -- node[above]{$\tilde a_t$} (am.east);
\draw[arr] (am.north) -- (1.45,3.5);
\node[anchor=west, black!70] at (1.5,3.3) {$a_t$};
\node[strip] at (2.875,0.95) {start pre-aligned by $\Delta_{g}$ \;$\cdot$\; identity at $\Delta=0$\\[1pt] the policy stays in the closed loop\\[1pt] and performs the whole skill};
\end{scope}

\begin{scope}[xshift=12.2cm]
\draw[tbl] (0.25,3.75) rectangle (5.5,5.95);
\ovBowlGhost{(3.3,4.2)}
\ovPlateGhost{(1.0,4.75)}
\ovPlate{(1.75,5.45)}
\ovBowl{(4.75,4.6)}
\node[anchor=north, black!65] at (3.3,4.02) {$c_0^{g}$};
\node[anchor=north, black!65] at (0.95,4.47) {$c_0^{to}$};
\draw[seen] (3.3,4.2) .. controls (2.6,4.95) and (1.8,5.0) .. (1.25,4.82);
\draw[done, -{Latex[length=1.9mm]}] (4.75,4.6) .. controls (4.0,5.5) and (3.0,5.75) .. (2.05,5.5);
\draw[off] (3.45,4.26) -- (4.56,4.56);
\node[ovOrange, anchor=north] at (4.1,4.38) {$\Delta_{g}$};
\draw[off] (1.18,4.95) -- (1.58,5.3);
\node[ovOrange, anchor=east] at (1.3,5.25) {$\Delta_{to}$};
\draw[off, line width=0.5pt] (2.42,4.93) -- (3.25,5.55);
\node[ovOrange, anchor=west] at (2.9,5.12) {$\Delta(s)$};
\draw[done] (0.4,3.52) -- (0.8,3.52); \node[anchor=west] at (0.82,3.52) {executed};
\draw[seen] (2.2,3.52) -- (2.6,3.52); \node[anchor=west] at (2.62,3.52) {demonstrated, seen by $\pi$};
\begin{scope}[shift={(1.0,1.6)}]
  \draw[-{Latex[length=1.5mm]}, black!70] (0,0) -- (4.3,0);
  \draw[-{Latex[length=1.5mm]}, black!70] (0,0) -- (0,1.3);
  \node[anchor=north, black!70] at (2.15,-0.08) {transport progress $s$};
  \node[anchor=south west, black!70] at (-0.75,1.28) {active offset};
  \draw[ovOrange, line width=1.2pt] (0,1.0) -- (1.2,1.0) -- (3.3,0.3) -- (4.1,0.3);
  \draw[black!40, dash pattern=on 1.5pt off 1.5pt] (1.2,0) -- (1.2,1.2);
  \draw[black!40, dash pattern=on 1.5pt off 1.5pt] (3.3,0) -- (3.3,1.2);
  \node[anchor=east, ovOrange] at (-0.02,1.0) {$\Delta_{g}$};
  \node[anchor=east, ovOrange] at (-0.02,0.3) {$\Delta_{to}$};
  \node[anchor=north, black!70] at (0.6,0.95) {approach};
  \node[anchor=south, black!70] at (1.35,1.18) {stable grasp};
  \node[anchor=south, black!70] at (3.3,1.18) {at the target};
\end{scope}
\node[strip] at (2.875,0.6) {$\Delta(s)=(1-s)\,\Delta_{g}+s\,\Delta_{to}$\\[1pt] $s$ from the real end effector; closed-form inverse};
\end{scope}

\draw[arr, ovTeal, line width=1.1pt] (5.78,0.75) -- node[above, ovTeal]{$\mathbf{m}$} (6.07,0.75);
\draw[arr, ovTeal, line width=1.1pt] (vla.east) -- (12.17,2.55);
\end{tikzpicture}}
\caption{Overview of the mechanism. (a)~Once per episode, \Sys{2} identifies the grasped object $g$ and the placement target $to$ and measures their offsets from the anchors at which the frozen policy was demonstrated; the message $\msg$ is all that crosses the interface. (b)~At every control step, the wrapper shows the policy the scene in its training frame, i.e.\ the virtual end effector $v_t=r_t-\Delta$ and, when the policy needs it, an image in which the object sits at its anchor (\cref{sec:images}), and maps the policy's action back through the robot's kinematics (\cref{sec:map,sec:klayer}). A pre-alignment shifts the start by $\Delta_g$. (c)~After a stable grasp, the active offset moves from $\Delta_g$ to $\Delta_{to}$ with the transport progress $s$ (\cref{eq:handover}): the policy executes its demonstrated transport (dashed) while the real end effector travels from the object to the target (solid).}
\label{fig:method}
\end{figure*}

\begin{figure*}[t]
\centering
\begin{minipage}[t]{0.495\textwidth}\centering
\includegraphics[width=\linewidth]{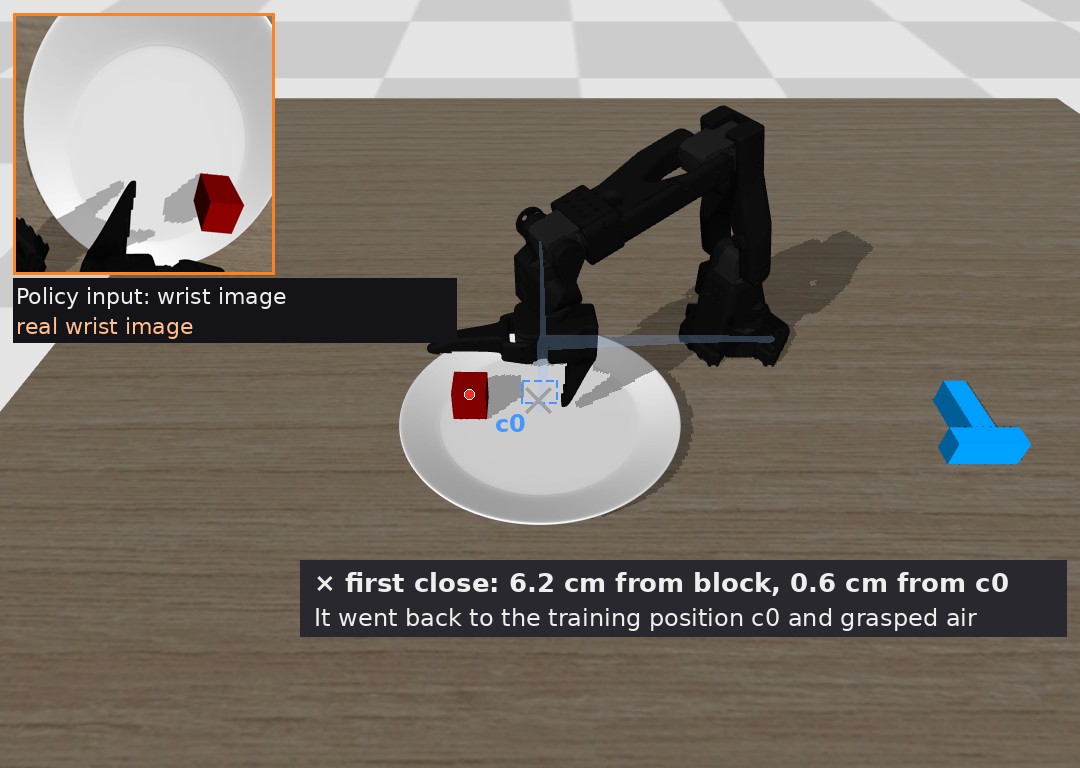}\\[1pt]
{\footnotesize (a) Unwrapped: the first grasp closes on air at $c_0$.}
\end{minipage}\hfill
\begin{minipage}[t]{0.495\textwidth}\centering
\includegraphics[width=\linewidth]{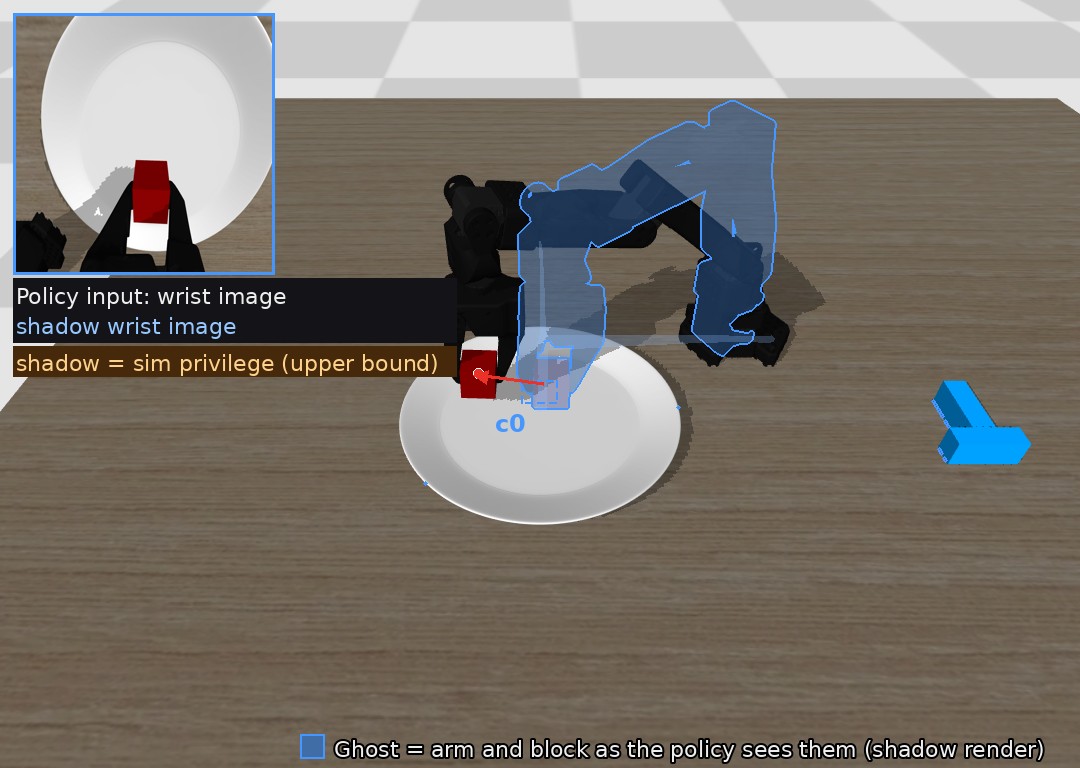}\\[1pt]
{\footnotesize (b) Re-anchored: the policy acts in its training frame (blue ghost).}
\end{minipage}
\caption{The frame error and its correction on the simulated SO-100 arm (frozen F50 policy, \cref{sec:platforms}; one recorded scene, block displaced by 6.4\,cm). (a)~Without the wrapper, the policy returns to the training position $c_0$ and closes its gripper 0.6\,cm from it, 6.2\,cm from the block. (b)~With re-anchoring, at the grasp of the same scene: the blue ghost is the arm and the block as the policy sees them, and the real arm executes the same motion shifted by $\Delta$. Insets: the policy's wrist-image input; the canonical-frame image in (b) is rendered by the simulator and is privileged (\cref{sec:privilege}).}
\label{fig:qual_so100}
\end{figure*}

Pretrained vision-language-action (VLA) models are fine-tuned on a few dozen demonstrations to teach a robot a new skill~\cite{black2025pi0,pi2025pi05,shukor2025smolvla,kim2025oft}, and these policies are increasingly embedded in dual-system architectures in which a slower module---a vision-language model, a large language model (LLM) agent or a task planner---decides what to do and calls the VLA to do it~\cite{bjorck2025gr00t,shi2025hirobot,li2025hamster,zhang2026harness}. Following these systems, we call the planner \Sys{2} and the VLA \Sys{1}, and ask what should pass between them.

The question becomes pressing when the scene departs from the demonstrations. Few-shot demonstrations rarely cover the workspace: in LIBERO~\cite{liu2023libero}, the target object in each task's test initial states lies a median of 0.4--3.3\,mm from its nearest training demonstration (per suite), and when LIBERO-PRO~\cite{zhou2025liberopro} swaps object regions, the published success of $\pi_{0.5}$ falls to 8--38\% per suite. A planner that knows where the object now is cannot fix this through current interfaces. A language command~\cite{shi2025hirobot} or a latent token~\cite{bjorck2025gr00t} carries no coordinate frame; a 2D path~\cite{li2025hamster}, pixel coordinates~\cite{chen2026steerable} or an injected 3D point~\cite{tsai2026injection} must be consumed by a policy trained to follow them; and planner-centric systems~\cite{zhang2026harness} restage the arm and replace the VLA's transport and release with analytic primitives, so that the VLA performs only the contact segment and the planner spends minutes per episode.

We argue that, for policies trained with objects at a single position, much of this failure is a \emph{frame error} rather than a missing skill. When an object never moves during training, ``move to $c_0$'' and ``move to the object'' explain the demonstrations equally well, and a policy that reads absolute proprioception can easily learn the former. A SmolVLA policy (F50) trained with a block at one position on a simulated five-degree-of-freedom (5-DoF) arm succeeds in 90/96 scenes when the block sits at $c_0$ but in only 3/96 once it is displaced, and in 91 of those episodes its first grasp closes near $c_0$ (\cref{fig:qual_so100}). The skill is intact; it is executed in the wrong frame. A frame error needs no new data, only a change of coordinates, and coordinates are exactly what a planner can supply.

We therefore divide the work between the two systems (\cref{fig:method}). \Sys{2} owns semantics and measurement: which object, which target, and how far each has moved. \Sys{1} wraps the frozen VLA in \emph{test-time kinematic re-anchoring}: it maps state and images into the training frame, queries the policy, and maps its actions back through the robot's kinematics; after the grasp, the anchor moves from the object to the target with transport progress, by a schedule invertible in closed form. The VLA stays in the closed loop and performs the whole skill, including transport and release; the interface sees the policy only through its inputs and outputs, needs no training, and is the identity at zero offset.

We test the interface on eight questions (Q1--Q8, \cref{sec:questions}) with more than 50{,}000 simulated episodes: SmolVLA on a simulated SO-100 arm, and two frozen $\pi_{0.5}$ checkpoints on LIBERO-PRO, one that reads proprioception and one that does not. A few numbers per episode restore most of the demonstrated skill at negligible cost; what remains is mostly a matter of perception and of keeping the policy's observations consistent, not of geometry. On 750 pure-shift scenes at 7--28\,cm, the state-reading $\pifive$ rises from 335 to 713 with a consistent view synthesized with true masks, and to 706 with deployable perception that needs no LLM. Counted as in the only published results on these shifts, with unsolvable scenes as failures, these are 89.1 and 88.3\%, matching or exceeding a policy retrained on 132{,}610 generated trajectories (86.2\%). A step-by-step LLM planner remains stronger, at about twenty times the LLM cost of our two-call harness.

\textbf{Contributions.}
\begin{enumerate}
\item \emph{A geometric interface and test-time kinematic re-anchoring} (\cref{sec:interface,sec:mmethod}): \Sys{2} sends identities and offsets once per episode, and \Sys{1} needs only a one-time policy card; re-anchoring covers absolute joint-target and end-effector-delta action spaces, with a progress-coupled handover invertible in closed form.
\item \emph{An empirical specification of what the interface must carry} (\cref{sec:mres}): one translation message restores most of the skill (269$\to$793 and 692$\to$1133 of 2000 official LIBERO-PRO episodes); about 5\,mm of precision suffices; what else must cross it depends on whether \Sys{1} reads proprioception, a prediction we confirmed prospectively; and with deployable perception, most of the loss is in identifying the object.
\item \emph{Deployable results on pure shifts and a cost comparison} (\cref{sec:mshift,sec:mharness}): instance selection without an LLM comes within one point of true masks and replicates on new initial states (704 vs.\ 706 of 750); on identical scenes we compare three tiers: no LLM, two LLM calls, and a step-by-step planner.
\end{enumerate}
Boundary results, among them the replay control, failed pre-registered predictions and a composition with a planner that did not pay, are reported in the appendices (\cref{app:prereg}).

\section{Related Work}
\label{sec:related}

\begin{table*}[t]
\centering
\caption{What passes from \Sys{2} to \Sys{1}. ``Frame'': whether the channel carries the object's position in a coordinate frame the low-level controller can use. ``\Sys{1} trained'': whether the low-level policy must be trained to consume the channel. ``Skill executed by VLA'': which part of the manipulation the learned policy performs. Costs are those reported by each paper or measured by us.}
\label{tab:interfaces}
\footnotesize
\setlength{\tabcolsep}{3.5pt}
\begin{tabular}{@{}>{\raggedright\arraybackslash}p{2.45cm}>{\raggedright\arraybackslash}p{3.15cm}>{\raggedright\arraybackslash}p{3.75cm}cc>{\raggedright\arraybackslash}p{4.1cm}@{}}
\toprule
Interface & Example & Channel & Frame & \Sys{1} trained & Skill executed by VLA / per-episode cost \\
\midrule
Language command & Hi Robot~\cite{shi2025hirobot} & intermediate instruction & no & yes & whole skill \\
Latent tokens & GR00T N1~\cite{bjorck2025gr00t} & VLM token embeddings & no & yes (jointly) & whole skill \\
Multi-level commands & Steerable Policies~\cite{chen2026steerable} & subtasks, motions, pixel coordinates & image & yes & whole skill \\
2D path & HAMSTER~\cite{li2025hamster} & image-space end-effector path & image & yes & whole skill, guided \\
3D point & Tsai et al.~\cite{tsai2026injection} & gripper-to-target 3D vector in action head & yes & yes (jointly) & whole skill \\
Restage + primitives & Harness VLA~\cite{zhang2026harness}, RPent~\cite{rpent2026} & pre-contact pose, scripted transport & yes & no & contact segment (8--16\% of tool calls); 1--9 min of planner time \\
Contact pose + hand-back & ReGuide~\cite{zhang2026reguide} & contact-ready pose from demonstration statistics; real observations at hand-back & yes & no & after the hand-back; wrapper may take over transport and release \\
Route prior & Cairn~\cite{kratimenos2026cairn} & $SE(3)$ object route, denoising guidance & yes & prior trained & whole skill; white-box sampler \\
\midrule
\textbf{Geometric message (ours)} & re-anchoring & identities + offsets, Eq.~\eqref{eq:message} & yes & no & whole skill; one measurement, $<$1\% per step \\
\bottomrule
\end{tabular}
\end{table*}

\textbf{Dual-system interfaces and agentic harnesses.} Hi Robot~\cite{shi2025hirobot} passes intermediate language commands and GR00T N1~\cite{bjorck2025gr00t} VLM token embeddings; neither carries a coordinate frame. HAMSTER~\cite{li2025hamster}, Steerable Policies~\cite{chen2026steerable} and Tsai et al.~\cite{tsai2026injection} pass a 2D path, pixel coordinates or a 3D point injected into the action head, and train the low-level policy to read them. Harness VLA~\cite{zhang2026harness} and its open-source implementation RPent~\cite{rpent2026} drive a frozen $\pi_{0.5}$ with an LLM coding agent that stages, transports and releases with analytic primitives and calls the VLA only for contact segments (15.8\% of primitive calls); they rely on per-task memory and spend minutes of planning per episode. Robot-use agents remove the VLA altogether~\cite{chu2026openrua,tang2026pear}. As \cref{tab:interfaces} shows, ours is the only interface that carries a frame, needs no training of \Sys{1}, and leaves the whole skill to the VLA.

\textbf{Test-time interventions on frozen VLAs.} Observation edits remove distractors~\cite{hancock2025byovla} or repaint the embodiment~\cite{chen2024mirage}; action-side wrappers compensate for moving objects~\cite{zhang2026ppc}, recover from failures~\cite{zhang2026probeact} or restore perturbed objects~\cite{zhang2026core}; inference-time steering selects or guides the policy's samples~\cite{zhang2026veritas,xu2025afi}. All keep the frame the policy observes. Three methods are closest. ReGuide~\cite{zhang2026reguide} argues, before us, that failures can be errors of \emph{where} rather than \emph{how}; it drives the end effector to a demonstration-supported contact pose and hands back real observations, on a benchmark whose objects stay at demonstration-supported positions. ShadowVLA~\cite{gong2026shadowvla} tracks rigid transforms of a successful rollout without querying the policy in the target scene. Cairn~\cite{kratimenos2026cairn}, concurrent with this work, steers denoising after the grasp with a learned $SE(3)$ route prior; it needs white-box access to the sampler, and its gains are bounded by grasping the right object. Our camera-only synthesis follows CoRe's fixed-camera compositing~\cite{zhang2026core}.

\textbf{Spatial generalization and data coverage.} LIBERO-PRO~\cite{zhou2025liberopro} and LIBERO-Plus~\cite{fei2026liberoplus} show that VLAs degrade when objects move, and LIBERO-PRO attributes this to memorization; retraining without proprioceptive state recovers much of the lost spatial generalization~\cite{zhao2025statefree}. Other remedies add graded perturbations and more diverse data~\cite{wang2026liberox}, render the base-frame axes into the images and retrain~\cite{jang2026axisguide}, learn a motion field back to where a policy is reliable~\cite{ma2026sid}, or compensate platform motion at the execution layer~\cite{duan2025stdarm}. The most direct remedy is to widen the training layouts: ECT~\cite{chen2026ect} mirrors and shifts demonstrations and re-fine-tunes $\pi_{0.5}$; RageVLA~\cite{singh2026ragevla} trains a 0.21B-parameter policy on 132{,}610 trajectories with randomized layouts and is the only method with published results on LIBERO-PRO's graded shifts; MFM-VLA~\cite{zheng2026mfmvla} combines augmented fine-tuning with test-time grounding. MimicGen~\cite{mandlekar2023mimicgen}, DemoGen~\cite{xue2025demogen}, coarse-to-fine imitation~\cite{johns2021coarse} and Tether~\cite{liang2026tether} transform demonstrations into new object frames and retrain on them or replay them open loop. Re-anchoring applies the transform at test time with the policy in the loop---formally, test-time canonicalization~\cite{kaba2023canon} of a non-equivariant policy---so it applies to released checkpoints that cannot be retrained, and could in principle be combined with the methods above.

\section{A Geometric Interface Between Planner and Frozen VLA}
\label{sec:interface}

\textbf{Setting.} A frozen policy $\pi$ maps an observation $o_t=(I_t,x_t,\ell)$---camera images, proprioceptive state and instruction---to an action chunk $\tilde a_{t:t+H}$. In its fine-tuning demonstrations every task-relevant object $k$ (the grasped object $g$ and the placement target $to$) lies near an \emph{anchor} $c_0^k$; on LIBERO we take the median object position over the original task's 50 initial states. At test time object $k$ is at $c^k=c_0^k+\Delta^k$, and we seek success without modifying $\pi$ or collecting data. We study planar translations; height and rotation are explored in \cref{app:extensions}.

\textbf{The message.}\label{sec:message} Once per episode, \Sys{2} sends
\begin{equation}
\msg=\big(g,\ to,\ \hat\Delta_g,\ \hat\Delta_{to}\big),\qquad \hat\Delta_k=\hat c^k-c_0^k ,
\label{eq:message}
\end{equation}
the identities of the object to grasp and the target, and their measured offsets from the anchors. Fixture operations without a placement target use only $\hat\Delta_g$; a multi-stage task is a list of tuples in the order of execution, and the wrapper moves to the next when the current stage ends (at the release, or when the open gripper withdraws from the fixture). Re-measurement after a drop and a second attempt after a failure re-send $\msg$. The message is a few numbers consumed analytically by the wrapper; the policy is never trained to read it.

\textbf{The policy card.}\label{sec:card} \Sys{1} needs a one-time \emph{policy card}: the anchors $c_0^k$, three statistics of the demonstrated transport (lift point $p_0$, mean direction $u$, length $L$), whether the demonstrations start from a fixed configuration, and the policy's state and action spaces, together with the robot's kinematic model. Without demonstrations, the anchors can be estimated from the policy's own unwrapped failures (\cref{sec:selfcal}).

\textbf{Questions.}\label{sec:questions} A narrow interface is useful only if it is \emph{sufficient}, \emph{robust} and \emph{cheap}. We therefore ask whether one translation message suffices (Q1); how precise it must be (Q2); what else must cross it, and whether that depends on what \Sys{1} reads (Q3); how the errors divide between the two systems with deployable perception (Q4); whether \Sys{2} must decide when to call it (Q5); what it costs (Q6); what the closed-loop policy adds over replaying the transformed demonstrations (Q7); and how it compares with an agentic harness that drives the same VLA step by step (Q8). The hypotheses behind Q1--Q3 were stated before the confirmatory runs (\cref{sec:protocol}); \cref{app:questions} states all eight in full.

\section{Test-Time Kinematic Re-Anchoring and \Sys{2}}
\label{sec:mmethod}

\subsection{Re-anchoring map}
\label{sec:map}
Let $r_t$ be the real end-effector reference point and $\Delta(t)$ the active offset. The wrapper presents the policy with the virtual end effector $v_t=r_t-\Delta(t)$: end-effector state has its position replaced by $v_t$; joint state is replaced by the inverse-kinematics (IK) solution $\tilde q_t$ for the real pose shifted by $-\Delta(t)$. Actions are mapped back according to the action space. For \emph{end-effector deltas}, $a_t=\tilde a_t+(\Delta(t{+}1)-\Delta(t))/\sigma$, with $\sigma$ the controller's translation scale, so a constant offset passes actions through unchanged. For \emph{absolute joint targets} $\tilde q^{*}$, the wrapper executes $K\big(\mathrm{FK}(\tilde q^{*})+\Delta(s(\tilde q^{*}))\big)$, where $\mathrm{FK}$ is forward kinematics and $K$ is a strict-priority execution layer that trades position against orientation on under-actuated 5-DoF arms (\cref{sec:klayer}). The gripper command is passed through unchanged.

\textbf{Start pre-alignment.} Before the first query, a rate-limited scripted motion shifts the end effector by $\Delta_g$ so that the virtual start matches the demonstrated one; it is shortened or skipped if unreachable. For a policy that reads no state and outputs end-effector deltas, a constant offset leaves actions unchanged, so pre-alignment is all that re-anchoring does before the grasp.

\subsection{Progress-coupled handover}
\label{sec:handover}
Approach and grasp are anchored to the object, transport and release to the target. Before a stable grasp, $\Delta(t)=\Delta_g$; afterwards we interpolate by transport progress measured in the virtual frame,
\begin{equation}
\Delta(s)=(1-s)\Delta_g+s\Delta_{to},\quad s(v)=\mathrm{clip}\big((v-p_0)\cdot u/L,\,0,\,1\big).
\label{eq:handover}
\end{equation}
The policy repeats its demonstrated transport in the virtual frame while the real end effector travels from the object to the target. The observation side must recover $v$ from $r=v+\Delta(s(v))$; projecting onto $u$ gives
\begin{equation}
s=\mathrm{clip}\Big(\tfrac{(r-p_0)\cdot u-\Delta_g\cdot u}{L+(\Delta_{to}-\Delta_g)\cdot u},\,0,\,1\Big),\qquad v=r-\Delta(s),
\label{eq:inverse}
\end{equation}
which is single-valued whenever $L+(\Delta_{to}-\Delta_g)\cdot u>0$ (\cref{app:inverse}). After a drop, $\Delta_g$ is re-measured.

\subsection{Image consistency}
\label{sec:images}
The state map makes the policy believe the object is at its anchor; real images show it displaced. We consider four image modes (\cref{app:images}): \emph{real images}; \emph{camera-only synthesis} (\SYN), which follows CoRe's fixed-camera compositing~\cite{zhang2026core} to remove the robot and the displaced object, inpaint the background, re-insert the object at its anchor and render the robot in its virtual configuration, so that the view agrees with the re-anchored state; wrist \emph{background re-rendering} (\BG); and canonical-frame renderings from the simulator (\CF, privileged, used as an upper bound).

\subsection{\Sys{2}: filling the message}
\label{sec:perception}
\textbf{Semantic fields.} An LLM (Claude Sonnet~5.5) returns the skill type, the object to grasp and the target from the instruction, the object names and the agent-view image. In the closed loop, at step~0 it chooses, for each role, one of the detector's top three candidates (L0), and after a failed first attempt it diagnoses the failure and decides whether to retry (L1); neither call can move the arm (\cref{sec:router}).

\textbf{Geometric fields.} The offsets are measured once, at step~0, from a fixed 640-pixel perception camera: template matching locates the object, SAM~2~\cite{ravi2025sam2} refines its mask, and the masked depth points are registered to the object's point cloud at its anchor (the \emph{template detector}). On the pure shifts we replace template matching by \emph{instance selection}: SAM~3~\cite{carion2026sam3} segments up to eight instances of the object's class, instances that coincide in position, size and appearance with an instance in a reference image of the unshifted scene are discarded, and the remaining instance whose descriptor is closest to the template's is registered as before. A \emph{geometric check} requires the registered object to lie in the table workspace with a bounded height change; otherwise the episode goes to the unwrapped policy. Stable grasps are detected from gripper signals and proprioception alone. Arms with these modules are deployable and carry the suffix \mbox{\textsf{-D}} or, with instance selection, \mbox{\textsf{-I}}; the base arms use the simulator's true offsets (\cref{app:perception}).

\section{Experimental Setup}
\label{sec:setup}

\textbf{Platforms and policies.} \emph{Simulated SO-100:} the 5-DoF SO-ARM100 in MuJoCo~\cite{todorov2012mujoco,menagerie2022github,knight2024soarm} removes a red block from a plate and moves it more than 14\,cm from the training position; SmolVLA~\cite{shukor2025smolvla} reads a wrist camera and joint state and outputs absolute joint targets. The main policy (Grid18) is fine-tuned on 72 scripted demonstrations with the block always at $c_0$; F50's 50 demonstrations all start from one configuration. Test scenes displace the block by up to 7.4\,cm. \emph{LIBERO-PRO}~\cite{zhou2025liberopro}: a Franka Panda with end-effector delta control. Two public $\pi_{0.5}$ checkpoints are used unchanged: the LeRobot checkpoint~\cite{pi2025pi05} reads proprioceptive state ($\pifive$), and RLinf's~\cite{zang2026rlinfvla}, fine-tuned on all 130 LIBERO tasks and the base of Harness VLA, reads none ($\pirl$).

\textbf{Scenes.} (1)~\emph{O40}: the official position protocol, 40 tasks with one drawn swap variant each $\times$ 50 initial states (2000 episodes), including 14 tasks the wrapper does not cover. (2)~\emph{Census}: 90 swap variants kept by a pre-registered census $\times$ 10 initial states (\cref{app:census}). (3)~\emph{RPent scenes}: the 40 tasks of RPent's four position-swap suites $\times$ seeds 1--3 (120 scenes). (4)~\emph{Graded shifts}: LIBERO-Object with the grasped object shifted 7--28\,cm along $x$ or $y$ and the training position left empty; 75 runnable variants $\times$ 10 initial states (750 scenes), plus 10 further initial states per variant as a new set.

\textbf{Arms.} \armU: the unwrapped policy. \armS: state and action re-anchoring with pre-alignment and the handover, real images and true offsets. \armSCF: \armS{} with canonical-frame renderings (privileged); \arm{S+CF-a} replaces only the agent view. \armSSYN: the agent view synthesized from the fixed camera with true masks and offsets. Deployable arms measure the offsets with a camera: \mbox{\textsf{-D}} marks the template detector, \arm{S+SYN-D+G} adds the geometric check, and \arm{S+SYN-I} uses instance selection with a check. The twin control (TW) translates the whole scene back to the anchors; RP replays the transformed nearest demonstration. \Cref{tab:arms} lists all arms.

\textbf{Privileged information and statistics.} Except in the planner arms, stage lists and object roles come from the task definitions; non-deployable arms detect grasps from simulator contacts, deployable ones from gripper signals only. In the arms without \mbox{\textsf{-D}}, a fixture stage followed by another stage ended on the benchmark's goal predicate (one task); for the affected arms we report a conservative lower bound (\cref{sec:privilege}). Arms are paired by episode: exact McNemar tests within a process ($b{:}c$, episodes solved by only one of the two arms), and on LIBERO-PRO bootstrap 95\% intervals over tasks or variants (10{,}000 resamples). Each batch was pre-registered before its first episode (\cref{sec:protocol}).

\section{Results}
\label{sec:mres}

This section summarizes the answers to Q1--Q8; the full evidence, intervals and failure analyses are in \cref{sec:results,sec:harness,sec:followup}, with an overview in \cref{tab:glance}.

\begin{table}[t]
\centering
\caption{Q1: a geometric message restores most of the skill (successes). \armS{} uses real images and the true offset at each approach step; \armSCF{} adds privileged canonical-frame images. TW: whole scene translated back. G0: unperturbed tasks.}
\label{tab:main}
\footnotesize
\setlength{\tabcolsep}{2.8pt}
\begin{tabular}{@{}llrrrr@{}}
\toprule
Platform / policy & Episodes & \armU & \armS & \armSCF & TW / G0 \\
\midrule
SO-100 / SmolVLA Grid18 & 256 & 26 & -- & 235$^a$ & 246$^a$ \\
\quad ablation subset & 96 & 10$^b$ & 53 & 86 & -- \\
SO-100 / SmolVLA F50 & 96 & 3 & 68$^c$ & 92 & 90 \\
\midrule
LIBERO-PRO O40 / $\pifive$ & 40$\times$50 & 269 & 793 & 1198 & -- \\
LIBERO-PRO O40 / $\pirl$ & 40$\times$50 & 692 & 1133 & 1175 & -- \\
\midrule
Census / $\pifive$ & 90$\times$10 & 145 & 478 & 781 & 88/90 \\
Census / $\pirl$ & 90$\times$10 & 429 & 598 & 742 & 85/90 \\
\midrule
RPent scenes / $\pirl$ & 40$\times$3 & 51 & 70 & -- & -- \\
RPent scenes / $\pifive$ & 40$\times$1 & 10 & 14 & -- & -- \\
\bottomrule
\end{tabular}\\[2pt]
\parbox{\columnwidth}{\scriptsize $^a$Same run, paired by scene. $^b$Ablation run. $^c$Different process from the other F50 arms. Census $\pifive$: replication on a second machine (first run: 146 / 473 / 769). G0: 18 original tasks $\times$ 5, same scenes for both checkpoints. RPent scenes: \cref{sec:harness}; $\pifive$ with seed 1 only. \armS{} and \armSCF{} counts on LIBERO-PRO include one task in which a stage switch read the benchmark's goal predicate; excluding all its successes would lower them by at most 38 and 47 ($\pifive$, O40) and 35 and 48 ($\pirl$, O40) episodes (\cref{sec:privilege}).}
\end{table}

\subsection{Q1: Is a translation message sufficient?}
\label{sec:mq1}
\textbf{It restores most of the skill.} On the 256 SO-100 scenes, re-anchoring Grid18 (with canonical-frame wrist images) raises success from 26 to 235, 0.96 of the same-run twin control (246/256; \cref{tab:main}). On the LIBERO-PRO census, $\pifive$ rises from 145 to 781 of 900 and $\pirl$ from 429 to 742 of 900, 0.89 and 0.87 of their unperturbed success (pre-registered for $\pirl$: at least 0.8). Under the official O40 protocol, which includes tasks the wrapper does not cover, true offsets with real images still raise the two policies from 269 to 793 and from 692 to 1133 of 2000 ($\pirl$: mean per-task gain $+0.221$ [$+0.106$, $+0.335$]). On the RPent scenes, $\pirl$ rises from 51 to 70 of 120 ($b{:}c=25{:}6$; an example episode is in \cref{fig:qual_libero}). Unwrapped, $\pifive$ closes its first grasp on the actual object in only 13.8\% of episodes ($\pirl$: 49.6\%): a policy that reads proprioception is more prone to the frame error.

\subsection{Precision and content (Q2, Q3)}
\label{sec:mq23}
\textbf{About 5\,mm of precision suffices.} Adding 2, 5 or 10\,mm of error to the offset gives 87, 87 and 77 of 96 SO-100 scenes (86 without error); on 12 LIBERO-PRO variants, 5\,mm of error and none both give 95/120. Calibration errors common to both measurements cancel, since re-anchoring uses relative displacements (\cref{sec:q2}). Anchors estimated from five of the policy's own failures err by a median 3.7\,mm, and on the RPent scenes an anchor from one probe does as well as the demonstrated one ($\pifive$: 13/40 either way).

\textbf{The anchor must move with transport.} On 96 SO-100 scenes, a constant offset solves 36 and the progress-coupled handover 76 (86 with the final execution layer). In a LIBERO-PRO screen, $\pifive$ without the handover solves 2/60, below the unwrapped 14/60, because the policy carries the object to the target's training position. Even for the state-free $\pirl$, the handover adds 7.5 points over translating the start alone ($b{:}c=11{:}2$, $p=0.022$).

\textbf{Pre-alignment depends on how far the virtual start lies from the demonstrated one.} F50 starts from a fixed configuration: when only the block moves, it solves 92/96 with or without pre-alignment; once the start moves as well, pre-alignment becomes necessary (90 vs.\ 72 of 96, $p=3\times10^{-4}$). On 72 pure-shift development scenes, $\pifive$ solves 70 with pre-alignment and 55 without; ramps that fold the offset gradually into the approach reach only 53--66 (\cref{sec:q3}).

\textbf{The more \Sys{1} relies on proprioception, the more image consistency matters.} Replacing real images by canonical-frame renderings on O40 raises $\pifive$ from 793 to 1198 of 2000 ($+0.20$) but $\pirl$ only from 1133 to 1175 ($+0.02$ [$-0.09$, $+0.13$]). A pre-registered census confirmed the difference (\cref{fig:consistency} in the appendix): $+0.337$ for $\pifive$ against $+0.160$ for $\pirl$, a per-variant difference of $-0.177$ [$-0.267$, $-0.087$], with the same sign in all four suites.

\begin{table}[t]
\centering
\caption{$\pifive$ on LIBERO-PRO's graded position shifts, 7--28\,cm (successes; rates per shift in \cref{tab:shiftcmp}). All re-anchored arms use start pre-alignment and a real wrist image. Harness subset: three initial states per variant, in which \arm{HI-0} and \arm{HI-1} ran in a separate process (\cref{sec:fu_verify}).}
\label{tab:fu_shift}
\footnotesize
\setlength{\tabcolsep}{3pt}
\begin{tabular}{@{}lrr@{}}
\toprule
Arm & 750 scenes & Subset (225) \\
\midrule
\multicolumn{3}{@{}l}{\emph{Deployable}} \\
\armU{} (unwrapped) & 335 & 94 \\
\armSD{} (detector offsets, real images) & 323 & 98 \\
\armSSYN\mbox{\textsf{-D}} (detector masks, offsets) & 510 & 152 \\
\quad same, SAM~3 mask at step 0 & 505 & -- \\
\arm{S+SYN-D+G} (geometric check, else \armU) & 589 & 173 \\
\arm{S+SYN-I} (instance selection, checked, else \armU) & 706 & -- \\
\arm{HI-0} (LLM-pointed object, gated synth.) & -- & 134 \\
\arm{HI-1} (\arm{HI-0}, self-verified retry) & -- & 150 \\
\midrule
\multicolumn{3}{@{}l}{\emph{Privileged (simulator ground truth)}} \\
\armS{} (true offsets, real images) & 396 & -- \\
\arm{S+CF-a} (agent view rendered) & 706 & 211 \\
\armSSYN{} (true masks and offsets) & 713 & 217 \\
\bottomrule
\end{tabular}\\[2pt]
\parbox{\columnwidth}{\scriptsize \arm{S+SYN-D+G} is assembled from the recorded episodes of its two branches and was checked online (see text). 35\,cm (75 scenes): \armU{} 0, \arm{S+CF-a} 50, \armSSYN{} 52, \armSSYN\mbox{\textsf{-D}} 26, \arm{S+SYN-D+G} 26. Unperturbed control: \armU, \armSSYN{} and \armSSYN\mbox{\textsf{-D}} each solve 100/100, \arm{S+SYN-I} 96/100. Next ten initial states of each variant (750 new scenes): \armU{} 342, \armSSYN{} 706, \arm{S+SYN-D+G} 563, \arm{S+SYN-I} 704.}
\end{table}

\subsection{Pure shifts and deployable perception (Q4)}
\label{sec:mshift}
A position swap does two things at once: the target leaves its training position, and another object takes it. The graded shifts move only the grasped object and leave the training position empty, which separates identification from geometry (\cref{tab:fu_shift}).

\begin{figure*}[t]
\centering
\begin{minipage}[t]{0.328\textwidth}\centering
\includegraphics[width=\linewidth]{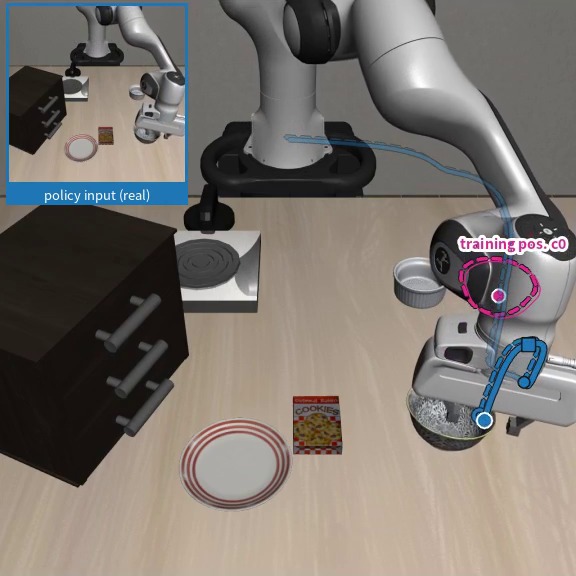}\\[1pt]
{\footnotesize (a) \armS: real image passed through (fails)}
\end{minipage}\hfill
\begin{minipage}[t]{0.328\textwidth}\centering
\includegraphics[width=\linewidth]{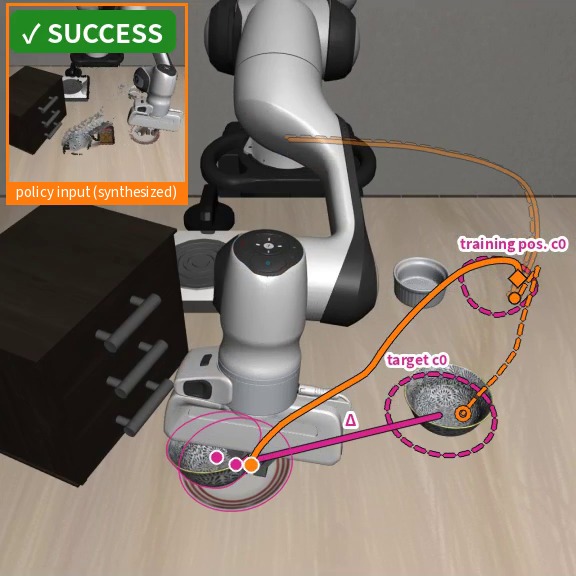}\\[1pt]
{\footnotesize (b) \armSSYN: simulator masks, true offsets (succeeds)}
\end{minipage}\hfill
\begin{minipage}[t]{0.328\textwidth}\centering
\includegraphics[width=\linewidth]{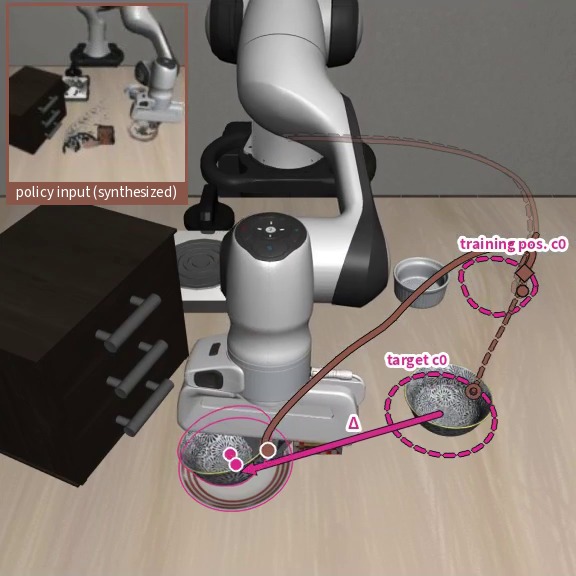}\\[1pt]
{\footnotesize (c) \armSSYN\mbox{\textsf{-D}}: deployable (succeeds two steps later)}
\end{minipage}
\caption{Camera-only synthesis of the agent view (frozen $\pifive$, \emph{pick up the black bowl next to the ramekin and place it on the plate}; the plate, the placement target, is moved by 27\,cm; same variant, initial state and seed in all panels). Insets: the agent view the policy receives. (a)~With the real image, the plate is not where the re-anchored state says it is. (b,\,c)~The synthesis pastes the plate at its training position and renders the robot at its virtual configuration, so image and state agree; magenta outlines mark the training positions. This episode predates the fix of a depth-hole defect (dark speckles in the insets).}
\label{fig:qual_syn}
\end{figure*}

\textbf{Consistent images restore the skill.} Of 750 scenes, $\pifive$ solves 335 unwrapped and 396 re-anchored with real images. With an agent view consistent with the re-anchored state it solves 706 ($b{:}c=322{:}12$), and with the agent view synthesized from the camera with true masks and offsets 713 (example in \cref{fig:qual_syn}), on par with simulator rendering ($21{:}14$, $p=0.31$). The gain from consistency grows with the shift, from 8.5 points at 7\,cm to 58.1 at 28\,cm.

\textbf{With deployable perception, what decides is \emph{which} object.} The template detector with camera synthesis solves 510. Almost the whole gap lies in the 233 scenes in which the detector misses the object: there the deployable and true-mask arms solve 12 and 210, against 498 and 503 in the 517 scenes with a correct detection; mask precision matters little. The template detector is itself tied to the training position: it finds the shifted object in 517 of 750 scenes, and in only 10 of 60 at 28\,cm along $y$. A geometric check fixed in advance passes all 517 correct detections and lets 12 misses through; scenes that fail it go to the unwrapped policy, which raises success to 589, one below the bound for a check that knows whether each detection is correct (590). Instance selection finds the object in 732 of 750 scenes, and \arm{S+SYN-I} solves 706, 117 more than \arm{S+SYN-D+G} ($b{:}c=133{:}16$) and 7 fewer than true masks ($20{:}27$, $p=0.38$). Its selection rule was fixed on odd- and evaluated on even-numbered tasks (378 vs.\ 376 of 390 held-out scenes), but its check was revised after offline results had been seen (\cref{sec:fu_shift}), so we re-ran the frozen method on the next ten initial states of each variant: 704 of 750 against 706 for true masks ($19{:}21$, $p=0.87$).

\textbf{Deployable results on swaps.} On O40, deployable perception raises $\pifive$ from 269 to 666 and $\pirl$ from 692 to 931 of 2000. Of the 267 episodes $\pifive$ loses to the true-offset arm of the same process, 201 are wrong-object losses; in the 143 scenes with a correct detection and an error below 5\,mm, $\pirl$ solves 109 with measured and 111 with true offsets (\cref{sec:q4}).

\subsection{State-reading policies: positioning, images and identification}
\label{sec:mstate}
\textbf{Positioning and re-anchoring are complementary; the image is the bottleneck.} On the RPent swap scenes, re-anchoring the state-reading $\pifive$ with real images raises it only from 32 to 44 of 120. A scripted approach that moves the gripper next to the object before handing over to the unwrapped policy (\arm{PP}) solves 42; re-anchoring with the handover after the same approach (\arm{PP-S}) solves 59 ($b{:}c=29{:}12$, $p=0.012$). Both grasp equally often (102/114), so the difference lies in placement: the approach fixes the reach, re-anchoring the transport. The image is the larger lever: replacing only the agent view by a canonical-frame rendering reaches 81, replacing the wrist view as well only 73, and synthesizing the agent view from the camera with true masks 80. A deployed system therefore needs to edit the view of one fixed camera only (\cref{sec:fu_position,sec:fu_images}).

\textbf{Identification remains hard on swaps.} On the swap scenes, deployable synthesis and deployable re-anchoring both solve 41 of 120, the gap concentrating in the 51 scenes in which the detector picks a wrong object for at least one role. LLM pointing did not get around this: on 225 pure-shift scenes the LLM pointed correctly in 166 (73.8\%), and the harness solved 134, or 150 after self-verified retries, below the geometric check without an LLM (173; \cref{sec:fu_verify}). Instance selection without an LLM found the object in 732 of 750 pure-shift scenes.

\begin{table}[t]
\centering
\caption{LIBERO-PRO graded shifts of the grasped object along the table's $x$ or $y$ axis (LIBERO-Object; training position empty): success (\%) per shift with both axes pooled, and per axis over 7--28\,cm. Our rows keep $\pifive$ frozen and, as in~\cite{singh2026ragevla}, count scenes that cannot be solved as failures. Initial states and checkpoints still differ between the two groups (footnotes), so the rows compare operating points, not matched runs.}
\label{tab:shiftcmp}
\footnotesize
\setlength{\tabcolsep}{2.2pt}
\begin{tabular}{@{}lrrrrrrr@{}}
\toprule
 & \multicolumn{4}{c}{Shift, both axes (cm)} & \multicolumn{3}{c}{7--28\,cm} \\
\cmidrule(lr){2-5}\cmidrule(l){6-8}
 & 7 & 14 & 21 & 28 & $x$ & $y$ & All \\
\midrule
\multicolumn{8}{@{}l}{\emph{Published}~\cite{singh2026ragevla}$^a$} \\
$\pi_{0.5}$, official checkpoint & 91.5 & 60.3 & 29.0 & 8.8 & 50.1 & 44.6 & 47.4 \\
RageVLA s1$^b$ & 98.8 & 91.0 & 87.0 & 68.0 & 90.8 & 81.6 & 86.2 \\
\midrule
\multicolumn{8}{@{}l}{\emph{Ours, frozen $\pifive$, deployable}$^c$} \\
\armU{} (unwrapped) & 91.0 & 51.0 & 20.0 & 5.5 & 37.8 & 46.0 & 41.9 \\
\armSD{} (detector, real images) & 70.0 & 40.5 & 36.0 & 15.0 & 38.8 & 42.0 & 40.4 \\
\armSSYN\mbox{\textsf{-D}} (detector) & 79.0 & 66.5 & 62.5 & 47.0 & 81.0 & 46.5 & 63.8 \\
\arm{S+SYN-D+G} (detector, gated) & 96.5 & 81.0 & 69.0 & 48.0 & 88.8 & 58.5 & 73.6 \\
\arm{S+SYN-I} (instance selection) & 99.0 & 97.5 & 87.5 & 69.0 & 93.3 & 83.3 & 88.3 \\
\multicolumn{8}{@{}l}{\emph{Ours, frozen $\pifive$, privileged (simulator ground truth)}} \\
\armS{} (true offsets) & 91.0 & 46.5 & 35.5 & 25.0 & 44.0 & 55.0 & 49.5 \\
\arm{S+CF-a} (rendered view) & 99.5 & 96.5 & 85.5 & 71.5 & 94.0 & 82.5 & 88.3 \\
\armSSYN{} (true masks) & 100 & 97.5 & 86.5 & 72.5 & 94.0 & 84.3 & 89.1 \\
\bottomrule
\end{tabular}\\[2pt]
\parbox{\columnwidth}{\scriptsize $^a$10 tasks $\times$ the first 20 initial states, 200 episodes per axis and shift; openpi checkpoint of $\pi_{0.5}$; 20 of the 200 episodes at 28\,cm along $y$ are reported as infeasible and count as failures. $^b$0.21B parameters, trained on 132{,}610 generated trajectories in which every object and fixture is re-placed at random; not open source. $^c$LeRobot checkpoint; ten initial states for each of the 80 variants at 7--28\,cm: 200 scenes per shift, 400 per axis, 800 in all. The five variants that cannot be solved as shipped (one at 21\,cm along $x$, four at 28\,cm along $y$; 50 scenes) count as failures here; \cref{tab:fu_shift} and the rest of the paper leave them out (750 scenes; \cref{sec:fu_shift}). With 20 initial states per variant, \armU{} solves 91.5, 52.5, 20.0 and 5.3\%. \armSD{} keeps the real images, as \armS{} does, and has no check; its detection errors take it below \armU. \arm{S+SYN-D+G}: \armSSYN\mbox{\textsf{-D}} when a geometric check at step~0 passes, \armU{} otherwise. \arm{S+SYN-I}: the object selected among SAM~3 instances, with repaired templates and a check revised after inspecting offline results; 704 of 800 (88.0\%) on the next ten initial states of each variant.}
\end{table}

\subsection{Comparison with published numbers}
\label{sec:comparison}
To our knowledge, only RageVLA~\cite{singh2026ragevla} reports per-level success on the graded shifts (\cref{tab:shiftcmp}). Like that paper, we count scenes that cannot be solved as failures; initial states and checkpoint format differ, and RageVLA is not open source, so we could not run it on our scenes. Our unwrapped $\pifive$ follows the official curve (equal at 7\,cm, 4--9 points lower at 14--28\,cm). With a consistent agent view, rendered or synthesized with true masks, the frozen policy solves 88.3 and 89.1\%, above RageVLA's 86.2\%. The deployable \arm{S+SYN-I} solves 88.3\%: level with RageVLA at 7, 21 and 28\,cm (99.0 vs.\ 98.8, 87.5 vs.\ 87.0 and 69.0 vs.\ 68.0\%), above it at 14\,cm (97.5 vs.\ 91.0\%) and along $x$ (93.3 vs.\ 90.8\%), and slightly above it along $y$ (83.3 vs.\ 81.6\%). Within these protocol differences, the re-anchored frozen policy matches or exceeds a policy retrained on randomized layouts. The larger difference is in cost: RageVLA generates 132{,}610 trajectories and trains a policy on them, whereas re-anchoring collects no demonstrations and trains nothing. Comparisons on swaps with ECT, Cairn and Tsai et al., whose baselines differ, are given for context in \cref{app:swapcmp}.

\subsection{Gating, cost and the policy in the loop (Q5--Q7)}
\label{sec:mq567}
\textbf{Calling the interface by default suffices.} At zero offset the interface is the identity, and choosing per task in hindsight whether to call it improves on always calling it by only 2.2--7.2 points. An LLM identified the skill type in all 40 tasks and the object instances in 37, but letting it decide whether to re-anchor cost 7.9 points (\cref{sec:q5}).

\textbf{The cost is low.} With real images, the wrapper adds 0.68\,ms per step (the policy step takes 74.85\,ms; $<$1\%); camera synthesis adds about 25\,ms per step; instance selection measures once in 0.64\,s and the template detector in 4.2\,s; pre-alignment takes about 2.2\,s (\cref{tab:cost}).

\textbf{The value of the closed-loop policy depends on the task.} On the 26 O40 tasks the wrapper covers, replaying the nearest transformed demonstration succeeds in 0.42 of episodes, below the closed-loop \armSCF{} (0.79) and \armS{} (0.50); on the simpler SO-100 block task, replay solves 255 of 256 against 231--237 for the re-anchored policy. Whether the closed loop pays off under perturbations during execution is untested (\cref{sec:q7}).

\begin{table}[t]
\centering
\caption{Q8: operating points on the RPent scenes ($\pirl$; successes). LLM cost per episode is API-equivalent; medians.}
\label{tab:ops}
\footnotesize
\setlength{\tabcolsep}{2.2pt}
\begin{tabular}{@{}lccrr@{}}
\toprule
Arm (tier) & LLM use / episode & USD & 120 & 17$^a$ \\
\midrule
\armU{} & -- & 0 & 51 & -- \\
\armS{} (true $\Delta$) & -- & 0 & 70 & 12 \\
\arm{D0} (deployable) & -- & 0 & 57 & -- \\
\arm{H0} (L0) & 1 call, 4.7\,s & 0.010 & 58 & -- \\
\arm{H1} (L0+L1) & 2 calls, 8.9\,s & 0.027 & 62 & 10 \\
\arm{B0} (planner, no memory)$^b$ & $\approx$20 tool calls & 0.57 & -- & 17 \\
\bottomrule
\end{tabular}\\[2pt]
\parbox{\columnwidth}{\scriptsize $^a$The 17 Spatial- and Goal-swap scenes (seed 1) on which \arm{B0} was run; \armS{} and \arm{H1} from one process. $^b$Different batch, RPent's execution stack (5 denoising steps); median session 78\,s, which includes tool execution and is not comparable to LLM time. With per-task memory (pilot, 10 other scenes): 9/10, 0.66\,USD.}
\end{table}

\subsection{Composition with an agentic harness (Q8)}
\label{sec:mharness}
We compare three tiers on the 120 RPent scenes (\cref{tab:ops}). \emph{No LLM:} re-anchoring raises $\pirl$ from 51 to 70 (57 with deployable perception), about half through the start translation and half through the handover; a scripted approach before handing over to the unwrapped policy solves 59. \emph{Two LLM calls:} L0's choice among the detector's candidates matches the detector's own (58 vs.\ 57), since the right object is often not among them (198 of 252 roles covered); a retry after L1's diagnosis reaches 62, as does a blind retry. \emph{Step-by-step planner:} without per-task memory, the RPent planner solved all 17 scenes it was run on; it positions the arm itself, and re-anchored VLA tools did not help it (14 and 13 vs.\ 16 of 16 paired scenes). Its LLM cost, 0.57\,USD per episode, is about twenty times that of the two-call harness (0.027\,USD); on its 17 scenes the two-call harness, true-offset re-anchoring and the planner solve 10, 12 and 17. Judging completion from images instead of reading the benchmark's signal, the two-call harness on $\pifive$ solves 52 of 120 against 54 (\cref{sec:fu_verify}). The tiers are complementary: the cheap ones solve about half of the scenes at a small fraction of the cost, and all 32 episodes that L1 flagged as needing a planner failed (\cref{sec:harness}).

\section{Discussion and Limitations}
\label{sec:discussion}

\textbf{What each system must do.} For a frozen single-position VLA to execute its skill at a new position, \Sys{2} must supply one tuple of identities and offsets per stage at about 5\,mm precision, propose the right object, and re-measure it when it moves; \Sys{1} keeps observations and actions consistent (the handover, pre-alignment where needed, and consistent images in proportion to the policy's reliance on proprioception) and checks from its policy card whether the task is covered. This needs less information and computation than planner-centric or path-guided designs, and it leaves the whole skill to the VLA.

\textbf{When to plan step by step.} Re-anchoring and step-by-step planning stack: the re-anchored VLA tries first, one LLM call after a failure decides whether a retry can help, and the planner takes over only when it cannot. Whether a planner that takes over after objects were pushed or toppled succeeds as often as one that starts fresh is untested (\cref{app:discussion}).

\textbf{Re-anchoring or more data?} Where demonstrations can be regenerated and the policy retrained, wider layout coverage is a strong option, especially for long-horizon tasks; for released checkpoints with fixed weights, re-anchoring needs neither data nor training. The two can in principle be combined: $\pirl$, fine-tuned on more tasks, still gains 22 points from re-anchoring, and re-anchoring can measure how much of a retrained policy's remaining failure is still a frame error.

\textbf{Limitations.}\label{sec:limitations} All experiments are in simulation; the SO-100 arm has ideal actuators, and its execution layer was chosen with outcomes on part of the test scenes (\cref{sec:platforms}); deployable arms assume an exact camera calibration and robot model. The confirmatory experiments cover planar translations of rigid objects; height and rotation are exploratory (\cref{app:extensions}), and the graded shifts cover one suite and one policy. Stage lists and object roles come from the task definitions, and most retry arms read the benchmark's success signal (\cref{sec:privilege}). Instance selection was tested on one suite, and its check was revised after offline results; identification on swaps remains open. Comparisons with retrained methods rest on their published results under other protocols, and the planner comparison has 16--17 paired scenes.

\section{Conclusion}
\label{sec:conclusion}
For VLAs fine-tuned at a single object position, much of the failure after a displacement is a frame error, and the planner already holds the information that corrects it. We turn that information into a geometric interface: once per episode the planner passes the identities and offsets of the grasped object and the target, and kinematic re-anchoring lets the frozen policy execute its whole skill in closed loop at the new position, with no training, no new data and no access to the weights. On 750 pure-shift scenes of LIBERO-PRO, it lifts the frozen $\pifive$ from 335 to 713 with true masks and to 706 with deployable perception that needs no LLM, a result that replicates on 750 new scenes (704 vs.\ 706); counted the same way, both match or exceed a policy retrained on 132{,}610 generated trajectories. A two-call LLM harness on the interface needs about a twentieth of a step-by-step planner's LLM cost. We suggest trying geometric re-anchoring first for frozen VLAs, and reporting it as a low-cost baseline when evaluating planner-centric systems.

\section*{LLM Usage Statement}
The first author used LLM-based assistants for coding, running experiments and writing, and reviewed the resulting code and text. These assistants are separate from the LLMs evaluated as \Sys{2} in \cref{sec:mharness} and in the appendices.

\bibliographystyle{plainnat}
\bibliography{references}

\clearpage
\appendices
\crefalias{section}{appendix}
\crefalias{subsection}{appendix}
\section{Interface and Method Details}
\label{app:method}

\subsection{Interface diagram and properties}
\label{app:props}
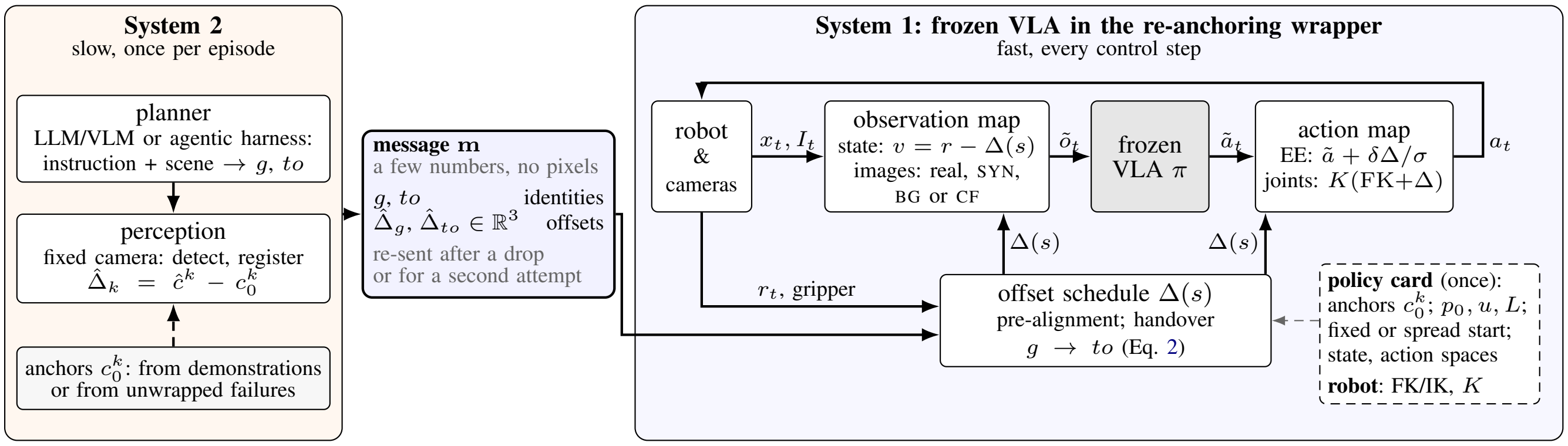
\begin{figure*}[t]
\centering
\begin{tikzpicture}[
  font=\footnotesize,
  box/.style={draw, rounded corners=2pt, align=center, inner sep=2.5pt, fill=white},
  sbox/.style={draw, densely dashed, rounded corners=2pt, align=left, inner sep=2.5pt, fill=white, font=\scriptsize},
  arr/.style={-{Latex[length=2mm]}, thick},
  lab/.style={font=\scriptsize, inner sep=1.5pt},
  ttl/.style={anchor=north, font=\footnotesize\bfseries, align=center},
  >=Latex]
\node[draw, rounded corners=4pt, fill=orange!6, minimum width=3.8cm, minimum height=4.9cm] (s2) at (0,0) {};
\node[ttl] at (s2.north) {System 2\\[-2pt]{\mdseries\scriptsize slow, once per episode}};
\node[box, text width=3.35cm] (plan) at (0,0.95) {planner\\[-1pt]{\scriptsize LLM/VLM or agentic harness:}\\[-1pt]{\scriptsize instruction + scene $\to$ $g$, $to$}};
\node[box, text width=3.35cm] (perc) at (0,-0.4) {perception\\[-1pt]{\scriptsize fixed camera: detect, register}\\[-1pt]{\scriptsize $\hat\Delta_k=\hat c^k-c_0^k$}};
\node[box, text width=3.35cm, fill=black!3, font=\scriptsize] (cal) at (0,-1.75) {anchors $c_0^k$: from demonstrations\\[-1pt] or from unwrapped failures};
\draw[arr] (plan) -- (perc);
\draw[arr, densely dashed] (cal) -- (perc);
\node[draw, thick, rounded corners=3pt, fill=blue!5, text width=2.6cm, align=left, font=\scriptsize] (msg) at (3.55,0.1) {%
\textbf{message} $\msg$\\[-1pt]
\textcolor{black!60}{a few numbers, no pixels}\\[2pt]
$g$, $to$ \hfill identities\\
$\hat\Delta_g$, $\hat\Delta_{to}\in\mathbb{R}^3$ \hfill offsets\\[2pt]
\textcolor{black!60}{re-sent after a drop}\\[-1pt]
\textcolor{black!60}{or for a second attempt}};
\draw[arr] (s2.east |- msg.west) -- (msg.west);
\node[draw, rounded corners=4pt, fill=blue!3, minimum width=10.45cm, minimum height=4.9cm] (s1) at (10.425,0) {};
\node[ttl] at (s1.north) {System 1: frozen VLA in the re-anchoring wrapper\\[-2pt]{\mdseries\scriptsize fast, every control step}};
\node[box, text width=0.95cm, minimum height=1.25cm] (rob) at (5.95,0.75) {robot\\[-1pt]{\scriptsize \& cameras}};
\node[box, text width=2.35cm, minimum height=1.25cm] (wobs) at (8.6,0.75) {observation map\\[-1pt]{\scriptsize state: $v=r-\Delta(s)$}\\[-1pt]{\scriptsize images: real, \SYN,}\\[-1pt]{\scriptsize \BG{} or \CF}};
\node[box, fill=black!10, text width=1.15cm, minimum height=1.25cm] (vla) at (11.0,0.75) {frozen\\[-1pt]VLA $\pi$};
\node[box, text width=2.05cm, minimum height=1.25cm] (wact) at (13.3,0.75) {action map\\[-1pt]{\scriptsize EE: $\tilde a+\delta\Delta/\sigma$}\\[-1pt]{\scriptsize joints: $K(\mathrm{FK}{+}\Delta)$}};
\draw[arr] (rob) -- node[lab, above]{$x_t,I_t$} (wobs);
\draw[arr] (wobs) -- node[lab, above]{$\tilde o_t$} (vla);
\draw[arr] (vla) -- node[lab, above]{$\tilde a_t$} (wact);
\draw[arr] (wact.east) -- (14.75,0.75) node[lab, pos=1, above right]{$a_t$} |- (5.95,1.58) -- (rob.north);
\node[box, text width=3.55cm] (sched) at (10.5,-1.1) {offset schedule $\Delta(s)$\\[-1pt]{\scriptsize pre-alignment; handover $g\!\to\!to$ (Eq.~\ref{eq:handover})}};
\coordinate (xa) at (9.35,0); \coordinate (xb) at (12.3,0);
\draw[arr] (sched.north -| xa) -- node[lab, right]{$\Delta(s)$} (wobs.south -| xa);
\draw[arr] (sched.north -| xb) -- node[lab, left]{$\Delta(s)$} (wact.south -| xb);
\draw[arr] (rob.south) |- node[lab, above, pos=0.72]{$r_t$, gripper} ($(sched.west)+(0,0.16)$);
\draw[arr] (msg.east) -- (5.05,0.1) |- ($(sched.west)+(0,-0.16)$);
\node[sbox, text width=2.3cm] (card) at (14.15,-1.25) {\textbf{policy card} (once):\\ anchors $c_0^k$; $p_0,u,L$;\\ fixed or spread start;\\ state, action spaces\\[2pt] \textbf{robot}: FK/IK, $K$};
\draw[densely dashed, black!60, -{Latex[length=1.5mm]}] (card.west |- sched.east) -- (sched.east);
\end{tikzpicture}
\caption{The geometric \Sys{2}$\to$\Sys{1} interface. Once per episode, \Sys{2} (a planner, either an LLM/VLM or an agentic harness as in \cref{sec:harness}, and a perception module) sends a message $\msg$: the identities of the grasped object $g$ and the placement target $to$, and their offsets $\hat\Delta_g,\hat\Delta_{to}$ from the anchors $c_0^g,c_0^{to}$ at which the frozen policy was demonstrated. \Sys{1} is the unchanged VLA inside a kinematic re-anchoring wrapper that keeps the policy in the closed loop at every control step but changes what it observes (state $x_t$, images $I_t$) and how its actions $\tilde a_t$ are executed. The offset schedule advances with the transport progress $s$, computed from the real end-effector position $r_t$ and the grasp. The wrapper needs a one-time description of the policy (its \emph{policy card}: anchors, demonstration statistics, start type, state and action spaces) and the robot's kinematics. Optional events (re-measurement after a drop, a second attempt) re-send $\msg$.}
\label{fig:interface}
\end{figure*}

\Cref{fig:interface} shows the division of labor between the two systems.
The interface has four properties that make it a candidate first tier for dual-system designs:
\begin{enumerate}
\item \emph{Training-free and black-box.} Only the policy's inputs and outputs are changed; no gradients, no access to the sampler, no fine-tuning.
\item \emph{Identity at zero offset.} With $\Delta=0$ every map in \cref{sec:mmethod} is the identity, so calling the interface on an unperturbed task cannot change the policy's behavior.
\item \emph{Invertible.} The observation side recovers, from the real end-effector position, the virtual position at which the policy believes it is, in closed form (\cref{eq:inverse}).
\item \emph{Cheap.} One measurement per episode; per-step overhead below 1\% of the policy step (\cref{sec:q6}).
\end{enumerate}

\subsection{The eight questions}
\label{app:questions}
A narrow interface is useful only if it is \emph{sufficient}, \emph{robust} and \emph{cheap}, and only if it adds something to the systems it would plug into. We turn these requirements into eight questions; the main text summarizes the answers (\cref{sec:mres}), and \cref{sec:results,sec:harness} give the details:
\begin{itemize}
\item[\textbf{Q1}] \emph{Sufficiency.} Does a translation message restore the demonstrated skill? If failures are frame errors, re-anchoring should approach the success of a \emph{twin} control in which the whole scene is translated back, or the unperturbed success.
\item[\textbf{Q2}] \emph{Precision.} How accurate must $\hat\Delta$ be, and must the anchors come from the demonstrations?
\item[\textbf{Q3}] \emph{Content.} What else must cross the interface---start pre-alignment, the handover, consistent images---and does that depend on what \Sys{1} reads?
\item[\textbf{Q4}] \emph{Division of labor.} With deployable perception, where are the remaining errors: in the semantic fields of $\msg$ (\Sys{2}), its geometric fields, or execution (\Sys{1})?
\item[\textbf{Q5}] \emph{Gating.} Must \Sys{2} decide whether to call the interface, and can an LLM fill the semantic fields?
\item[\textbf{Q6}] \emph{Cost.} What does the interface cost relative to planner-centric alternatives?
\item[\textbf{Q7}] \emph{Policy in the loop.} Does the frozen policy add anything over replaying the transformed demonstrations?
\item[\textbf{Q8}] \emph{Composition.} Inside an agentic harness that drives the same frozen VLA, does a re-anchored VLA tool help the planner, and how do the operating points compare on identical scenes?
\end{itemize}
Q1--Q3 test the hypotheses that motivated the design and were stated before the confirmatory runs (\cref{sec:protocol}); Q4--Q8 are partly exploratory and are labeled as such. \Cref{sec:followup} revisits Q3, Q4 and Q8 for the state-reading policy and extends them to pure position shifts.
\subsection{Kinematic execution layer for under-actuated arms}
\label{sec:klayer}
On a 5-DoF arm, gripper yaw is tied to the base angle, so a translated pose is often unreachable with its original orientation. Unlike relaxed IK~\cite{rakita2018relaxedik}, which trades objectives off in a weighted sum, $K$ solves each joint command in a strict hierarchy: (i)~exact, with pinch-point position error $\le$\,2\,mm and tilt $\theta\le2^\circ$, where $\theta$ is the geodesic angle between achieved and target gripper orientation; (ii)~relaxed, with position $\le$\,2\,mm and $\theta\le\theta_{\max}(d)$, where $\theta_{\max}=20^\circ$ in transit and $5^\circ$ within 1\,cm of the demonstrated grasp; (iii)~the minimum-position-error solution within the same cone; (iv)~a sub-goal fallback. All levels enforce joint limits and a per-step change of at most 0.127\,rad. Two choices matter. The position constraint sits at the pinch point $G$, not at the wrist frame $E$ ($|E-G|=104$\,mm), since tilting about $E$ moves the fingertips by $104\,\mathrm{mm}\cdot\sin\theta$ (18\,mm at $10^\circ$). And the grasp is kept near vertical, so tilt is spent where it does no harm.

\subsection{Image modes}
\label{app:images}
The state map makes the policy believe the object is at its anchor; images may contradict this. We consider four image modes, from deployable to privileged.
\emph{Real images} are passed through: deployable but inconsistent with the re-anchored state.
\emph{Camera-only synthesis} (\SYN) for fixed cameras follows CoRe's compositing~\cite{zhang2026core}: segment out the robot and the displaced object, inpaint the background, re-insert the object at its anchor using depth, and render the robot in its virtual configuration; what is new here is only that the synthesized view is made consistent with the re-anchored state.
\emph{Background re-rendering} (\BG) for a wrist camera keeps the real gripper and object pixels and replaces the rest with the static scene rendered in the canonical frame; it needs a calibrated model of the static scene, not of the object.
\emph{Canonical-frame rendering} (\CF) renders the scene with re-anchored objects shifted by $-\Delta$, all other objects where the original task has them, articulated fixtures at their current opening, and the robot in its virtual configuration; in simulation it is a privileged upper bound, which we also call shadow images.
\subsection{Semantic fields: an LLM}
\label{sec:router}
\textbf{Offline router.} An LLM (Claude Sonnet~5.5) receives the instruction, the list of object names in the scene, and the first agent-view frame of the episode as stored by the rollout logger (a left--right mirror of the true view, \cref{app:router}). It returns, in a fixed JSON schema, the skill type (a single rigid pick-and-place, a fixture operation such as opening a drawer, or other), the object to grasp, the placement target, and whether to call the re-anchoring interface. A text-only variant receives the instruction and object list without the image. Each task is queried three times. The router's outputs were frozen before any ground truth or episode outcome was read, and routing success is computed offline from existing episodes: tasks routed to the interface take the outcome of a re-anchored arm, the others that of the unwrapped policy; a misidentified object counts as a failure (pre-registered).

\textbf{In the closed loop.} In \cref{sec:harness} the LLM fills the semantic fields online, with no tool that can move the arm. At step~0 (\emph{L0}), it receives the agent view in its true orientation with the detector's top three candidates per role drawn as numbered boxes, the instruction and the candidate list, and returns the skill type, the stages and, for each stage, the candidate to grasp and the target. After a failed first attempt (\emph{L1}), a second call receives the final agent and wrist views and an event log (where the gripper first closed, what was lifted, where it was released, why the attempt was aborted), diagnoses the failure, and decides whether to retry with other candidates, to stop, or to hand over to a step-by-step planner if one is available. Both calls use Claude Sonnet~5.5 through a command-line client whose only tool reads the provided images (schemas in \cref{app:router}).

\subsection{Geometric fields: measuring the offset}
\label{app:perception}
On LIBERO-PRO, the offsets are measured once, at the first step, from a fixed 640-pixel perception camera: a template crop per object (one per task, prepared once, cut out with the simulator's segmentation mask) is matched in the image, SAM~2 refines the mask, and the masked depth points are registered to the object's point cloud at its anchor. For the closed-loop LLM of \cref{sec:harness}, the detector returns the top three template peaks per role as candidates, each with its own offset; its own choice is always among them. On the graded shifts of \cref{sec:fu_shift} we also replace template matching by a selection among SAM~3 instances. On the simulated arm, the block is found by color thresholding in a fixed camera. A stable grasp, which triggers the handover, is detected from gripper and proprioceptive signals alone: the close command has been held for several steps, the opening has settled above its empty-grasp value, and the hand has risen. Arms using these modules carry the suffix \mbox{\textsf{-D}} or, with instance selection, \mbox{\textsf{-I}}; arms without either use the simulator's true offsets (at every approach step on LIBERO-PRO; at reset and after a drop on the simulated arm) and detect the grasp from simulator contacts, which isolates the interface from perception. \Cref{sec:privilege} lists what each arm still takes from the simulator.

\subsection{The anchor without demonstrations}
\label{sec:selfcal}
The policy card needs the anchors $c_0^k$. When the demonstrations are not available, \Sys{2} can estimate an anchor from the policy itself: for a policy that has memorized its training position, unwrapped attempts on displaced objects close the gripper near $c_0$ rather than near the object.

\textbf{From several failures.} Writing $G$ for the first-closure point and $o$ for the demonstrated grasp offset, the closure points follow $G\approx a + A\,(c-a)+o$, with an attractor $a$ and a $2\times2$ following matrix $A$ (zero for pure memorization, the identity for perfect visual following). Fitting $a$ to $k$ unwrapped failures gives an anchor estimate $\hat c_0=a$. We evaluate this offline in \cref{sec:q2}.

\textbf{From one failure, in the closed loop.} One attempt cannot identify $A$. We therefore take the first-closure point $G_1$ of a single unwrapped probe: if a movable object lies within 4\,cm of $G_1$ at step~0, its step-0 center is the anchor estimate (the policy closed on whatever stood at its memorized position); otherwise $G_1$ itself. If that object is the commanded one, $\hat\Delta_g=0$, since the policy already follows it. The target anchor is estimated in the same way from the release point. The same estimate supports a \emph{second attempt}: when the first attempt lifts an object other than the commanded one by 3\,cm, or lifts nothing within 300 steps (judged from simulator state, a privileged stand-in for verification by \Sys{2}), the gripper opens, the arm returns to its step-0 pose and the policy tries again, either re-anchored (without the handover) with the anchor estimated from the failed attempt (\arm{FA}) or unchanged (\arm{FR}). We evaluate this in \cref{sec:harness_noLLM}.

\section{Experimental Setup: Details}
\label{app:setup}

\subsection{Platforms and policies}
\label{sec:platforms}
\textbf{Simulated SO-100 arm.} The scene builds on an open-source LeRobot--MuJoCo tutorial~\cite{park2025lerobotmujoco} in MuJoCo~\cite{todorov2012mujoco}. We replaced its arm with the SO-ARM100 model~\cite{knight2024soarm} from MuJoCo Menagerie~\cite{menagerie2022github}, a 5-DoF arm with a parallel gripper, replaced its cup-on-plate task with removing a red block from a plate, and replaced its success test: the block must first be grasped (two-finger contact for 0.15\,s and a lift above 3.5\,cm), and then the block and the pinch point must both end more than 14\,cm from the training position $c_0$, with the block resting on the table, the fingers off it, the gripper open and the block still for 0.5\,s. Episodes last at most 60\,s at 20\,Hz. SmolVLA~\cite{shukor2025smolvla} observes a wrist camera and joint state and outputs absolute joint targets. Our main policy (Grid18) is fine-tuned on 72 scripted demonstrations with the block fixed at $c_0$ and the gripper starting from 72 points of a triangular grid (3.9\,cm spacing) 3.9--17.9\,cm around it. A second policy (F50) is fine-tuned on 50 scripted demonstrations that all start from the simulator's home configuration, to test the role of the start distribution. The 256 main test scenes, stratified by direction and gripper-start distance (3--18\,cm), displace the block by up to 7.4\,cm; the plate stays in place. A fixed 96-scene subset, drawn at random within eight direction strata, is used for ablations. The 256 scenes are not a held-out set for the execution layer of \cref{sec:klayer}: its final form was chosen during development from outcomes on 96 of them, among them the 37 on which the previous layer had failed. We have not evaluated the arms on freshly drawn scenes, so the SO-100 numbers below are not held-out for the execution layer (\cref{sec:limitations}).

\textbf{LIBERO-PRO.} LIBERO-PRO~\cite{zhou2025liberopro} (Franka Panda, operational-space control with end-effector deltas) perturbs object positions in the LIBERO suites. We evaluate two public, unmodified $\pi_{0.5}$ checkpoints whose demonstrations start from a fixed configuration: the LeRobot LIBERO checkpoint of $\pi_{0.5}$~\cite{pi2025pi05}, which reads proprioceptive state tokens, and RLinf's $\pi_{0.5}$~\cite{zang2026rlinfvla} fine-tuned on all 130 LIBERO tasks and used as the base of Harness VLA~\cite{zhang2026harness} and RPent~\cite{rpent2026}, configured without state input. We call them $\pifive$ and $\pirl$. We use four scene sets. \emph{O40} is the official position protocol: 40 tasks, each with one drawn perturbation variant and 50 initial states (2000 episodes), including the 14 tasks whose drawn variant the wrapper does not cover. The \emph{census} is the 90 of LIBERO-PRO's 166 swap variants that a pre-registered census kept (\cref{app:census}), with 10 fresh initial states each. The \emph{RPent scenes} are the 40 tasks of RPent's four position-swap suites (10 per suite), loaded from RPent's own task and initial-state files with seeds 1--3 (120 scenes); \cref{sec:harness} gives their protocol. The fourth, LIBERO-PRO's \emph{graded position shifts} of the grasped object (LIBERO-Object, 7\,cm steps along one table axis, nothing left at the training position), is used in \cref{sec:fu_shift}. \Cref{app:provenance} lists checkpoints, simulation provenance and licenses.

\subsection{Arms}
\label{sec:arms}
\Cref{tab:arms} lists the arms. The main ones are the unwrapped policy (\armU); state and action re-anchoring with pre-alignment and the handover, with real images (\armS); \armS{} with canonical-frame images (\armSCF, privileged); and \armS{} with camera-only synthesis (\armSSYN). The suffix \mbox{\textsf{-D}} denotes the deployable \Sys{2} modules of \cref{sec:perception}; \arm{S+SYN-I}, which selects among SAM~3 instances instead, is deployable as well. The twin control (\textsf{TW}) translates the whole scene so that the objects sit at their anchors and runs the unwrapped policy. For Q7, \textsf{RP} replays the demonstration nearest to the scene, transformed by the same offsets and executed through the same execution layer, without the policy. The arms of \cref{sec:harness} isolate parts of the message (start translation only, a planner-style approach, self-estimated anchors, a second attempt) and the tiers of \Sys{2} (none, one or two LLM calls, a step-by-step planner). The additional arms of \cref{sec:followup} are defined with their tables (\cref{tab:fu_swap,tab:fu_shift}).

\begin{table*}[t]
\centering
\caption{Arms. All keep the policy's weights frozen. ``Uses'': information beyond the scene that the arm needs (anchors and transport statistics come from the demonstrations through the policy card, \cref{sec:card}).}
\label{tab:arms}
\footnotesize
\setlength{\tabcolsep}{3pt}
\begin{tabular}{@{}l >{\raggedright\arraybackslash}p{10.6cm} >{\raggedright\arraybackslash}p{3.4cm} l@{}}
\toprule
Arm & What changes & Uses & Where \\
\midrule
\armU & nothing: the unwrapped policy & -- & all \\
\armS & state and action re-anchoring, start pre-alignment and handover; real images; true offset (LIBERO-PRO: at every approach step; SO-100: at reset and after a drop) & anchors, transport statistics & Q1--Q8 \\
\armSCF & \armS{} with images rendered in the canonical frame (shadow images); privileged in simulation & + static scene model & Q1--Q5 \\
\armSSYN & \armS{} with a camera-only synthesized agent view & + robot model & Q4, \cref{sec:followup} \\
\mbox{\textsf{-D}} (suffix) & offsets measured once at step 0 by the detector; stable grasp detected from gripper signals & -- & Q2, Q4, Q5, Q8 \\
\textsf{TW} & whole scene translated back so that the objects sit at their anchors; unwrapped policy & -- & Q1 \\
\textsf{RP} & nearest demonstration replayed open loop, transformed by the offsets, through the execution layer; no policy & demonstrations & Q7 \\
\midrule
\arm{S-nh} & \armS{} without the handover ($\Delta_{to}:=\Delta_g$); for the state-free $\pirl$ this is start pre-alignment only & anchors & Q8 \\
\arm{PP} & planner-style approach: a scripted move puts the gripper next to the object, then the unwrapped policy runs & -- & Q8 \\
\arm{SC}, \arm{SC-nh} & \armS{} and \arm{S-nh} with anchors estimated from one unwrapped probe (\cref{sec:selfcal}) & \arm{SC}: transport statistics; \arm{SC-nh}: none & Q8 \\
\arm{FR}, \arm{FA} & two attempts: after an aborted first attempt, retry unchanged (\arm{FR}), or re-anchored with the anchor estimated from the failed attempt (\arm{FA}) & none & Q8 \\
\arm{D0}, \arm{HG} & \armSD{} with the detector's own candidate (\arm{D0}) or with the candidate that best matches the true object (\arm{HG}, privileged choice) & anchors, transport statistics & Q8 \\
\arm{H0}, \arm{DR}, \arm{H1} & \arm{D0} with candidates chosen by one LLM call at step 0 (\arm{H0}, tier L0); \arm{D0} plus one blind retry (\arm{DR}); \arm{H0} plus one LLM-diagnosed retry (\arm{H1}, tiers L0+L1) & anchors, transport statistics & Q8 \\
\arm{B0}, \arm{BD}, \arm{BS} & RPent's LLM planner with its original VLA tools (\arm{B0}), or with same-name tools that start from the home pose and translate it by the offset of a planner-measured object position from the demonstrated anchor (\arm{BD}) or from an anchor estimated from one failure (\arm{BS}) & \arm{BD}: anchors & Q8 \\
\bottomrule
\end{tabular}
\end{table*}

\subsection{What each arm is given}
\label{sec:privilege}
Simulation makes it easy to hand an arm more than a deployed system would have, so \cref{tab:privilege} lists, for each group of arms, where every piece of information comes from. Three points matter for reading the results.

\begin{table}[t]
\centering
\caption{Where each group of arms gets its information on LIBERO-PRO. ``Task def.'': read from the benchmark's task definition, an oracle for \Sys{2}'s semantic fields. ``Sim.'': simulator ground truth. The policy card (transport statistics from the demonstrations; anchors as medians over the original tasks' initial states) and the robot's exact kinematic model are available to every re-anchored arm.}
\label{tab:privilege}
\footnotesize
\setlength{\tabcolsep}{2.5pt}
\begin{tabular}{@{}>{\raggedright\arraybackslash}p{2.0cm}>{\raggedright\arraybackslash}p{1.75cm}>{\raggedright\arraybackslash}p{1.75cm}>{\raggedright\arraybackslash}p{2.55cm}@{}}
\toprule
Information & \armS, \armSCF, \arm{S-nh}, \arm{PP} & \mbox{\textsf{-D}}, \arm{D0}, \arm{DR} & \arm{H0}, \arm{H1} \\
\midrule
Stage list, roles & task def. & task def. & task def. \\
Which instance fills a role & task def. & detector (one template per role) & LLM, among the detector's top three \\
Offsets & sim., every approach step & camera, once at step 0$^a$ & camera, once at step 0$^a$ \\
Stable grasp, drop & sim.\ contacts and lift & gripper signals & gripper signals \\
End of a fixture stage that another stage follows & benchmark's goal predicate$^b$ & gripper only & gripper only \\
Images & real; \armSCF: sim.\ render & real & real \\
``First attempt failed'' & sim.\ state (\arm{FR}, \arm{FA}) & benchmark's success check (\arm{DR}) & benchmark's success check (\arm{H1}) \\
\bottomrule
\end{tabular}\\[2pt]
\parbox{\columnwidth}{\scriptsize $^a$Simulated depth with synthetic noise; exact camera intrinsics and extrinsics; detector templates cut out with the simulator's segmentation; the number of instances per object class taken from the scene's entity list; whether the pre-alignment target is reachable computed offline from the true scene. $^b$One task, see text. The planner arms (\arm{B0}, \arm{BD}, \arm{BS}) receive the instruction, the list of object names and camera images, and read no task definition or object pose; RPent's tools back-project noise-free depth with exact calibration and return the environment's termination flag, i.e.\ the benchmark's success signal, after each call. The arms of \cref{sec:followup} are not listed: their deployable arms follow the \mbox{\textsf{-D}} column, their true-offset arms the first column with the gripper-only rule for fixture stages, and \arm{H1-V} and \arm{HI-1} replace the benchmark's success check by an LLM verdict on camera images and the robot's own signals. In \armSSYN, \armSSYN\mbox{\textsf{-D}}, \arm{HI-0} and \arm{HI-1} the agent-view image is synthesized from the camera (in \arm{HI-0} and \arm{HI-1} only when the gate accepts it), and in \arm{HI-0} and \arm{HI-1} the instance comes from an LLM pointing at the image and SAM~3, with the detector as fallback. In \arm{S+SYN-I} it is selected among SAM~3 instances; its reference image of the unshifted scene and its repaired templates also rest on the simulator's segmentation, one template on a frame rendered with the other objects removed.}
\end{table}

\emph{Task structure is an oracle.} In every arm except the planner's, the list of stages and the role of each object (grasped object, target, fixture) are read from the benchmark's task definition and the demonstrations' gripper events. This is the semantic half of the message; a deployed \Sys{2} must derive it from the instruction and the scene. We test that step only in part: offline, an LLM identifies the right object instance in 37/40 tasks, with every disagreement in the 10 multi-stage tasks (\cref{sec:q5}); in the closed loop, an LLM chooses among detector candidates but does not produce the stage list (\cref{sec:harness_light}). Results on multi-stage tasks therefore lean on this oracle the most.

\emph{Events, and one read of the evaluator.} Arms without the suffix \mbox{\textsf{-D}} detect the stable grasp and a drop from simulator contacts; the deployable arms use gripper signals only. The retry arms learn that the first attempt failed from simulator state or from the benchmark's success check, a privileged stand-in for verification by \Sys{2}. A code audit after the runs found one event that read the benchmark's evaluator during the episode. In the arms without \mbox{\textsf{-D}}, a fixture stage that is followed by another stage ended when the task's goal predicate for that fixture became true (the drawer counted as open). In the affected O40 variant this happened in 50/50 episodes of \armS{} and of \armSCF, at the step the drawer crossed its threshold and, by an approximate check, before the gripper-only rule of the deployable arms would have fired. One task has this structure, \emph{open the top drawer and put the bowl inside}: 1 of the 40 O40 tasks, its variants in the census and in B12, and 3 of the 120 RPent scenes. Counting every success of an affected arm on this task as a failure bounds the effect: under O40, \armS{} 793\,$\to$\,755 and 1133\,$\to$\,1098, \armSCF{} 1198\,$\to$\,1151 and 1175\,$\to$\,1127; on the $\pirl$ census, 598\,$\to$\,582 and 742\,$\to$\,724; on the RPent scenes, 70\,$\to$\,68; and for \armS{} on B12 (\cref{tab:deploy}), 52\,$\to$\,34. The bound is loose, since the unwrapped policies already solve 39/50 and 37/50 of the O40 variant without any stage signal. The deployable arms (\armSD, \arm{D0}--\arm{H1}) never read the predicate, and in the audited LIBERO-PRO code it changes behavior in no other task. A re-run with the gripper-only rule covers only $\pifive$ on the affected O40 variant (one process, 50 initial states): \armS{} solves 44/50 with the gripper-only rule and 41/50 with the predicate, \armSCF{} 23/50 and 46/50, and the unwrapped policy 43/50. With real images the predicate signal thus makes no difference on this task; with canonical-frame images it does, and for \armSCF{} the lower bounds above, not the reported counts, are the safe reading. The other affected counts (\cref{tab:main,tab:deploy,tab:swapcmp,tab:routing}) were not re-run and are reported with the predicate rule; the bounds for the $\pifive$ census and for the other B12 arms were not computed, and the retry criteria and the L1 event log were not audited. Every arm of \cref{sec:followup} uses the gripper-only rule.

\emph{On the simulated arm.} A second audit covered the SO-100 arms. The benchmark's success check only ends the episode; no wrapper logic reads it. Five uses of simulator ground truth go beyond what the arm names say. (i)~In every arm, including the deployable combinations, a detected drop triggers a new measurement of the offset from the block's true position, after which the policy grasps again. (ii)~Unless the gripper rule is named, the stable grasp and the drop are detected from simulator contacts and the block's lift; this includes the replay control. (iii)~Canonical-frame wrist images place the block at its true pose relative to the gripper at every step, also in \armSCF\mbox{\textsf{-D}}, which is therefore deployable in its offset, kinematics and grasp modules only. (iv)~The foreground mask of \BG{} is the simulator's segmentation. (v)~The camera measurement of the offset is taken in a frame rendered with the arm set to a parked configuration, not after a real motion. Counting as failures all successes that followed a drop and re-measurement bounds the effect of~(i): 235\,$\to$\,230 of 256 and 86\,$\to$\,85 of 96 for \armSCF, 53\,$\to$\,53 for \armS, 53\,$\to$\,50 for \armSD, 81\,$\to$\,77 for \armSCF\mbox{\textsf{-D}}, 81\,$\to$\,76 for \BG\mbox{\textsf{-D}}, and 92\,$\to$\,92 for the F50 arms. The simulated actuators are ideal position servos without delay, and nothing is randomized at test time. We did not re-run the deployable combinations with a camera re-measurement after a drop or a color-based mask for \BG; the bounds above stand in for that run.

\emph{Selection.} Whether the wrapper \emph{covers} a variant (\cref{app:census}) is decided from the perturbed scene itself: which objects moved, and by how much the handover would be clipped. The census set and the ``covered'' columns are therefore conditional on a filter that a deployed system would have to compute from its own measurements. The O40 totals and the RPent-scene totals are unfiltered.

\subsection{Protocol and statistics}
\label{sec:protocol}
The hypotheses behind Q1--Q3 were formed from exploratory runs. Each later batch, including those of \cref{sec:harness}, was pre-registered: predictions were written, hashed and time-stamped before the first episode, and revisions were appended together with the results seen before them. We report failed predictions (\cref{app:prereg}). Arms are compared on paired episodes; within a process we use exact McNemar tests on discordant pairs ($b{:}c$, wins of the first arm : wins of the second). On LIBERO-PRO the unit of analysis is the task or variant; we report the mean per-unit difference with a bootstrap 95\% interval (10{,}000 resamples), and win/loss/tie counts. Results differ across processes: on the same 256 SO-100 scenes the same arm scored 231--237 in three runs, a cross-batch flip rate of 4.8\% was measured on LIBERO-PRO, and even within one SO-100 process, two runs of the unwrapped F50 policy from identical initial states disagreed on 12/96 scenes. We therefore pair only within a run where possible, mark cross-batch comparisons, and treat differences of a few episodes as noise. Perception modules were tuned on odd- and tested on even-indexed tasks; one earlier deployability set (B12) predates this split and is marked.

\section{Q1--Q7: Detailed Results}
\label{sec:results}

\Cref{tab:glance} summarizes the answers; the subsections give the evidence, and \cref{sec:harness} the same-scene comparison with an agentic harness (Q8).

\begin{table*}[t]
\centering
\caption{Answers at a glance. Counts are successes out of the episodes shown; ``points'' are percentage points. Details and intervals in the subsection of each question.}
\label{tab:glance}
\footnotesize
\setlength{\tabcolsep}{3pt}
\renewcommand{\arraystretch}{1.12}
\begin{tabular}{@{}>{\raggedright\arraybackslash}p{2.2cm} >{\raggedright\arraybackslash}p{5.6cm} >{\raggedright\arraybackslash}p{9.6cm}@{}}
\toprule
Question & Answer & Key evidence \\
\midrule
Q1 Sufficiency & Yes, for most of the skill. & O40: 269$\to$793 ($\pifive$) and 692$\to$1133 ($\pirl$) of 2000; census \armSCF{} at 0.89$\times$ and 0.87$\times$ unperturbed success; SO-100 (\armSCF): 235 vs.\ twin 246 of 256; RPent scenes: 51$\to$70 of 120. \\
Q2 Precision & About 5\,mm; common calibration errors cancel; anchors can come from the policy's failures. & 2 / 5 / 10\,mm error: 87 / 87 / 77 vs.\ 86 of 96; 5\,mm on LIBERO-PRO: 95 vs.\ 95 of 120; anchors from one probe: 13 vs.\ 13 of 40 ($\pifive$). \\
Q3 Content & A scheduled offset (handover); pre-alignment when the virtual start leaves the policy's start tolerance; consistent images in proportion to the policy's reliance on proprioception. & Handover: constant offset 36 vs.\ scheduled offset 76 of 96 (SO-100), $+7.5$ points over start translation alone (RPent scenes); canonical images: $+0.34$ ($\pifive$) vs.\ $+0.16$ ($\pirl$) on the census, pre-registered; pre-alignment: 70 vs.\ 55 of 72 without it ($\pifive$, pure shifts). \\
Q4 Division of labor & Geometry is cheap; perception that proposes the right object is the bottleneck. & 201 of 267 lost episodes: wrong object; with correct detection 109 vs.\ 111 of 143; right object among the top-3 candidates for 198 of 252 roles. \\
Q5 Gating & Call by default; let an LLM fill identities, not the gate. & Outcome-based gating gains at most $+7.2$ points; an LLM gate loses 7.9 points; an LLM choosing among candidates: 58 vs.\ 57 of 120. \\
Q6 Cost & Under 1\% per step with real images, plus one measurement; about 25\,ms per step for camera-only synthesis; seconds of LLM time. & $+0.68$\,ms per step; per episode two LLM calls (8.9\,s, 0.027\,USD); a step-by-step planner spends 0.57\,USD of LLM cost per episode. \\
Q7 Policy in the loop & Yes on LIBERO-PRO, where the policy with consistent images beats replay; not under nominal conditions on the simpler arm task; perturbations untested. & Covered LIBERO-PRO tasks: replay 0.42 vs.\ 0.79 (\armSCF) and 0.50 (\armS); SO-100: replay 255 vs.\ 231--237 of 256. \\
Q8 Composition & A fast, cheap first tier below the planner: no LLM, or two LLM calls per episode at a twentieth of the planner's LLM cost; a capable planner does not need it. & Planner without memory 17/17; with a re-anchored tool 14/16 vs.\ 16/16; on 17 scenes: two-call harness 10, \armS{} 12, planner 17. \\
\midrule
Pure shifts (\cref{sec:fu_shift}) & Consistent images from one fixed camera recover the skill of the state-reading policy; with instance selection, deployable perception comes within one point of true masks. & $\pifive$, 7--28\,cm, 750 scenes: \armU{} 335, \armS{} 396, rendered agent view 706, camera-only synthesis 713 (true masks and offsets); deployable: 510 (template detector), 589 (with geometric check), 706 (instance selection); 750 new scenes: 704 vs.\ 706 with true masks. \\
Self-verification (\cref{sec:fu_verify}) & An LLM can stand in for the benchmark's success signal; LLM pointing identifies the object little better than the template detector. & Verdict agrees with the success check on 106/120 attempts; self-verified harness 52 vs.\ 54 of 120 with the benchmark's signal (\armU{} 32); pure shifts: harness 150 vs.\ 152 of 225 without any LLM and 173 with a geometric check; right object by pointing 166/225, by instance selection without an LLM 732/750. \\
\bottomrule
\end{tabular}
\end{table*}

\subsection{Q1: Is a translation message sufficient?}
\label{sec:q1}

\begin{figure*}[t]
\centering
\includegraphics[width=0.8\textwidth]{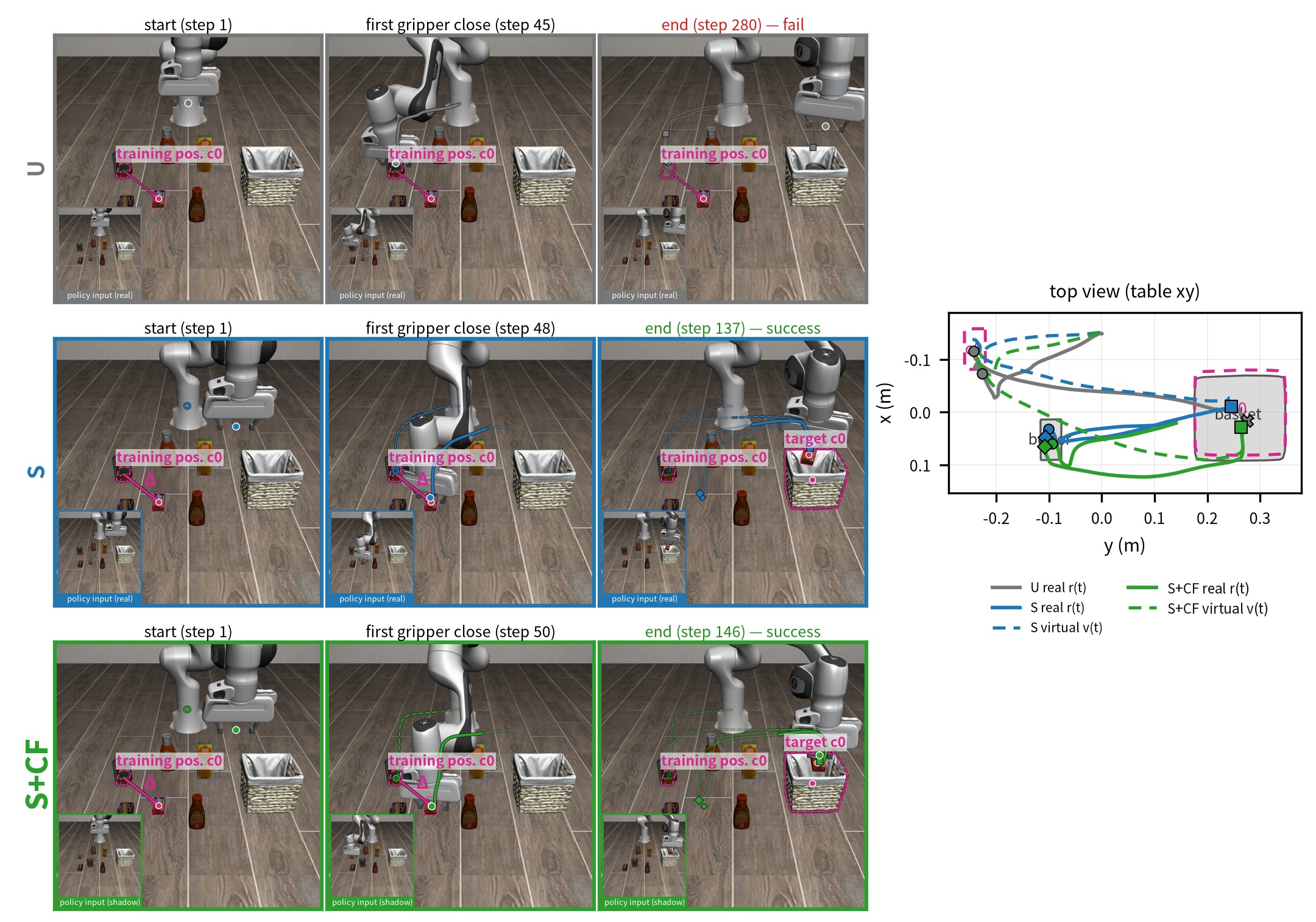}
\caption{One LIBERO-PRO episode with the frozen $\pifive$ (\emph{pick up the butter and place it in the basket}; the butter is moved by 22.4\,cm; same variant, initial state and seed in all rows). Rows: unwrapped (\armU, fails), re-anchored with real images (\armS, succeeds) and with canonical-frame images (\armSCF, succeeds). Columns: start, first gripper closure, end. The unwrapped policy closes its gripper near $c_0$, where the butter no longer is. Right: top view with real paths (solid) and the virtual paths seen by the policy (dashed), which run to $c_0$ as in training; after the grasp the offset is handed over to the basket. Insets: the agent-view image the policy receives (``shadow'': the canonical-frame rendering).}
\label{fig:qual_libero}
\end{figure*}

\textbf{Yes, for most of the skill.} On the SO-100 arm, the frozen Grid18 policy rises from 26/256 to 235/256 with re-anchoring and canonical-frame images (79/96 on the scenes used while developing the execution layer, 156/160 on the others, which the previous layer had already solved; \cref{sec:platforms}), 0.96$\times$ the 246/256 of the twin control in the same run (\cref{tab:main}). \Cref{fig:qual_so100} shows the failure and its correction on one scene. All 21 remaining failures succeed in the twin ($b{:}c=10{:}21$, $p=0.071$), and replaying the nearest demonstration through the same execution layer succeeds in all but one scene (\cref{sec:q7}); the residual failures therefore come from what the policy observes, not from the motion the arm can execute (\cref{sec:q3}).

On the LIBERO-PRO census, the message restores both checkpoints to close to their unperturbed success: $\pifive$ from 145/900 to 781/900 (0.89$\times$ its 88/90 on the unperturbed tasks) and $\pirl$ from 429/900 to 742/900 (0.87$\times$ its 85/90; better on 62 variants, worse on 14, tied on 14; mean per-variant gain $+0.348$ [$+0.262$, $+0.433$]). The $\pirl$ run was a pre-registered replication on a second checkpoint, and the prediction ``$\ge$\,0.8$\times$ unperturbed'' held. \Cref{fig:qual_libero} follows one episode.

Under the official O40 protocol, which also contains tasks the wrapper does not cover, the gains are smaller but large: with real images and true offsets, $\pifive$ rises from 269 to 793 and $\pirl$ from 692 to 1133 of 2000 episodes ($+0.221$ [$+0.106$, $+0.335$] per task for $\pirl$). For $\pifive$ the gain comes from the 26 covered tasks (\armSCF{} 1023/1300, 0.80$\times$ the unperturbed success, at the threshold we had set for refutation); the other 14 tasks gain $+0.06$ [$-0.11$, $+0.25$]. The gain replicates on the scenes of an agentic harness: on RPent's own scene files, $\pirl$ rises from 51/120 to 70/120 with real images and true offsets ($b{:}c=25{:}6$, $p<0.001$; \cref{sec:harness_noLLM}). There, however, $\pifive$ gains less (10/40 to 14/40 with one seed per task; 32/120 to 44/120 with three), which \cref{sec:fu_position} traces to the inconsistency between the re-anchored state and real images.

\textbf{The failure is a frame error in the approach for the policy that reads state, less so for the one that does not.} Without the wrapper, the first grasp of $\pifive$ closes on the true object in 13.8\% of distinguishable episodes, against 49.6\% for $\pirl$; the median per-variant fraction of the displacement that the approach follows is $\kappa_v=0.15$ for $\pifive$ and $0.70$ for $\pirl$ (IQR 0.00--0.47 and 0.39--0.95). Among $\pirl$'s unwrapped failures on covered pick-and-place variants, grasping the wrong object (287/817, 164 of them the object swapped into the training position) is more common than grasping the right object and releasing it more than 5\,cm from the target (114/817); when it grasps the right object, it releases nearer the true target than where the demonstrated transport would put it (only 194/762 episodes are closer to the transport hypothesis). The SO-100 F50 policy is the extreme case: unwrapped, it ignores the displaced block entirely ($\kappa=-0.03$; 91/96 first closures near $c_0$).

\subsection{Q2: How precise must the message be?}
\label{sec:q2}
\textbf{Five millimeters of offset error is free.} On the 96-scene SO-100 subset, adding a random offset error of 2, 5 or 10\,mm to \armSCF{} gives 87, 87 and 77/96, against 86/96 without error; on 12 LIBERO-PRO variants, a 5\,mm error gives 95 vs.\ 95/120 (\cref{tab:deploy}). These tests keep canonical-frame images, so they overestimate the tolerable error for real images.

\textbf{Calibration errors largely cancel.} Re-anchoring uses relative quantities: a 1$^\circ$ joint-zero error that misplaces the SO-100 pinch point by 6.45\,mm (median) changes the executed displacement by only 0.98\,mm. Replacing the offset, kinematics and grasp modules of the SO-100 wrapper with deployable ones (color segmentation, 1$^\circ$ joint-zero and 1\,mm link-length miscalibration, servo quantization, the gripper rule) costs nothing with real images (53 vs.\ 53/96; 50 in the worst case that discounts successes after a drop, when the offset is still re-measured from simulator state, \cref{sec:privilege}).

\textbf{\Sys{2} can calibrate the anchor itself.} Offline, in two independent runs of the Grid18 policy, the attractor of its unwrapped closures lies 1.9 and 2.0\,mm from $c_0$ (following ratio $\kappa\approx0.11$).
Estimating $\hat c_0$ from only $k=5$ unwrapped failures gives a median error of 3.7\,mm, with 96\% of estimates within 10\,mm, inside the tolerance above. A naive one-shot alternative---re-anchoring by the residual between the failed closure and the object---undershoots by roughly $\kappa|\Delta|$ (median error 6.6\,mm), because the policy partly follows the object. In the closed loop on the RPent scenes, anchors estimated from a single unwrapped probe (\cref{sec:selfcal}) were as good as the demonstrated ones for $\pifive$ (13 vs.\ 13/40; anchor error 4.7\,mm where the probe closed on the object at the training position) and harmless for $\pirl$, whose probes follow the object and therefore say little about its anchor (\cref{sec:harness_noLLM}). On LIBERO-PRO, following by $\pifive$ is switch-like rather than proportional: per variant, episodes either follow the object ($\kappa_v\approx0.83$ on translation variants) or do not ($\kappa_v\approx0.06$ on swaps), so the first attempt also tells \Sys{2} which regime it faces.

\subsection{Q3: What else must cross the interface?}
\label{sec:q3}

\begin{figure}[t]
\centering
\begin{tikzpicture}[font=\scriptsize, x=0.93cm, y=3.2cm]
\draw[->] (0,0) -- (0,1.05); \node[rotate=90] at (-0.62,0.5) {success rate};
\foreach \y in {0,0.25,0.5,0.75,1} {\draw (-0.05,\y) -- (0,\y) node[left]{\y};}
\draw (0,0) -- (7.6,0);
\foreach \x/\u/\s/\c/\lab in {0.4/0.1345/0.3965/0.599/{O40\\$\pi_{0.5}$}, 2.3/0.346/0.5665/0.5875/{O40\\$\pi_{\mathrm{RLinf}}$}, 4.2/0.161/0.531/0.868/{census\\$\pi_{0.5}$}, 6.1/0.477/0.664/0.824/{census\\$\pi_{\mathrm{RLinf}}$}} {
  \fill[black!25] (\x,0) rectangle ++(0.4,\u);
  \fill[blue!45] (\x+0.42,0) rectangle ++(0.4,\s);
  \fill[blue!80!black] (\x+0.84,0) rectangle ++(0.4,\c);
  \node[below, align=center] at (\x+0.62,0) {\lab};
}
\fill[black!25] (0.3,1.12) rectangle ++(0.25,0.05); \node[right] at (0.55,1.145) {\armU};
\fill[blue!45] (1.4,1.12) rectangle ++(0.25,0.05); \node[right] at (1.65,1.145) {\armS{} (real images)};
\fill[blue!80!black] (3.9,1.12) rectangle ++(0.25,0.05); \node[right] at (4.15,1.145) {\armSCF{} (privileged)};
\end{tikzpicture}
\caption{Q3: what must accompany the offset depends on what \Sys{1} reads. Canonical-frame images add much more to $\pifive$, which reads proprioceptive state, than to the state-free $\pirl$ (O40: $+0.20$ vs.\ $+0.02$; census: $+0.34$ vs.\ $+0.16$, per-variant difference $-0.18$ [$-0.27$, $-0.09$], pre-registered).}
\label{fig:consistency}
\end{figure}
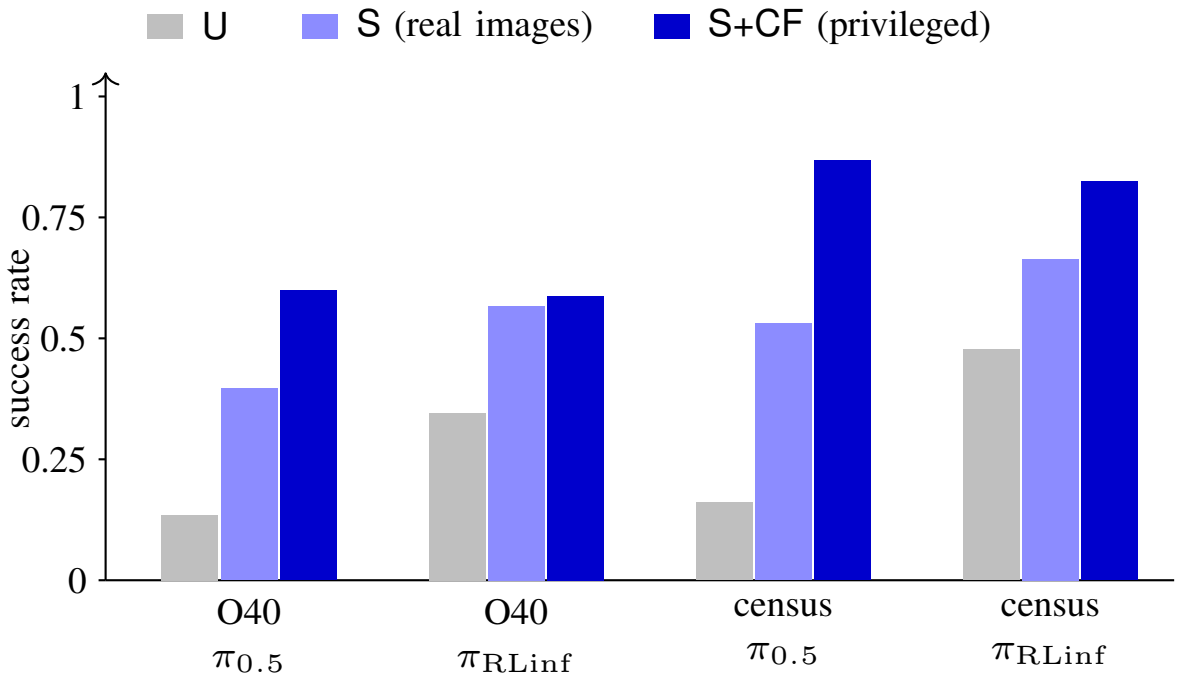

\textbf{The offset must be scheduled: the handover is necessary.} On the SO-100 subset, the components build on each other: 10/96 unwrapped, 36/96 with a constant offset, 59/96 when the offset decays with time after the grasp, 76/96 with the progress-coupled handover and the first ($10^\circ$ wrist-frame) execution layer, and 86/96 with the final pinch-point layer (in another run); the handover alone reaches 50/96. On LIBERO-PRO, re-anchoring without the handover fell below the unwrapped $\pifive$ in a screening run (2/60 vs.\ 14/60): the policy carried the object to the target's training position. On the RPent scenes the handover adds $+7.5$ points [$+0.0$, $+15.0$] to translating the start alone, for the state-free $\pirl$ too ($b{:}c=11{:}2$, $p=0.022$; \cref{sec:harness_noLLM}).

\textbf{Whether the start must be pre-aligned depends on how far the virtual start lies from the demonstrated one.} We trained F50 from a single home configuration to test whether a fixed start makes pre-alignment necessary. It does not: with the block displaced by up to 7.4\,cm, re-anchoring recovers 92/96 with or without pre-alignment ($b{:}c=2{:}2$; our pre-registered prediction of a gain failed). Pre-alignment becomes necessary once the start is also displaced (90 vs.\ 72/96, $b{:}c=21{:}3$, $p=3\times10^{-4}$). Pooling the 1{,}056 F50 episodes in which the policy sees the block at its training position, success is 825/878 (94\%) when the virtual start lies within 7.5\,cm of the demonstrated start, 44/51 (86\%) at 7.5--15\,cm and 80/127 (63\%) beyond 15\,cm (logistic $d_{50}=26.8$\,cm [22.0, 35.3]); position, not orientation, predicts failure. On LIBERO-PRO, a cabinet-swap variant shows the other end: pre-alignment alone, akin to a planner restaging the arm, raises it from 0/50 to 26/50, and full re-anchoring to 47/50. At LIBERO-PRO's 17--27\,cm displacements $\pifive$ fails almost always without pre-alignment, more than F50's tolerance would suggest; we attribute the difference to state and action representation, which this experiment does not separate. Moving the gripper next to the object, as a planner would, is no better than translating the start by the offset (59 vs.\ 61/120 for $\pirl$ on the RPent scenes; \cref{sec:harness_noLLM}).

An implementation defect gave an unplanned ablation of the same point. In a first deployable run, a stall test aborted pre-alignment after three steps. On the 143 scenes with accurate detection, the state-reading $\pifive$ collapsed to 13/143 (\armS: 96/143), whereas the state-free $\pirl$ was unaffected (110 vs.\ 111/143). After the fix, $\pirl$'s deployable success barely changed (931 vs.\ 953/2000), whereas $\pifive$'s rose from 390 to 666/2000.

\textbf{Pre-alignment could not be folded into the approach.} Pre-alignment spends about 2\,s before the policy's first query (\cref{tab:cost}), so we tested whether the offset can instead be absorbed while the policy approaches the object: the offset is ramped in with the gripper's progress along the demonstrated approach (with three ramp lengths), with time, or up to a fixed share of the approach distance, with the rest pre-aligned. We compared these on 72 development scenes of the graded shifts (\cref{sec:fu_shift}; 36 variants of the odd-numbered tasks, two initial states each), with true offsets and a consistent view synthesized from the camera, so that images do not confound the comparison. Pre-alignment solved 70; skipping it solved 55, and the ramps 53--66, while saving a median of about 10 to 41 scripted steps (0.5--2\,s at 20\,Hz). The losses concentrate at 14--21\,cm, where the offset has a large component across the approach direction or points against it, and in failed ramp episodes the gripper first closes 33--44\,mm to the side of the object (11--16\,mm in successes). No design came within 3 successes of pre-alignment, the pre-registered bar for running a held-out test. On 450 of the 750 scenes of \cref{tab:fu_shift}, compared only after this choice, the shortest progress ramp, which falls back to pre-alignment where the offset points too far against the approach, was level with pre-alignment (433 vs.\ 429). The wrapper therefore keeps pre-alignment: $\pifive$ needs it even when its images are consistent.

\textbf{Image consistency matters more when \Sys{1} reads proprioception.} Re-anchoring tells the state channel that the object is at its anchor; real images say otherwise. The cost of this contradiction depends on the policy (\cref{fig:consistency}). Under O40, canonical-frame images add $+0.20$ to $\pifive$ (1198 vs.\ 793/2000) but only $+0.02$ [$-0.09$, $+0.13$] to $\pirl$ (1175 vs.\ 1133); our pre-registered prediction had been the opposite. We then tested the reversed prediction prospectively on the census: shadow images still help $\pirl$ ($+0.160$ [$+0.087$, $+0.234$]) but less than $\pifive$ ($+0.337$); the per-variant difference is $-0.177$ [$-0.267$, $-0.087$], as pre-registered, with the same sign in all four suites. Part of the gap may reflect $\pirl$'s higher baseline, although canonical images recover a smaller share of the failures that remain under \armS{} (48\% vs.\ 72\%, a post-hoc pooled ratio). On the SO-100 arm, whose policy reads joint state, real wrist images lose 33 of 86 successes. Re-rendering only the background recovers them (87 vs.\ 87/96 with canonical rendering in the same run); with all modeled calibration errors it reaches 81 and 75/96 in two runs, against 49 and 52/96 with real images (its foreground mask is still the simulator's segmentation). A full twin rendering reaches only 62 and 61/96, mostly because its block does not follow the real one.

\textbf{Images can also hurt.} On the 14 O40 tasks the wrapper does not cover, canonical images lower $\pirl$'s success relative to real images ($-0.166$; $b{:}c=27{:}143$ at the episode level), and relative to the unwrapped policy ($-0.101$ [$-0.316$, $+0.110$]). Calling the interface with an image mode that is inconsistent with the task's structure is worse than calling it with real images.

\textbf{On under-actuated arms, the interface needs an execution layer.} On ten hard SO-100 scenes, relaxing tilt about the wrist frame recovered 1/10 at $20^\circ$ and 3/10 at $30^\circ$; the same relaxation about the pinch point recovered 7/10. Offline, the pinch-point constraint makes approach and grasp feasible in 256/256 scenes at $\theta_{\max}=10^\circ$, whereas with the wrist-frame constraint 35 transport paths remain infeasible at $20^\circ$. Over the $10^\circ$ wrist-frame layer, the final layer gains 234 vs.\ 218/256 in one pair of runs ($p=0.007$), but only about 8 net scenes across processes. The residual failures are predicted by the orientation gap between the start and the nearest demonstrated start (AUC 0.88 [0.80, 0.94]), not by the distance to it (0.59). Moving the gripper to the nearest demonstrated start first does not help (236 vs.\ 231/256 in the same run), yet replaying that demonstration succeeds in all 59 scenes whose start orientation the arm cannot reproduce: orientation coupling limits the states the policy observes, not the motions the arm can execute.

\subsection{Q4: With deployable perception, where are the errors?}
\label{sec:q4}

\begin{table}[t]
\centering
\caption{Q4: deployable \Sys{2} modules (successes). \mbox{\textsf{-D}}: offsets measured once from a camera, grasp detected from gripper signals.}
\label{tab:deploy}
\footnotesize
\setlength{\tabcolsep}{2.2pt}
\begin{tabular}{@{}lccc@{}}
\toprule
Arm & SO-100 & \multicolumn{2}{c}{LIBERO-PRO O40 (2000)} \\
 & 96 scenes & $\pifive$ & $\pirl$ \\
\midrule
\armU & 10 & 269$^\dagger$ & 692$^\dagger$ \\
\armS{} (true $\Delta$, real images) & 53 & 795 & 1133$^\dagger$ \\
\armSD & 53$^e$ & 666 & 931 \\
\quad \armSD, accurately detected scenes & -- & 87/143 & 109/143 \\
\quad \armS, same scenes & -- & 99/143 & 111/143$^\dagger$ \\
\armSCF{} (privileged images) & 86 & 1198$^\dagger$ & 1175$^\dagger$ \\
\quad offset error 2\,/\,5\,/\,10\,mm & 87\,/\,87\,/\,77 & -- & -- \\
\armSCF\mbox{\textsf{-D}} / \BG\mbox{\textsf{-D}} & 81 / 81, 75 & -- & -- \\
\midrule
\multicolumn{4}{@{}l}{\emph{B12: 12 variants $\times$ 10}$^f$} \\
\armS{} / \armSD & -- & 52 / 52 & -- \\
\armSSYN{} true masks / \mbox{\textsf{-D}} & -- & 91 / 70 & -- \\
\armSCF{} / +5\,mm offset error & -- & 95 / 95 & -- \\
\bottomrule
\end{tabular}\\[2pt]
\parbox{\columnwidth}{\scriptsize SO-100: several runs on the same 96 scenes. LIBERO-PRO: $^\dagger$different batch from the \mbox{\textsf{-D}} arm of the same column; other O40 entries pair within a process. $^e$Adds 1$^\circ$ joint-zero and 1\,mm link-length miscalibration and servo quantization; with all modeled errors for \BG\mbox{\textsf{-D}} (two runs). The SO-100 \mbox{\textsf{-D}} arms still re-measure the offset from simulator state after a drop; \armSCF\mbox{\textsf{-D}} renders the block at its true pose and \BG{} uses the simulator's segmentation (\cref{sec:privilege}). $^f$\armS, \armSD{} and \armSSYN\mbox{\textsf{-D}} from one process; the other B12 entries from earlier runs on the same scenes. Eight of the 12 variants belong to the perception module's development split, so these entries are optimistic. The \armSSYN{} entries were obtained before a defect in the synthesis (depth holes rendered as robot) was fixed; \cref{sec:fu_images} repeats the comparison with the corrected synthesis on other scenes.}
\end{table}

With deployable \Sys{2} modules, re-anchoring raises $\pirl$ from 34.6\% to 46.6\% ($+0.119$ [$+0.027$, $+0.210$] per task, cross-batch) and $\pifive$ from 13.5\% to 33.3\% (\cref{tab:deploy}). The deployable $\pifive$ trails its true-offset counterpart in the same process by 6.5 points ($-0.065$ [$-0.145$, $+0.005$]; 138 wins, 267 losses at the episode level). We classified every lost episode.

\textbf{Most losses are semantic, not geometric.} Of the 267 episodes $\pifive$ loses to the true-offset arm, 201 come from the perception module locking onto the wrong object, 32 from an offset error above 10\,mm, 27 from an offset that went stale because the object was pushed during the approach, and 7 from other causes. Two variants in which the \emph{target} was misidentified (a cabinet taken for a wine rack or a stove; a plate taken for another bowl) account for 93 of the net 129 lost episodes (a post-hoc split). For $\pirl$, misidentification accounts for 241 of the 347 episodes lost to the true-offset arm (cross-batch).

\textbf{When the semantic fields are right, the geometric message is as good as ground truth.} On the 143 scenes in which detection was correct and the offset error below 5\,mm, deployable $\pirl$ matches the true-offset arm (109 vs.\ 111/143; the unwrapped policy reaches 82). For $\pifive$ the remaining gap on these scenes (87 vs.\ 99/143) comes entirely from one variant in which the object is pushed during the approach; without it, the two arms tie at 64/104.

\textbf{The binding constraint is recall, not choice.} On the RPent scenes we let the detector propose its top three candidates per role (\cref{sec:harness_light}). The right object was among them for only 198 of 252 roles (78.6\%); in 14 of the 17 scenes that the true-offset arm won and the deployable arm lost, no candidate covered it. Choosing among the candidates by LLM (58/120) or even by ground truth (56/120) did not improve on the detector's own choice (57/120). Whether the same holds for the O40 losses above, we have not checked.

\textbf{A wrong message is worse than none.} In one task the stove was misidentified in 41 of 50 episodes; the completed pre-alignment then carried the arm to the wrong place, and deployable success on the five non-grasping variants fell to 22/250 for $\pifive$ and 23/250 for $\pirl$, against 50/250 for both with the earlier version whose pre-alignment had stalled (and which therefore behaved like the unwrapped policy; unwrapped $\pifive$: 52/250).

\textbf{Implication for the division of labor.} The geometric half of the message is cheap and robust; the semantic half is the bottleneck, and within it, proposing the right object at all. Identifying the right object and target is exactly what a \Sys{2} planner is for; a planner that points at the object in the image itself, as RPent's does, is not limited by the recall of a template detector, and on pure shifts neither is a selection among segmented instances that uses no LLM (\cref{sec:fu_shift}). The stale-offset losses call for the optional re-measurement event of \cref{sec:message} during the approach, which our implementation does not yet use. Canonical images can also remove identity confusion that the policy itself suffers from: in a scene from our height study that contains two identical bowls, the unwrapped $\pifive$ grasped the wrong bowl in 46/250 episodes, the real-image arm in 19/250, and the canonical-image arm never (0/250; \cref{app:extensions}).

\textbf{Synthesized images.} With correct masks, camera-only synthesis matches canonical rendering of the agent view (91 vs.\ 92/120). With deployable perception it improves on real images in the same process (70 vs.\ 52/120, $b{:}c=36{:}18$, $p=0.020$), although the task-level interval includes zero and the set overlaps the perception module's development split.

\subsection{Q5: Must \Sys{2} decide when to call the interface?}
\label{sec:q5}

\begin{table}[t]
\centering
\caption{Q5: routing the interface (successes out of 2000, O40). \arm{R-all}: always call. \arm{R-oracle}: call on tasks the wrapper covers. \arm{R-gain}: call where the arm beat \armU{} (uses outcomes; an upper bound). \arm{R-LLM}: pre-registered LLM router (image + instruction + object list); a misidentified object counts as a failure.}
\label{tab:routing}
\footnotesize
\setlength{\tabcolsep}{3.2pt}
\begin{tabular}{@{}llrrrr@{}}
\toprule
Policy & Arm & \arm{R-all} & \arm{R-oracle} & \arm{R-gain} & \arm{R-LLM} \\
\midrule
$\pirl$ & \armS & 1133 & 1088 & 1206 & 928 \\
 & \armSCF & 1175 & 1246 & 1318 & 941 \\
 & \armSD & 931 & 932 & 1028 & 773 \\
\midrule
$\pifive$ & \armS & 793 & 780 & 852 & 707 \\
 & \armSCF & 1198 & 1159 & 1242 & 910 \\
 & \armSD & 666 & 664 & 738 & 584 \\
\bottomrule
\end{tabular}\\[2pt]
\parbox{\columnwidth}{\scriptsize Routed arms and \armU{} come from different batches (cross-batch flip rate 4.8\%).}
\end{table}

\textbf{Gating matters little; call by default.} Because the interface is the identity at zero offset and re-anchoring rarely hurts on covered tasks, the decision whether to call it is worth little (\cref{tab:routing}). Across six policy--arm pairs, even the outcome-based upper bound \arm{R-gain} improves over always calling by at most 7.2 points (+2.2 to +7.2). Routing by the wrapper's coverage labels changes deployable success by at most 0.1 points ($+0.001$ [$-0.036$, $+0.043$] for $\pirl$), because on the 14 uncovered tasks the deployable arm and the unwrapped policy differ by one or two episodes in total. The only notable oracle gain is for $\pirl$ with canonical images ($+0.035$), where images hurt on uncovered tasks (\cref{sec:q3}).

\textbf{An LLM fills the semantic fields reliably, but should not gate.} The pre-registered LLM router classifies the skill type correctly in 40/40 tasks, identifies the object instance in 37/40, and gives the same decision in all three repeats for 40/40 tasks, at a median of 2.5\,s per call. Its routing, however, follows a conservative specification of what the wrapper covers and agrees with the coverage labels in only 23/40 tasks; it therefore withholds the interface from tasks where it would help, and lowers success relative to always calling, including with deployable perception on $\pirl$ (773 vs.\ 931/2000, $-7.9$ points [$-16.5$, $-0.6$]). The disagreements that remain after a revised prompt (\cref{app:router}) stem from geometric conditions the planner cannot see---handover clipping (7 tasks), invalid initial states (2), an object rotation (1), and a task goal the instruction does not state (1). Such checks belong on the \Sys{1} side of the interface, which knows its own policy card. In the closed loop, an LLM that picks among the detector's candidates chooses a box on the right object about as often as the detector itself (192 vs.\ 186 of 198 covered roles) and leaves success unchanged (58 vs.\ 57/120; \cref{sec:harness_light}). We therefore call the interface by default and leave \Sys{2} to identify the object and target.

\subsection{Q6: What does the interface cost?}
\label{sec:q6}

\begin{table}[t]
\centering
\caption{Q6: cost of the interface compared with planner-centric and guidance-based alternatives. LLM costs are API-equivalent (list prices; our runs used a subscription).}
\label{tab:cost}
\footnotesize
\setlength{\tabcolsep}{3pt}
\begin{tabular}{@{}lr@{}}
\toprule
Item & Cost \\
\midrule
\multicolumn{2}{@{}l}{\emph{Ours} (A100 unless noted)} \\
Policy step, \armS{} / \armSD{} & 74.85 / 75.48\,ms \\
\quad added per step (same process)$^e$ & $+0.68$\,ms, $<$1\% \\
Wrapper arithmetic per step$^b$ & $\approx$\,0.015\,ms \\
Camera-only synthesis per step, median$^b$ & 24.6\,ms \\
Offset measurement, once per episode$^a$ & 5.75\,s \\
\quad template detector, same run$^b$ & 4.2\,s \\
\quad instance selection, same run$^b$ & 0.64\,s \\
Pre-alignment, before first query & 44 steps, $\approx$\,2.2\,s$^c$ \\
LLM router, per call (offline) & 2.5--3.1\,s \\
L0 call at step 0, median & 4.7\,s; 0.010\,USD \\
L0+L1 harness, per episode, median$^d$ & 2 calls; 8.9\,s; 0.027\,USD \\
\midrule
\multicolumn{2}{@{}l}{\emph{Step-by-step planner, measured by us} (RPent, Claude Sonnet 5.5)} \\
Session, no memory, median (17 ep.) & 78\,s; 0.57\,USD \\
Session, with memory, median (10 ep.) & 77\,s; 0.66\,USD \\
VLA share of physical tool calls & 8.3--12.1\% \\
\midrule
\multicolumn{2}{@{}l}{\emph{Reported by others}} \\
RPent Codex planner, per episode~\cite{rpent2026} & 344--529\,s \\
Harness VLA \texttt{vla\_act} call share~\cite{zhang2026harness} & 15.8\% \\
Cairn, per chunk (B200)~\cite{kratimenos2026cairn} & 128 $\to$ 190\,ms \\
\bottomrule
\end{tabular}\\[2pt]
\parbox{\columnwidth}{\scriptsize $^a$Includes simulated segmentation rendering, which a real camera would not need. $^b$RTX~4090. $^c$At 20\,Hz. $^d$LLM wall-clock only; planner rows give the whole session, including tool execution, and are not comparable to it. $^e$Estimate paired by scene, 95\% CI [$-2.39$, $+3.42$]\,ms; it need not equal the difference of the two values in the row above, which are computed per arm.}
\end{table}

With real images, the interface adds less than 1\% to the policy step and one measurement per episode (\cref{tab:cost}), which takes 0.64\,s with the instance selection of \cref{sec:fu_shift} on the workstation. Camera-only synthesis of the agent view (\cref{sec:fu_images}) is the expensive mode: a median of 25\,ms per step on the workstation, about a third of a policy step. Its \Sys{2} side costs seconds per task: one LLM call at step 0 takes a median of 4.7\,s and 0.010\,USD, and the two-call harness of \cref{sec:harness_light} 8.9\,s and 0.027\,USD per episode. A step-by-step planner on the same scenes spends 0.57\,USD per episode, about twenty times the LLM cost, and calls the VLA for 8--12\% of its physical actions; RPent's documentation lists mean episode times of 344--529\,s for its Codex-planned configurations~\cite{rpent2026}. Guidance in the denoiser adds about half a policy step per chunk and requires white-box access. These systems do more than re-anchoring---they handle instruction changes, obstacles and rotations, and on the scenes we tested they succeed more often (\cref{sec:harness})---so the comparison is of operating points, not of methods.

\subsection{Q7: Does the policy earn its place in the loop?}
\label{sec:q7}
If a frozen policy only replays its demonstrations in the wrong frame, replaying the transformed demonstrations without it might do as well. On LIBERO-PRO the policy earns its place: on the 26 covered O40 tasks, replaying the nearest demonstration reaches 549/1300 (0.42), against 0.79 for \armSCF{} and 0.50 for \armS{} ($-0.07$ [$-0.27$, $+0.13$] for replay against \armS); the replay arm selects one demonstration per task, so its result depends on which one, and the transform itself costs replay 14 points on unperturbed tasks (147 vs.\ 110/260). On the simpler SO-100 task it does not: open-loop replay of the nearest demonstration, transformed by the true offset and executed through the same execution layer, succeeds in 255/256 scenes, against 231--237/256 for the re-anchored policy in three runs; the single replay failure is a plate dragged 116\,mm during transport. On this task, therefore, the transform and the kinematic layer carry the gain, and the policy adds nothing under nominal conditions. We read this as follows: under nominal conditions and a single position, re-anchoring is a zero-data form of demonstration transfer; the policy must earn its place in the loop under perturbations that open-loop replay cannot handle---a pushed object, a failed first grasp, a moving target---which we have not yet tested.

\section{Composition with an Agentic Harness (Q8): Details}
\label{sec:harness}

Planner-centric harnesses reach high success on LIBERO-PRO by letting an LLM agent move the arm and call the VLA only for contact. To compare operating points rather than numbers obtained under different protocols, we ran our arms on the harness's own scenes, from no language model at all (\cref{sec:harness_noLLM}), through two LLM calls per episode (\cref{sec:harness_light}), to a step-by-step planner with and without our re-anchored VLA as a tool (\cref{sec:harness_planner}).

\subsection{Setting}
\label{sec:harness_setting}
RPent~\cite{rpent2026}, the open-source implementation of Harness VLA, uses our $\pirl$ checkpoint (identical file hashes and normalization statistics) and ships the task and initial-state files of its four position-swap suites. Its task files are byte-identical to LIBERO-PRO swap variants, but its initial states differ from ours, so O40 and census numbers do not carry over to its scenes. Our runner loads its files for the 40 tasks (10 per suite) with seeds 1--3 (120 scenes); seed 0 is reserved for calibration probes. Because of simulator library versions, 22 of the 120 scenes reset with an object more than 1\,mm from its pose in RPent; we report results without them as a sensitivity check.

The planner is RPent's Claude Code backend with Claude Sonnet~5.5 at default settings (at most 100 tool calls and 10{,}000 environment steps per episode). RPent queries the VLA with 5 denoising steps instead of our 10; on the 40 tasks with seed 1, using 5 steps changed our \armU{} by $-1/40$ and \armS{} by $-2/40$, within noise. RPent's current release evaluates only with per-task memory. For memory-free runs we added a switch that loads none and verified, on all 1{,}212 planner requests of those runs, that none of 20 memory snippets appeared, whereas they did appear in requests with memory. LLM costs are API-equivalent, recomputed from the raw responses at list prices; the runs used a subscription. \Cref{app:harness} gives the details.

\subsection{Re-anchoring without a language model}
\label{sec:harness_noLLM}

\begin{table}[t]
\centering
\caption{Q8, no language model: arms on the RPent scenes (successes; true offsets, real images; \cref{tab:arms}). $\pifive$ was run with seed 1 only.}
\label{tab:rpent_noLLM}
\footnotesize
\setlength{\tabcolsep}{4pt}
\begin{tabular}{@{}lcc@{}}
\toprule
Arm & $\pirl$ & $\pifive$ \\
 & 120 scenes & 40 scenes \\
\midrule
\armU{} (unwrapped) & 51 & 10 \\
\arm{PP} (planner-style approach) & 59 & -- \\
\arm{S-nh} (start translation only) & 61 & 13 \\
\armS{} (with handover) & 70 & 14 \\
\arm{SC-nh} (anchors from one probe) & 60 & 13 \\
\arm{SC} (same, with handover) & 64 & -- \\
\bottomrule
\end{tabular}
\end{table}

\textbf{Re-anchoring transfers to the harness's scenes.} With real images and true offsets, re-anchoring raises $\pirl$ from 51/120 to 70/120 ($+15.8$ points [$+4.2$, $+28.3$]; $b{:}c=25{:}6$, $p<0.001$; \cref{tab:rpent_noLLM}). About half of the gain comes from translating the start by $\Delta_g$, which for this state-free policy is all that re-anchoring does before the grasp (\arm{S-nh}: 61/120, $+8.3$ points [$-0.8$, $+18.3$]), and half from the handover to the target (\armS{} $-$ \arm{S-nh}: $+7.5$ [$+0.0$, $+15.0$]; $b{:}c=11{:}2$, $p=0.022$). A planner-style approach, in which a scripted move places the gripper next to the object, at the planner's typical approach offset, before the unwrapped policy takes over (\arm{PP}), reaches 59/120 ($+6.7$ [$-4.2$, $+18.3$]): moving the arm to the object is no better than translating the start, and neither replaces the handover. Without the 22 scenes whose reset differs from RPent's, the differences to \armU{} are $+19.4$ (\armS), $+8.2$ (\arm{S-nh}) and $+4.1$ points (\arm{PP}). Per suite, \armU{} solves 17, 23, 10 and 1 of 30 Spatial, Object, Goal and Long scenes, close to the 59 and 78\% that RPent reports for $\pirl$ alone on Spatial and Object in its own execution stack, and lower on Goal and Long (42 and 14\%); \armS{} solves 19, 27, 18 and 6 of 30.

\textbf{The state-reading $\pifive$ gains less here.} On the 40 tasks with seed 1, $\pifive$ rises from 10/40 to 14/40 (\arm{S-nh}: 13/40). With one seed per task the interval is wide, and the gain is much smaller than under O40 (\cref{tab:main}); \cref{sec:fu_position} repeats the comparison with three seeds and traces the difference to the images.

\textbf{Anchors from one failure.} Replacing the demonstrated anchors by anchors estimated from one unwrapped probe per task (seed 0; \cref{sec:selfcal}) costs nothing measurable. For $\pifive$, whose probe closed on the object swapped into its training position in 10 of 40 tasks (median anchor error 4.7\,mm on those, 16.8\,mm at the 90th percentile), \arm{SC-nh} matches \arm{S-nh} (13 vs.\ 13/40, $b{:}c=2{:}2$). For $\pirl$ the probes never closed on such an object (0/40): the policy follows the object, so the estimated anchors lie a median 0.13\,m from the demonstrated ones and carry little information. They are harmless where the policy follows anyway (\arm{SC-nh} $-$ \arm{S-nh}: $-0.8$ points [$-6.7$, $+5.0$]) but cost some success through the handover (\arm{SC} $-$ \armS: $-5.0$ [$-15.0$, $+4.2$]). A second attempt re-anchored with the anchor estimated from the failed first attempt (\arm{FA}) adds little over a blind retry (\arm{FR}): $+5.0$ points [$0.0$, $+12.5$] for $\pifive$ (12 vs.\ 10/40, $b{:}c=2{:}0$) and $+1.7$ [$0.0$, $+4.2$] for $\pirl$.

\subsection{Two LLM calls: a light harness}
\label{sec:harness_light}

\begin{table}[t]
\centering
\caption{Q8, two LLM calls: the light harness on the RPent scenes ($\pirl$, deployable perception; successes). Covered: scenes whose task structure the wrapper covers.}
\label{tab:light}
\footnotesize
\setlength{\tabcolsep}{3pt}
\begin{tabular}{@{}lrrrr@{}}
\toprule
Arm & All & Covered & Single-stage & Spatial \\
 & 120 & 81 & 90 & 30 \\
\midrule
\arm{D0} (detector's choice) & 57 & 46 & 51 & 18 \\
\arm{HG} (ground-truth candidate) & 56 & 45 & 51 & 18 \\
\arm{H0} (L0: LLM choice) & 58 & 46 & 52 & 18 \\
\arm{DR} (\arm{D0} + blind retry) & 62 & 49 & 54 & 20 \\
\arm{H1} (L0 + L1 diagnosed retry) & 62 & 49 & 54 & 20 \\
\bottomrule
\end{tabular}\\[2pt]
\parbox{\columnwidth}{\scriptsize Same process for all rows. For reference (other batch, same scenes): \armU{} 51, \armS{} 70.}
\end{table}

Between no language model and a step-by-step planner lies the lightest \Sys{2} that fills the message itself (\cref{sec:router}): one LLM call at step 0 picks, for each role, one of the detector's top three candidates (L0), and one call after a failed first attempt decides whether to retry with other candidates (L1). The first attempt counts as failed when it has used its step budget without the benchmark's success check firing (\cref{tab:privilege}). Neither call can move the arm, so the planner cannot pre-position it; the re-anchored VLA executes the whole task with the deployable wrapper of \armSD{} (\arm{D0}), and the arms differ only in who chooses the candidates and whether a second attempt follows (\cref{tab:light}).

\textbf{Choosing among candidates does not help; proposing them would.} An LLM choice at step 0 leaves success where the detector's own choice puts it (\arm{H0} 58 vs.\ \arm{D0} 57/120; $+0.8$ points [$-1.7$, $+3.4$]), and so does choosing the candidate that best matches the true object (\arm{HG}: 56/120). The candidates are the limit. The right object was among the three for 198 of 252 roles (78.6\%), and in 14 of the 17 scenes that the true-offset arm won and \arm{D0} lost ($b{:}c=17{:}4$, $p=0.007$, cross-batch), none of them covered it; of the other three, one was a wrong choice that L0 corrected and two were offset errors above 10\,mm or stale offsets. Among covered roles, the detector already chose a box on the right object in 186/198 and L0 in 192/198 (pre-registered accuracy against the single best-matching box: 164 vs.\ 166/198).

\textbf{A retry helps a little; the LLM's diagnosis adds nothing to it.} A second attempt raises success to 62/120 whether it is blind (\arm{DR}; $b{:}c=5{:}0$ over \arm{D0}) or diagnosed by L1 (\arm{H1}; $4{:}0$ over \arm{H0}); the two tie ($3{:}3$). Second attempts rarely succeed (5/63 for \arm{DR}; 4/45 for \arm{H1}, which stopped in the 17 other episodes), partly because the Cartesian servo could not bring a stretched arm back to its start pose. L1's diagnosis matched the actual failure type in 36/62 episodes, but its flag that a step-by-step planner would be needed was raised in 32/62 episodes, all of which ended in failure: it identifies the episodes that a retry cannot save.

\textbf{Where it fails.} After \arm{H1}, 58 episodes remain failed: 27 without a grasp, 15 with the wrong object, 7 drops, 4 misplacements, 3 tasks without a grasp role, and 2 others; 42 of them involve a role the detector did not cover. Failures concentrate in Long (22/30) and Goal (17/30). Per episode, the light harness used a median of 2 LLM calls, 8.9\,s of LLM time and 0.027\,USD; one L0 call took a median of 4.7\,s and 0.010\,USD.

\subsection{A step-by-step planner}
\label{sec:harness_planner}

\textbf{RPent solves these scenes on its own, at a higher cost.} With its official per-task memory, RPent solved 9 of 10 pilot episodes spread over the four suites, at a median of 77\,s of planner session and 0.66\,USD per episode (0.33--5.61\,USD; the two Long episodes cost 3.08 and 5.61\,USD). Without memory, it still solved all 17 Spatial- and Goal-swap scenes it was run on before our budget cap (\arm{B0}: median session of 78\,s and 0.57\,USD per episode); Harness VLA reports 31.0\% on Goal swaps without memory, in its own implementation and with a different definition of memory-free evaluation~\cite{zhang2026harness}. The planner absorbs the displacement itself: the VLA performed 20 of 242 physical tool calls in the pilot (8.3\%) and 46 of 381 without memory (12.1\%), and 15 of the pilot's 16 pick calls followed a scripted move toward the object. The VLA is not dispensable, though: no memory-free episode succeeded without calling it (0/17), and the one failed pilot episode never called it.

\textbf{A re-anchored VLA tool does not help the planner.} We replaced RPent's VLA tools by same-name versions that first return the arm to its home pose and translate it by the offset of a planner-measured object position from the demonstrated anchor (\arm{BD}) or from an anchor estimated from one failure (\arm{BS}), with a tool description that asks the planner not to move the arm toward the object beforehand (\cref{app:harness}). On 16 paired scenes they solved 14 and 13, against 16 for the original tools (\arm{B0}). \arm{BD} needed more planner time (median 126 vs.\ 73\,s) and more tool calls (24 vs.\ 20); \arm{BS} was cheaper (62\,s and 18 calls; 10.06 vs.\ 12.16\,USD over the 16 episodes) but less successful. The planner still moved the arm before 29 of the 62 calls to the new tools, and 10 calls failed to bring a stretched arm back home, so these arms do not test a planner that cannot pre-position the arm; we have not run that variant. We had expected the re-anchored tool to save planner calls at equal success and, without memory, to recover much of what memory buys. Neither held: a capable planner positions the arm itself and does not need the frame. The interface's value lies in the cheaper tiers below such a planner (\cref{sec:harness_points}).

\subsection{Operating points}
\label{sec:harness_points}

\Cref{tab:ops} places the tiers side by side. Without any LLM, re-anchoring costs nothing on the \Sys{2} side and solves 70 of 120 scenes with true offsets and 57 with deployable perception; the two-call harness adds 0.027\,USD and 8.9\,s of LLM time per episode and reaches 62; the step-by-step planner spends twenty times as much on LLM calls and solved all 17 scenes it was run on, where the two-call harness solved 10 and true-offset re-anchoring 12. We compare the tiers by LLM cost only: the planner's session time includes the execution of its tool calls, whereas our 8.9\,s count only LLM time, so the two are not the same quantity. The tiers are complementary rather than competing: the cheap ones solve about half of the scenes at a small fraction of the cost, and L1's flag tells which of the remaining scenes need the planner. Whether a planner that starts after a failed first attempt, with objects pushed or toppled, does as well as one that starts fresh is the open question for such a ladder (\cref{sec:discussion}).

\section{Follow-up Experiments: Details}
\label{sec:followup}

Five batches run after the experiments above address points they left open: why the state-reading $\pifive$ gains so little on the RPent scenes (\cref{sec:harness_noLLM}); whether the consistent images that $\pifive$ needs can be had from the camera instead of the simulator (\cref{sec:q4}); whether the results hold when an object is shifted and nothing takes its place, and whether deployable perception can then find it; and whether the light harness can judge its own attempts. All five use $\pifive$ and were pre-registered; one gate rule was revised after inspecting results, and we confirm it on new scenes (\cref{sec:fu_shift}). In the re-anchored arms of these batches every stage ends on gripper signals; no arm reads the benchmark's goal predicate during an episode (\cref{sec:privilege}). We report the standard reading (the success check held at some step of the episode).

\subsection{Positioning and re-anchoring are complementary}
\label{sec:fu_position}

\begin{table}[t]
\centering
\caption{$\pifive$ on position-swap scenes (successes of 120). \arm{PP-S}: the scripted approach of \arm{PP}, then state and action re-anchoring with the handover and no pre-alignment. \arm{S+CF-a}: canonical-frame image for the agent view only, real wrist image. \armSSYN: camera-only synthesis of the agent view with simulator masks and true offsets. \arm{PP-D}: scripted approach to the detected object, then \armSD.}
\label{tab:fu_swap}
\footnotesize
\setlength{\tabcolsep}{4pt}
\begin{tabular}{@{}lcc@{}}
\toprule
Arm & RPent scenes & B12 \\
\midrule
\multicolumn{3}{@{}l}{\emph{Deployable}} \\
\armU{} (unwrapped) & 32 & 24 \\
\armSD{} (detector offsets, real images) & 41 & -- \\
\arm{PP-D} (approach to detected object) & 47 & -- \\
\armSSYN\mbox{\textsf{-D}} (detector masks and offsets) & 41 & -- \\
\midrule
\multicolumn{3}{@{}l}{\emph{Privileged (simulator ground truth)}} \\
\arm{PP} (scripted approach) & 42 & 29 \\
\arm{S-nh} (start translation only) & 39 & 32 \\
\armS{} (true offsets, real images) & 44 & 53 \\
\arm{PP-S} (approach, then re-anchoring) & 59 & 52 \\
\armSCF{} (both views rendered) & 73 & 89 \\
\arm{S+CF-a} (agent view rendered) & 81 & -- \\
\armSSYN{} (true masks and offsets) & 80 & -- \\
\bottomrule
\end{tabular}\\[2pt]
\parbox{\columnwidth}{\scriptsize RPent scenes: 40 tasks $\times$ seeds 1--3. \armU, \armSD{} and the first five privileged rows (both columns) come from one batch; the other rows of the first column from two later batches on the same scenes. \armU{} and \armSD{} agree episode by episode (120/120 each) with the batch of \cref{sec:fu_verify}. B12 in an earlier batch, with the predicate rule: \armS{} 52, \armSCF{} 95 (\cref{tab:deploy}).}
\end{table}

With three seeds per task, re-anchoring with true offsets and real images raises $\pifive$ from 32 to 44 of 120 on the RPent scenes (\cref{tab:fu_swap}), as little as the single seed of \cref{tab:rpent_noLLM} suggested. Two comparisons explain why. First, a scripted approach to the object followed by the unwrapped policy (\arm{PP}) reaches 42, and the same approach followed by state and action re-anchoring with the handover (\arm{PP-S}) reaches 59 ($+17$ over \arm{PP}; $b{:}c=29{:}12$, $p=0.012$). The two arms grasp the object equally often (102 of the 114 scenes with a grasp role) and differ in placement (45 vs.\ 23). After the scripted approach the policy does not walk back to the training position (median retreat $-0.02$ of the distance): placed next to the object, $\pifive$ grasps it, and then carries it in the wrong frame. For this policy, positioning fixes the approach and the frame mapping fixes the transport; neither replaces the other, unlike for the state-free $\pirl$, where the scripted approach was no better than translating the start (\cref{sec:harness_noLLM}). Second, canonical-frame images add far more than either ($+29$ over \armS; $b{:}c=35{:}6$): on these scenes the contradiction between a re-anchored state and real images, not the geometry, holds $\pifive$ back. On B12 the handover carries more of the gain (\arm{S-nh} 32, \armS{} 53) and \arm{PP-S} ties with \armS{} (52 vs.\ 53). With deployable offsets, adding the scripted approach gives 47 against 41 ($p=0.34$).

\subsection{Consistent images from the fixed camera}
\label{sec:fu_images}

\textbf{Only the agent view matters.} Rendering the canonical frame for the agent view alone reaches 81/120, against 44 with real images ($b{:}c=42{:}5$) and 73 when the wrist view is rendered too ($4{:}12$, $p=0.08$). A deployable version therefore has to edit one fixed camera only.

\textbf{Synthesis from that camera matches the rendering when masks and offsets are right.} The synthesis removes the real robot and the moved objects from the camera image, inpaints the background, pastes the objects at their anchors and renders the robot at its virtual configuration; it uses the camera's color and depth, the robot model and the offsets, at a median of 25\,ms per step. \Cref{fig:qual_syn} shows the policy's input with and without it on one episode. With simulator masks and true offsets it reaches 80/120 ($7{:}8$ against the rendering). A defect in our earlier implementation, which treated depth holes as visible robot and left dark speckles in every synthesized image, was fixed before this batch; the synthesis entries of \cref{tab:deploy} predate the fix.

\textbf{On swap scenes, the deployable version gains nothing.} With the detector's masks and offsets, synthesis reaches 41/120, exactly the deployable arm without it. Of the 39 episodes that separate it from the true-mask version, 32 fall in the 51 scenes in which the detector chose a wrong object for some role (33/51 vs.\ 1/51). Six more fall in the 34 scenes with the right objects, complete masks and offsets within 20\,mm; in each of them another object stands on a role's training position and only the true-mask version moves it away, which we did not test separately. An LLM gate that compared the camera image with the edited one rejected all 119 syntheses it was shown, usable or not.

\subsection{Pure position shifts}
\label{sec:fu_shift}

Swaps confound two things: the object has moved, and another object now stands where it was (165 of the 166 swap variants in our census). LIBERO-PRO also ships \emph{graded-shift} suites for LIBERO-Object that separate them: the region of the grasped object is translated along the table's $x$ or $y$ axis by one to five steps of 7\,cm, objects that would overlap the new region are moved off the table, and the training position stays empty. The leaderboard's position axis does not include these suites. Apart from a curve in the LIBERO-PRO paper that does not state its shift unit, the only published numbers we know of are those reported with RageVLA, a policy trained on layouts that cover the shifted positions, for itself and for the official $\pi_{0.5}$ checkpoint~\cite{singh2026ragevla}; \cref{tab:shiftcmp} sets ours beside them.

\textbf{Scenes.} A census of the 100 variants (10 tasks, two axes, five levels) kept 90; of the 80 variants at 7--28\,cm, 75 are usable (the other five cannot be solved as shipped). Five of the 75, all at 28\,cm along $x$, allow only a partial start pre-alignment because the shifted demonstrations are no longer kinematically feasible; they are included. No variant requires clipping the handover. We ran two pre-registered blocks of five initial states per variant (750 scenes), with all arms paired in one process, a block at 35\,cm (15 variants, five initial states each) and an unperturbed control (10 tasks $\times$ 10 initial states). On the 40 variants at 7 and 14\,cm, \armU{} and \armS{} in the first block reproduce the counts of our first run of these variants exactly (139 and 136 of 200). The ten initial states of a variant almost always share their outcome, so the 750 scenes carry about as much information as the 75 variants.

\textbf{Consistent images recover the skill under pure shifts.} Over 7--28\,cm the unwrapped $\pifive$ solves 335 of 750 scenes (44.7\%); re-anchoring with a consistent agent view solves 706 (94.1\%; $+41.3$ points over real images, $b{:}c=322{:}12$), and camera-only synthesis with true masks and offsets 713 ($+0.9$ points over the rendering, $21{:}14$, $p=0.31$; \cref{tab:fu_shift}). Re-anchoring with real images adds little (396; $+8.1$ points over \armU), and at 7 and 14\,cm nothing (275 vs.\ 284 of 400): at small shifts $\pifive$ follows the object in the image by itself, and translating its state as well compensates twice. The gain from a consistent view grows with the shift, from $+8.5$ points at 7\,cm to $+58.1$ at 28\,cm (\cref{tab:shiftcmp}). In an earlier run of the 40 variants at 7 and 14\,cm (not reported above), halving the offset reached 171/200 and canonical-frame images in both views 197/200.

\textbf{With a template detector, the deployable version gains 25 points, and its gap to the ceiling is identification.} With offsets measured once from the camera, re-anchoring with real images does no better than the unwrapped policy (323 vs.\ 335), and adding camera-only synthesis with the detector's masks reaches 510 ($+24.9$ points; $b{:}c=213{:}26$), 27.1 points below the true-mask version. The gap lies almost entirely in the scenes in which the detector missed the target object: there the deployable synthesis solves 12 of 233 and the true-mask version 210; where the detector was right, they solve 498 and 503 of 517. Mask quality does not matter: in the 354 scenes whose detector mask has an IoU below 0.7 with the object, deployable synthesis solves 340, and replacing the mask at step 0 by the SAM~3 instance changes nothing (505 vs.\ 510). The synthesis does no harm at zero shift (100/100 in the unperturbed control).

\textbf{The detector fails for the reason the policy does.} Our detector matches a template cut out at the training position. It picks the right object in about 90\% of the unperturbed scenes but in only 517 of 750 shifted ones (68.9\%), and in 10 of 60 at 28\,cm along $y$; 183 of the 233 misses are shifts along $y$. At the shifted object the template's score drops (median 0.573 in the scenes it misses, 0.819 in those it gets right), and its peak lands on the floor outside the table workspace (160 of the 233 misses), on another object (33), on the basket (28) or on the floor inside the workspace (12), never on the robot. A measurement module tied to the training position inherits the problem the interface is meant to remove.

\textbf{A geometric check removes the cost of a miss.} Where the detector misses, deployable synthesis is worse than doing nothing: in those 233 scenes the unwrapped policy succeeds in 92 and the synthesis in 12 (the unwrapped policy wins 90 of the 100 discordant scenes), because the state and the image are moved by a wrong offset. A check that needs no LLM separates these scenes: the registered object must lie inside the table workspace and within 3\,cm of its training height, two conditions set in the analysis plan before the scores were computed. Over the 750 scenes it blocked none of the 517 correct detections and passed 12 of the 233 misses, all with the peak on the floor inside the workspace. Running \armSSYN\mbox{\textsf{-D}} when the check passes and the unwrapped policy otherwise (\arm{S+SYN-D+G}) solves 589 of 750 scenes (78.5\%), 79 more than ungated synthesis and one fewer than a gate that knew which detections were right (590). We assembled this arm from the recorded episodes of its two branches; an online run of the gate reproduced its decision in all 750 scenes, and 100 sampled closed-loop episodes reproduced the records exactly. The check gains nothing where the unwrapped policy fails as well: at 35\,cm (26 of 75, as without it) and on the RPent swap scenes, where another object stands at the training position (41 of 120, as without it). A detector that first inpaints the robot and searches only the workspace raises the gated arm to 608, but the task-level interval of that gain spans zero ($-0.4$ to $+7.1$ points), so we treat it as preliminary.

\textbf{Selecting among segmented instances finds the object.} A selection that does not search the image with a template cut out at the training position avoids this failure. SAM~3 segments up to eight instances of the grasped object's class name in the step-0 image; instances that coincide in position, size and appearance with an instance in a reference image of the original, unshifted scene are discarded; of the rest, the one whose image-encoder descriptor is closest to the template's is registered to the template as before. The rule was fixed on the odd-numbered tasks before the even-numbered ones were scored, and it uses no LLM. It picks the right object in 732 of 750 scenes (97.6\%), against 517 for the template detector. Synthesis with the selected instance, gated by a check and falling back to \armU{} (\arm{S+SYN-I}), solves 706 of 750 scenes (94.1\%): 117 more than \arm{S+SYN-D+G} ($b{:}c=133{:}16$; task-level interval $+7.0$ to $+25.1$ points) and 7 fewer than the true-mask version ($20{:}27$, $p=0.38$); on the held-out tasks it solves 378 of 390, against 376 (\cref{tab:fu_shift}). It ran in a later batch on the same workstation, where 40 re-run episodes of the first batch reproduced their records bit for bit, so these comparisons stay paired. The selection rule alone, with the old templates and the first version of its check, accounts for 62 of the 117 scenes (651 of 750, partly assembled from recorded episodes); the template repair and the check revision below account for the other 55, 42 of them in one task. The selection takes a median of 0.64\,s per episode, against 4.2\,s for the template detector in the same run (\cref{tab:cost}).

\textbf{A defect in our templates, and a revised check.} Building the selection exposed a defect in the templates that both detectors use. Each template stores the object's displacement in the training frames, which we had estimated from segmentations seeded at template-matching peaks; for one object the seed locked onto a ketchup bottle elsewhere in the scene, which put the stored displacement 264\,mm off; two other grasped objects were 14 and 15\,mm off, and all ten baskets 27--35\,mm. We re-estimated the three grasped objects' displacements from their own pixels in the training frames or, for the object of which less than 60\% is visible there, from a frame rendered with the other objects removed and the object at its anchor; the median error of their measured offsets fell to 2--8\,mm. With repaired templates the gated template detector solves 592 instead of 589 scenes; the repair alone does not fix template matching. The baskets kept their old templates in every closed-loop run, so all deployable arms placed with a target offset about 3\,cm wrong; \arm{S+SYN-I} nevertheless came within 7 scenes of the true-offset version. After inspecting the offline results on all scenes, we revised the check for the selected instance: the height tolerance was widened to 5\,cm (offsets of 3--5\,cm are executed without their height component when the object rests on the table), an area test of the first version was dropped, and an object whose template fails a self-check is not re-anchored. Dropping the area test let four wrong selections through on the 100 zero-offset scenes (96/100, against 100/100 for \armU{} and both synthesis arms).

\textbf{Confirmation on new initial states.} Because the check was revised after inspection, we froze the pipeline and ran it on the next ten initial states of each variant (750 new scenes), with a criterion fixed beforehand: at most 22 successes below the true-mask version. \arm{S+SYN-I} solved 704 against 706 ($19{:}21$, $p=0.87$; task-level interval $-2.3$ to $+1.2$ points), and 379 of 390 on the held-out tasks; \armU{} solved 342 and \arm{S+SYN-D+G} 563. All episodes are new, but the offline results we inspected before revising the check included these scenes, so the block is new evidence for the closed loop, not for the perception. Run online on 40 of the scenes, the frozen module reproduced the selected instance, its mask pixel for pixel, the offset to within 1\,mm and the check's decision in all 40.

\subsection{Self-verification and a light harness on \texorpdfstring{$\pifive$}{pi0.5}}
\label{sec:fu_verify}

\textbf{A harness that judges its own attempts.} The retry arms of \cref{sec:harness_light} learn from the benchmark that the first attempt failed. We replaced that signal by an LLM call (V) that sees the final agent and wrist views and the robot's own event log and answers whether the task is done. On the RPent scenes with $\pifive$, the two-tier harness that never reads the benchmark's success signal (\arm{H1-V}: candidates chosen at step 0, V after the first attempt, a second call that decides on a retry, V again) solves 52/120, against 32 unwrapped ($+16.7$ points [$+4.2$, $+30.0$]) and 41 with deployable re-anchoring alone ($+9.2$ [$+2.5$, $+16.7$]); given the benchmark's signal instead, the same harness solves 54 ($b{:}c=0{:}2$). After step 0 it uses a median of two LLM calls and 0.036\,USD per episode. V agreed with the success check on 106 of 120 first attempts, with 13 false ``done'' verdicts, mostly objects resting on the rim of the target, and one false ``not done''; of the 61 episodes the harness reported as done, the check held at the last step in 46 (75.4\%; we had predicted at least 85\%). In a later batch, adding a close-up crop of the target to V's input halved the false ``done'' verdicts (11 against 21 of 120) at 3 against 2 false ``not done''.

\textbf{A third tier, not tested fairly.} We then added a step-by-step planner tier with move, contact and release primitives after the two cheap tiers. The ladder solved 41/120, no more than deployable re-anchoring alone ($18{:}18$). Two errors in our own specification make this uninformative: the planner's motion primitive shared the suite's step budget, so that 136 of its 166 runs ended by exhausting it, and a fallback rule selected a perception method with a heavy-tailed offset error (90th percentile 74\,mm). The escalation question of \cref{sec:discussion} therefore remains open.

\textbf{On pure shifts, LLM calls did not fix identification.} On 225 of the graded-shift scenes we ran a harness built for deployable synthesis: an LLM points at the grasped object in the step-0 image, the SAM~3 instance under that point is registered to obtain the offset (falling back to the detector when no instance or registration is found), a gate decides whether the synthesized view is used, and after the attempt V with the close-up crop decides on one retry, which switches the image mode. A single attempt solves 134/225 and the retry raises it to 150, against 152 for deployable synthesis without any LLM on the same scenes, 173 with the geometric check of \cref{sec:fu_shift}, and 217 for the true-mask version (\cref{tab:fu_shift}). The pointing step identified the grasped object in 166 of 225 scenes (73.8\%), little above the detector. The LLM image gate again blocked nearly every usable synthesis (144 of 147), so the sealed rule replaced it by a check that the pointed location agrees with the detector's mask, which blocked 32 of 147 usable syntheses and passed 3 of 78 unusable ones; the blocked scenes fall back to real images, which is why the single attempt trails ungated synthesis by 8.0 points ($p=0.015$). Self-verification and the retry work as intended; what remains is to name the right object in the image, and one pointing call per attempt did not do that reliably. Selecting among segmented instances, without an LLM, did (732 of 750 scenes; \cref{sec:fu_shift}).

\section{Further Discussion}
\label{app:discussion}

\textbf{A cheap first tier below the planner.} The interface buys an operating point that a planner-centric harness lacks: the frozen VLA executes the whole skill at a new position with no planner in the loop, or with one or two LLM calls (\cref{tab:ops}). It does not make a capable planner cheaper, as we had expected it would: such a planner positions the arm itself, and a re-anchored VLA tool neither saved its calls nor raised its success (\cref{sec:harness_planner}). The two therefore stack rather than substitute: the re-anchored VLA runs at its own control rate with no LLM in the loop, the two-call harness adds two LLM calls per episode, and the planner makes roughly 20 tool calls per episode, with the robot waiting while it deliberates between them, at twenty times the LLM cost of the two-call harness (\cref{tab:cost}). This suggests an escalation ladder in which the re-anchored VLA is tried first, one LLM call after a failure decides whether a retry can help, and the step-by-step planner is called only when it cannot. Two quantities decide whether such a ladder pays. The first is how many episodes the cheap tiers solve; on the harness scenes, about half (62/120). The second is whether a planner that takes over after a failed attempt, with objects pushed or toppled, succeeds as often as one that starts fresh. We have measured the first, not the second. L1's escalation flag, raised only in episodes that then failed (32/32), already marks where the planner would be needed. Our one attempt at the full ladder, with a planner tier after the two cheap ones, was spoiled by errors in our own specification and says nothing about the second quantity (\cref{sec:fu_verify}). What the follow-up does show is that the cheap tiers need not read the benchmark: with an LLM judging completion from images, the two-tier harness on $\pifive$ lost two of 120 episodes against the version given the success signal.

\textbf{Positioning or re-framing?} A planner that moves the arm to the object and a wrapper that changes the frame are often presented as alternatives. For the state-free $\pirl$ they nearly are: a scripted approach does about as well as translating the start, and a capable planner needs no frame. For the state-reading $\pifive$ they are complementary (\cref{sec:fu_position}): after a scripted approach the policy grasps the object and then transports it in the training frame, and re-anchoring on top of the approach adds 17 of 120 episodes, all through placement. The larger lever for this policy is the image. Once the fixed camera's view is made consistent with the re-anchored state, a translated start suffices (81 of 120 swap scenes, 706 of 750 pure-shift scenes), and the approach is no longer needed.

\textbf{Identification was the binding constraint; on pure shifts, instance selection removes it.} We had attributed identification errors to swaps, where an impostor stands at the training position. Pure shifts refute this: with the training position empty, our template detector still misses the target object in about a third of the scenes, and those scenes account for nearly all of the gap between deployable and true-mask synthesis (12 vs.\ 210 of 233; 498 vs.\ 503 of 517 elsewhere; \cref{sec:fu_shift}). The geometric and photometric parts of the pipeline are thus close to their ceiling---offsets, coarse masks, and the synthesis itself cost almost nothing---and one field of the message, \emph{which object}, decided the rest. A detector tied to the training position was the wrong tool for a message whose purpose is to remove that tie. Selecting among segmented instances, with no LLM, fills the field: it finds the object in 732 of 750 scenes, and the deployable arm comes within one point of true masks and offsets, on the original scenes and on 750 new ones (706 vs.\ 713; 704 vs.\ 706). A geometric check removes the cost of the remaining misses by sending them to the unwrapped policy (with the template detector, it raised the deployable result from 510 to 589); it cannot find a missed object, and it gains nothing where the unwrapped policy fails too, as on swaps. Our attempts to fill the field with an LLM (choosing among detector candidates, pointing in the image, gating the edited view) did no better than the template detector; the LLM gate in particular rejected usable syntheses almost without exception. Swaps remain open: we have not run the selection on them in the closed loop, and there SAM~3 prompted by the class name found only 80.2\% of the grasped objects (\cref{app:prereg}).

\textbf{Re-anchoring or more data?} On LIBERO-PRO's pure shifts, re-anchoring a frozen policy matches or exceeds a policy trained on randomized layouts, with true masks and offsets and with deployable instance selection alike (89.1 and 88.3 against 86.2\%, with scenes that cannot be solved counted as failures in both; \cref{sec:comparison}), and it does so without new demonstrations or training; on swaps, retrained policies reach about the success of our privileged arms (\cref{app:swapcmp}). Where demonstrations can be regenerated and the policy retrained, that is a strong alternative, and on long-horizon tasks the better one. Re-anchoring is for the other case, which is the common one for released checkpoints: the weights are fixed, the demonstrations are few or unavailable, and the object has moved now. It also turns the comparison into a question we can ask of any retrained policy: how much of its remaining failure under displacement is still a frame error? If re-anchoring adds nothing to a policy trained on wide layouts, coverage has removed the frame error; if it still adds, the two should be used together. $\pirl$ is a first data point for the second answer.

\textbf{Composition with guidance.} Cairn steers transport after the grasp and handles obstacles and object rotation; re-anchoring fixes the frame of the approach and grasp, which bounds Cairn's gains. The two act on different segments and could be combined when Cairn's code is released.

\textbf{Beyond translation.} The interface extends in principle to any rigid transform that the robot can execute. Our exploratory results (\cref{app:extensions}) suggest where this is easy and where it is not. Height changes alone barely affect $\pifive$, whose closing height follows the object ($\kappa_z=0.83$). Rotations matter only for objects that must be grasped along a particular axis: rotation re-anchoring recovers flat boxes (45/90\,$\to$\,77/90) but hurts bottles and jars (148/150\,$\to$\,122/150), so the message would also need a grasp-symmetry field, and our pre-registered pooled test was not significant.

\section{Inverting the handover}
\label{app:inverse}
With $\Delta(s)=(1-s)\Delta_g+s\Delta_{to}$ and $r=v+\Delta(s)$, the policy's progress is $s=(v-p_0)\cdot u/L$ (before clipping). Substituting $v=r-\Delta(s)$,
\begin{equation*}
sL=(r-p_0)\cdot u-\Delta_g\cdot u-s\,(\Delta_{to}-\Delta_g)\cdot u,
\end{equation*}
which is linear in $s$ and gives \cref{eq:inverse}. The map $v\mapsto r$ along $u$ is monotone, hence invertible, iff $L+(\Delta_{to}-\Delta_g)\cdot u>0$, i.e.\ unless the target moves back along the demonstrated transport by more than its length. Components of $v$ orthogonal to $u$ are recovered exactly once $s$ is known. Clipping $s$ to $[0,1]$ keeps the offset constant before the lift and after the transport.

\section{LIBERO-PRO census and coverage}
\label{app:census}
Before the main runs, a pre-registered census classified LIBERO-PRO's 166 swap variants. It excluded 74: invalid initial states, a handover clipped by more than 5\,cm, or a task structure the wrapper does not cover (pushing, pressing, rotating a fixture). It also excluded two variants that rotate an object. The remaining 90 form the census set. The wrapper executes two kinds of stage in order: \emph{pick} (grasp one object and place it on a target object or region) and \emph{fixture} (operate a fixture whose translation is kept). The census derives each task's stage list and roles from the goal predicates of the original task definition and the gripper events of its demonstrations; whether a variant is covered additionally uses the perturbed scene (which task-relevant objects moved, the clipping of the handover, the validity of its initial states). A placement region attached to the table rather than to an object is taken not to move ($\Delta_{to}=0$).

Under O40, 26 of the 40 drawn variants are covered by the wrapper and 14 are not (Spatial 5, Object 0, Goal 6, Long 3); all 40 are reported. About ten of the 14 are pick-and-place tasks excluded for geometric reasons (handover clipping 7, too few valid initial states 2, a rotated object 1), and about four involve actions the wrapper does not cover, such as turning on a stove or pushing a plate. The per-variant table will be released with the code.

\section{Comparison on position swaps}
\label{app:swapcmp}
\begin{table}[t]
\centering
\caption{LIBERO-PRO position swaps, success (\%) per suite. O40: one drawn variant and 50 initial states per task, uncovered tasks included. RPent scenes: RPent's own swap scenes, 10 tasks $\times$ 3 seeds per suite. Rows from other papers use different protocols and are descriptive. Our rows keep the weights frozen; \armS{} uses true offsets, \mbox{\textsf{-D}} and \arm{H1} deployable perception (\cref{tab:privilege}).}
\label{tab:swapcmp}
\footnotesize
\setlength{\tabcolsep}{2.4pt}
\begin{tabular}{@{}lrrrrr@{}}
\toprule
 & Spat. & Obj. & Goal & Long & All \\
\midrule
\multicolumn{6}{@{}l}{\emph{Ours, O40}} \\
$\pifive$ \armU & 22 & 0 & 25 & 8 & 13.5 \\
$\pifive$ \armS & 48 & 59 & 35 & 17 & 39.7 \\
$\pifive$ \armSD & 36 & 59 & 19 & 19 & 33.3 \\
$\pifive$ \armSCF{} (privileged) & 63 & 90 & 50 & 37 & 59.9 \\
$\pirl$ \armU & 52 & 47 & 34 & 6 & 34.6 \\
$\pirl$ \armS & 69 & 74 & 58 & 25 & 56.7 \\
$\pirl$ \armSD & 68 & 56 & 38 & 24 & 46.6 \\
$\pirl$ \armSCF{} (privileged) & 64 & 92 & 51 & 28 & 58.8 \\
\midrule
\multicolumn{6}{@{}l}{\emph{Ours, RPent scenes}} \\
$\pirl$ \armU & 57 & 77 & 33 & 3 & 42.5 \\
$\pirl$ \armS & 63 & 90 & 60 & 20 & 58.3 \\
$\pirl$ \arm{H1} (two LLM calls, deployable) & 67 & 70 & 43 & 27 & 51.7 \\
\midrule
$\pifive$, published~\cite{zhou2025liberopro} & 20 & 17 & 38 & 8 & -- \\
$\pifive$ + Cairn~\cite{kratimenos2026cairn}$^a$ & -- & -- & -- & -- & 38.0 \\
\midrule
\multicolumn{6}{@{}l}{\emph{Fine-tuned to read an injected 3D point}~\cite{tsai2026injection}$^b$} \\
GR00T-N1.6, fine-tuned baseline & 27 & 29 & -- & -- & -- \\
\quad + 3D point in the action head & 41 & 79 & -- & -- & -- \\
$\pi_{0.5}$, fine-tuned baseline & 58 & 36 & -- & -- & -- \\
\quad + 3D point in the action head & 69 & 75 & -- & -- & -- \\
\midrule
\multicolumn{6}{@{}l}{\emph{Retrained on wider layout coverage}} \\
$\pi_{0.5}$ re-fine-tuned, baseline~\cite{chen2026ect}$^d$ & 53 & 38 & 41 & 13 & 36.3 \\
\quad + ECT counterfactual demos$^d$ & 74 & 71 & 56 & 35 & 58.9 \\
RageVLA s1~\cite{singh2026ragevla}$^e$ & 53 & 94 & 36 & 51 & 58.5 \\
\midrule
\multicolumn{6}{@{}l}{\emph{Agentic harness, RPent execution stack}} \\
$\pirl$ alone, RPent stack~\cite{rpent2026}$^c$ & 59 & 78 & 42 & 14 & -- \\
Harness VLA, Codex planner$^c$ & 69 & 91 & 66 & 49 & -- \\
Harness VLA, Claude Code planner$^c$ & 80 & 90 & 87 & 62 & -- \\
RPent, Codex GPT-6 Astra planner$^c$ & 98 & 99 & 99 & 72 & -- \\
\bottomrule
\end{tabular}\\[2pt]
\parbox{\columnwidth}{\scriptsize $^a$40 tasks $\times$ 50 episodes; unwrapped baseline 27.3\%; checkpoint not stated. $^b$Both backbones fine-tuned by the authors on 69 tasks, with and without the point; points from simulator masks; Spatial and Object only, 500 episodes per suite, rounded from one decimal; two-suite means 28.1\,$\to$\,60.2 and 47.0\,$\to$\,72.2. $^c$100 episodes per suite~\cite{zhang2026harness,rpent2026}; the planner rows use per-task memory. $^d$Language model frozen, three training seeds, rounded from one decimal; 500 episodes per suite and seed. $^e$0.21B parameters, frozen pre-trained vision and text encoders, action model trained from scratch on 132{,}610 generated trajectories; 500 episodes per suite. ``All'' for $^{d,e}$: mean of the four suites.}
\end{table}

\Cref{tab:swapcmp} places our swap results among published ones; \cref{sec:comparison} compares on pure shifts. Our unwrapped $\pifive$ matches the published spatial and long-horizon numbers but is lower on object and goal. Among methods that keep the VLA frozen and use no language model at test time, the concurrent Cairn reports 38.0\% from a 27.3\% baseline with an unstated $\pi_{0.5}$ checkpoint. Since baselines, variants and episode counts differ, gains over each method's own unwrapped policy are context rather than a ranking: $+26$ ($\pifive$) and $+22$ points ($\pirl$) with true offsets and real images, $+20$ and $+12$ with deployable perception, and $+10.7$ for Cairn, whose guidance starts after the grasp. On Spatial and Object, a VLA fine-tuned to read a 3D point injected into its action head~\cite{tsai2026injection} reports 69 and 75\% for $\pi_{0.5}$, from 58 and 36\% for the authors' own fine-tuned baseline, and 41 and 79\% for GR00T-N1.6, from 27 and 29\%, with points taken from simulator masks. On the same two suites our frozen $\pifive$ goes from 22 and 0\% to 48 and 59\% with true offsets and real images, to 36 and 59\% with deployable perception and to 63 and 90\% with privileged images, and $\pirl$ from 52 and 47\% to 69 and 74\% with true offsets. Their fine-tuned baselines are stronger than our public checkpoints, their point is given relative to the gripper and keeps most of its gain when the grounding point is perturbed by 30\% of the object's bounding box, and they report real-robot results; the price is a training run and access to the action head, where ours is a policy card and unchanged weights. On RPent's own scenes, our unwrapped $\pirl$ is close to the published single-policy numbers on Spatial and Object (57 and 77\% vs.\ 59 and 78\%) and lower on Goal and Long (33 and 3\% vs.\ 42 and 14\%), so the larger gap we had seen on O40 was mostly a difference of scenes. Re-anchoring raises it by 15.8 points there without a planner; planner-centric systems with per-task memory reach 66--99\% on the first three suites (\cref{sec:harness}).

\textbf{Retraining on wider coverage.} The other way to remove a frame error is to show the policy more layouts. Two recent methods generate re-arranged demonstrations and retrain: ECT~\cite{chen2026ect} re-fine-tunes $\pi_{0.5}$, and RageVLA~\cite{singh2026ragevla} trains a small policy on top of frozen pre-trained encoders (\cref{tab:swapcmp}). Both reach about 59\% over the four suites. That is level with our privileged \armSCF{} (59.9 and 58.8\%) and with true-offset re-anchoring of $\pirl$ (56.7\%), and above our deployable arms (33.3 and 46.6\%). ECT gains $+22.6$ points over its own re-fine-tuned baseline; ours are $+26$ and $+22$ with true offsets and $+20$ and $+12$ with deployable perception, over other baselines and episode draws. The profiles differ by suite. The retrained policies are far ahead on Long (35 and 51\%, against 17--25\% for \armS), where our wrapper covers 7 of the 10 drawn tasks and errors accumulate over stages; re-anchored $\pirl$ is ahead of RageVLA on Goal (58 vs.\ 36\%). The costs differ more: tens of thousands of generated trajectories and a training run, whereas re-anchoring collects no demonstrations, trains nothing and adds one message per episode to unchanged weights. We did not run these methods, and their protocols differ from O40 in how variants and initial states are drawn, so the comparison is of operating points. The two routes also compose in principle. $\pirl$, fine-tuned on 130 tasks instead of 40, is already the more robust checkpoint without a wrapper (34.6 vs.\ 13.5\%; the two also differ in state input), in line with the effect of more tasks reported in~\cite{tsai2026injection}, and re-anchoring still adds 22 points to it. Whether it still helps a policy trained on re-arranged layouts is untested, as is a matched comparison on our simulated arm, where spreading the demonstrations is cheap (\cref{sec:limitations}).

\section{LLM router and light-harness calls}
\label{app:router}
\textbf{Router runs.} The pre-registered run (v1) issued 240 calls: 40 tasks $\times$ two input versions (image + instruction + object list; text only) $\times$ 3 repeats, with Claude Sonnet~5.5 through a non-interactive command-line client. A revised prompt (v2) clarified the schema for fixture tasks and added position labels for objects (privileged, equivalent to an error-free detector); a re-scoring (v2b) defined the ground truth of multi-stage tasks by their first stage. v2 and v2b were run after seeing v1's results and are reported here only as post-hoc analyses; the main text uses v1.

\textbf{Router accuracy.} \Cref{tab:router_acc} gives the accuracy of both runs.
\begin{table}[t]
\centering
\caption{Router accuracy on the 40 tasks (majority over three repeats).}
\label{tab:router_acc}
\footnotesize
\setlength{\tabcolsep}{4pt}
\begin{tabular}{@{}lcccc@{}}
\toprule
 & v1 image & v1 text & v2 image & v2 text \\
\midrule
call decision = coverage label & 23/40 & 23/40 & 29/40 & 29/40 \\
object/target, instance level & 37/40 & 38/40 & 38/40 & 36/40 \\
object/target, category level & 40/40 & 39/40 & 39/40 & 38/40 \\
skill type & 40/40 & 39/40 & 34/40 & 35/40 \\
\bottomrule
\end{tabular}
\end{table}
On the 30 single-stage tasks, the skill type is correct in 30/30 under every scoring; all disagreements on identity arise in the 10 multi-stage tasks. Whether the v2 router matches always calling depends on how multi-stage identities are scored (differences from $-0.015$ to $+0.015$ with deployable perception, all intervals including zero), so we do not claim it.

\textbf{Router images.} The model's tool trace shows that in v1 the image was read in about 41 of 120 image-version calls (inferred from the number of turns); in v2 it was read in 120/120. The frames came from the rollout logger, which stores the simulator's raw agent-view frames rotated by 180$^\circ$. The raw frames are vertically flipped, so the stored frames are a left--right mirror of the true view. The policy itself receives the orientation it was trained on. Median wall-clock per call: 2.51\,s (v1) and 3.14\,s (v2, 90th percentile 3.72\,s).

\textbf{L0 and L1 (\cref{sec:harness_light}).} L0 receives the agent view at step 0 in its true orientation (1024 pixels) with the detector's top three candidates per role drawn as numbered boxes, the instruction, and the candidate list (number, role, a short appearance description). It returns, in JSON, the skill type (pick-and-place, fixture, other), a list of stages with the candidate to grasp, the target candidate or fixture part, a confidence (high or low; a low confidence is logged, and the interface is called anyway), and a free-text note. L1 receives the final agent and wrist views, the numbered candidate image and an event log (which candidate the first closure was nearest to, what was lifted, the release point, the abort reason). It returns a diagnosis (wrong object, missed grasp, dropped, misplaced, other), an action (retry or stop), the stages for a retry, and a flag saying whether a step-by-step planner should take over if one is available. A retry returns the arm to its step-0 pose and re-runs detection, since objects may have moved. Both calls ran through a command-line client logged in with a subscription, with Claude Sonnet~5.5, no tool other than reading the provided images, and no external tool servers. All 426 calls of the batch were valid; its LLM cost was 4.96\,USD in total (API-equivalent), 2.70\,USD for the required calls and 2.26\,USD for optional repetitions of L0. In three repetitions, L0 made identical choices in 105 of 120 scenes; the majority choice was correct, by the pre-registered criterion, for 165 of the 198 covered roles.

\section{Pre-registration and what did not work}
\label{app:prereg}
Predictions that failed, in the order of the batches:
\begin{itemize}
\item Matching the twin's start pose on the SO-100 arm (3 wins, 2 losses).
\item Scaling the offset by $\alpha<1$: it helps $\pifive$ on translation variants (172 vs.\ 137/200 at $\alpha=0.5$) but not on swaps (459 vs.\ 478/900).
\item Measuring handover progress by path length (2/35 vs.\ 5/35 unwrapped).
\item On O40, that canonical images would help the state-free $\pirl$ \emph{more} than $\pifive$; the opposite held, and the reversed prediction was then confirmed prospectively on the census.
\item $\pirl$'s unwrapped success on O40 within 0.38--0.58 (observed 0.346).
\item On the census, that re-anchoring would beat the unwrapped $\pirl$ on at least 60/90 variants (observed 48/90; the interval half of the criterion held).
\item That a fixed training start makes pre-alignment necessary (F50: 92 vs.\ 92/96).
\item That the deployable $\pifive$ would stay within 0.05 of the true-offset arm on O40 (observed $-0.065$).
\item That most of $\pirl$'s unwrapped failures would be correct grasps released in the wrong place (114/817; wrong-object grasps 287/817).
\item That the pre-registered LLM router would at least match always calling (it lowered success by 7.9 points with deployable perception).
\item RPent pilot: that a planner session would take at least 5\,min per episode (observed median 1.3\,min), use at least 1\,M input-side tokens (0.99\,M) and 20 tool calls (18), and that RPent would execute the VLA exactly as we do (it samples 5 instead of 10 denoising steps and renders at a different resolution).
\item RPent scenes: that start translation alone would add at most 5 points for the state-free $\pirl$ (observed $+8.3$), that a planner-style approach would add at most 3 (observed $+6.7$), and that the re-anchored VLA tool would need no more planner tool calls than the original (median 24 vs.\ 20).
\item Light harness: that the detector's top three candidates would cover at least 95\% of roles (78.6\%); that L0 would choose correctly for at least 95\% of covered roles (83.8\%); that the ground-truth candidate would gain at least 5 scenes over the detector's choice ($-1$); that L0 would gain at least 4 ($+1$); and that a diagnosed retry would gain at least as much as a blind one ($+4$ vs.\ $+5$).
\end{itemize}
Follow-up batches (\cref{sec:followup}):
\begin{itemize}
\item Positioning: that a scripted approach would add at most 6 of 120 episodes for $\pifive$ (observed $+10$); that after the approach the policy would retreat toward the training position (median retreat at least 0.3; observed $-0.02$); and that true offsets would beat deployable ones by at least 5 episodes ($+3$).
\item Self-verification: that the LLM verdict would give at most 8 false ``done'' verdicts in 120 first attempts (13), and that at least 85\% of the episodes the harness reports as done would still satisfy the success check at the last step (75.4\%).
\item Three-tier ladder: that it would gain at least 15 of 120 episodes over deployable re-anchoring (0), and that SAM~3 prompted by class name would cover at least 95\% of grasped objects (80.2\%).
\item Camera-only synthesis on swap scenes: that an LLM gate would separate usable from unusable syntheses (it rejected all 119).
\item Graded shifts: that the template detector would pick the right object in at least 90\% of pure-shift scenes (605 of 900 over all runnable levels).
\item Approach segment (\cref{sec:q3}): that a progress ramp would have to fall back to pre-alignment in at most 3 of the 75 variants (7--21, depending on the ramp length); that skipping pre-alignment would cost at most 3 of 72 development scenes with synthesized images (15); and that the mildest capacity-limited ramp would cost at most 2 (5).
\item Templates and instance selection: that only one grasped object's template would be defective and the baskets' would pass (three grasped objects and all ten baskets failed), and that the defect lay in the template's point cloud (it lay in the stored displacement); that the revised check would keep at least 98 of the 100 zero-offset scenes (96); and that on new initial states the gated template detector would stay within 25 scenes of its first result (26).
\end{itemize}
The prediction files, with their hashes and time stamps, will be released with the code.

\section{Exploratory extensions: height and rotation}
\label{app:extensions}
\textbf{Height.} On LIBERO with $\pifive$, we raised the grasped object onto a box placed under its anchor ($|\Delta_{xy}|\le1$\,cm). Unwrapped success is 72/80, against 79/80 when the box stands beside the object and 45/45 on the original tasks; the drop is confined to the highest level (about 7.5\,cm: $-0.23$ [$-0.40$, $-0.07$]). The closing height follows the object ($\kappa_z=0.83$ [0.70, 0.95]), which explains why height alone is not a major failure mode. Re-anchoring adds nothing on this set (canonical images vs.\ unwrapped: $-0.025$). In a combined scene in which a bowl is moved far and an identical bowl remains, canonical images removed wrong-bowl grasps (0/250 vs.\ 46/250 unwrapped), but the handover was clipped in 87 of 236 stable grasps, and canonical images then showed a correct placement while the real arm released 19\,cm (median) from the plate (5/87 successes; real images 63/76). Falling back to real images after clipping raised that subset to 60/87.

\textbf{Rotation.} We extended the offset to planar rigid transforms on LIBERO objects with $\pifive$. The frozen policy does not rotate its wrist with the object ($\kappa_\psi=0.007$), yet grasps whenever the yaw error at closure is below about 45$^\circ$ (143/145). Rotating the wrist during pre-alignment, with a clearance gate that skips the rotation when the rotated hand would sweep within 10\,mm of a neighbor, gave 199 vs.\ 193/240 in a pre-registered confirmation run over 8 tasks and $|\phi|\in\{60,75,90\}^\circ$ (38 wins, 32 losses, $p=0.55$; non-target contacts above 5\,N: 0 vs.\ 3). Split by object (post hoc), flat boxes that must be grasped across their narrow side improved from 45/90 to 77/90, while bottles and jars fell from 148/150 to 122/150. Whether to rotate is therefore a property of the grasp geometry, which the message would have to carry; selecting objects by top-view symmetry, as our pre-registration did, mixed the two effects.

\section{Simulation provenance, checkpoints and licenses}
\label{app:provenance}
The SO-100 scene derives from the LeRobot--MuJoCo tutorial~\cite{park2025lerobotmujoco}, which uses a ROBOTIS OMY arm and a cup-to-plate task with its own success check. We replaced the arm with the SO-ARM100 model of MuJoCo Menagerie (Apache-2.0)~\cite{menagerie2022github,knight2024soarm}, the task, and the success check (\cref{sec:platforms}); the wrist camera has a 65$^\circ$ field of view. The tutorial repository carries no license, so we will release only our own files and a patch against the upstream repository. The LIBERO-PRO checkpoints are \texttt{lerobot/pi05\_libero\_finetuned} (revision 7152f13e) and \texttt{RLinf/\allowbreak RLinf-Pi05-\allowbreak LIBERO-130-\allowbreak Fullshot-SFT} (the revision whose file hashes equal those of RPent's default checkpoint at the commit below); the latter states no license, and we used it for research evaluation only. RPent was used at commit d712902bf7f0, with SAM~3 as its segmentation service. Compute: an RTX~4090 workstation and A100 nodes of a university cluster. The follow-up batches of \cref{sec:followup} ran on the workstation.

\section{Agentic-harness protocol}
\label{app:harness}
\textbf{Same checkpoint, different execution.} RPent's default VLA for LIBERO is the same checkpoint revision as our $\pirl$ (identical file hashes and normalization statistics). RPent differs from our runner in four ways: 5 instead of 10 denoising steps; images rendered at 256 instead of 360 pixels and resized with openpi's rather than LeRobot's routine; the language prompt of the pick tool, which the planner chooses, instead of the task instruction; and 15 instead of 10 settling steps after a reset. With identical observations and noise, the first action chunk differs by at most 0.012 at equal step counts, and by at most 0.078 (mean 0.015) between 5 and 10 steps.

\textbf{Planner configuration.} Claude Code backend, Claude Sonnet~5.5 with default reasoning, at most 100 tool calls, 10{,}000 environment steps and 5{,}000\,s per episode, at most 10\,USD per episode; the VLA and SAM~3 services were resident and bound to the local host. The pilot (10 episodes across the four suites) used RPent's official per-task memory; it took a median of 0.99\,M input-side tokens (cache hit rate 0.88) and 18 tool calls per episode.

\textbf{Memory-free runs.} RPent's current release has no memory-free evaluation mode; ours loads no memory content and exposes no memory-reading tool. Across the 49 memory-free episodes (\arm{B0}, \arm{BD}, \arm{BS}), none of 20 verbatim memory snippets appeared in any of the 1{,}212 planner requests, whereas they appeared in the pilot's requests; the first prompt had about 27.5k characters, against about 35k with memory. From the second request of each episode on, the planner's tool list also contained 23 unrelated tools from the client's account configuration; it never called them.

\textbf{Re-anchored VLA tools (\arm{BD}, \arm{BS}).} Each call opens the gripper, returns the arm to the episode's step-0 end-effector pose and, if the planner passed a measured object position, translates it by the horizontal offset of that position from the anchor (within 5\,mm); the VLA loop then runs unchanged, since a constant offset leaves the actions of a state-free policy unchanged. Only single-stage tasks with one VLA anchor are translated; for the others (including the fixture tasks, for which these tools have no part anchor), the tools only return home. Transport and release remain with the planner's own tools. The tool description, prepended to RPent's, reads: ``This skill always starts from the robot's home pose: before it runs, the gripper is opened and the arm is moved back to the pose it had at the start of the episode, so do not move the arm toward the object before calling it. Pass \texttt{object\_xyz}, the measured world position [x, y, z] of the object to grasp (for example from \texttt{segment} and \texttt{back\_project}); the skill uses it to correct for where the object is relative to where the policy expects it.''

\textbf{Costs and budget.} Costs are recomputed from the raw response bodies at list prices, with cache reads at 0.10\,USD per million tokens. The planner batch (\arm{B0}, \arm{BD}, \arm{BS}) stopped at the 17th scene when its API-equivalent cost reached the cap we had set, 40.67\,USD (51.37\,USD at 0.20\,USD per million cache-read tokens). In the pilot, the command-line client's own pricing gave a median of 0.57\,USD per episode against our 0.66\,USD.

\textbf{Planner-style approach (\arm{PP}) and second attempts.} \arm{PP} moves the end effector, at constant orientation, to the object center plus the planner's typical pre-grasp offset, reconstructed from the pilot's pick calls, and then runs the unwrapped policy. The two-attempt arms abort the first attempt when an object other than the commanded one is lifted by 3\,cm or nothing is lifted within 300 steps, open the gripper for 20 steps, return to the step-0 end-effector pose with a scripted motion, and start the second attempt; both attempts share a step budget of twice the suite's limit. An attempt that grasped the right object and failed later is not retried.

\end{document}